\pdfoutput=1

\documentclass[10pt,twocolumn,letterpaper]{article}

\usepackage[pagenumbers]{cvpr} %

\usepackage{capt-of}
\usepackage{stfloats}

\definecolor{cvprblue}{rgb}{0.21,0.49,0.74}
\usepackage[pagebackref,breaklinks,colorlinks,allcolors=cvprblue]{hyperref}
\hypersetup{
  pdftitle={Edge-based Pose Optimization for 3D Foundation Models Revisited},
  pdfauthor={Mattia D'Urso},
}

\title{Edge-based Pose Optimization for 3D Foundation Models Revisited}

\author{
Mattia D'Urso\textsuperscript{1} \quad 
Leonardo Monchieri\textsuperscript{1} \quad 
Francesco Di Sario\textsuperscript{3} \quad 
Linfei Pan\textsuperscript{2} \quad \\[0.5em]
Daniel Barath\textsuperscript{2} \quad
Marc Pollefeys\textsuperscript{2,4} \quad 
Friedrich Fraundorfer\textsuperscript{1} \\[0.8em]
\small
\textsuperscript{1}Graz University of Technology \quad
\textsuperscript{2}ETH Zürich \quad
\textsuperscript{3}University of Turin \quad
\textsuperscript{4}Microsoft
}

\begin{document}
\twocolumn[{%
    \renewcommand\twocolumn[1][]{#1}%
    \iftoggle{cvprfinal}{\vspace*{-4\baselineskip}}{}%
    \maketitle
    \begin{center}
        \centering
        \vspace{-2em}
        \includegraphics[width=0.95\textwidth]{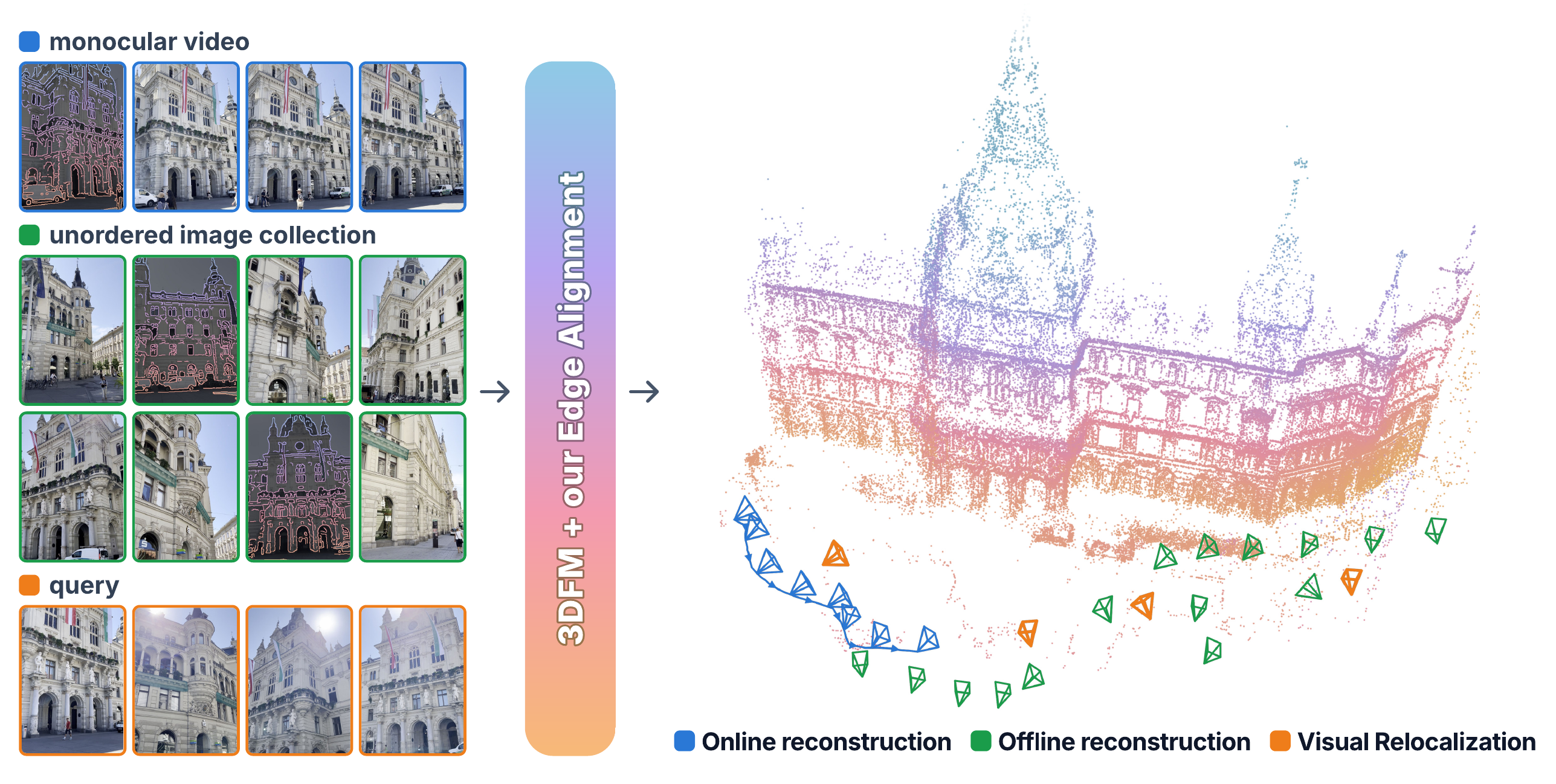}
    \captionof{figure}{%
            \textbf{One back-end for three tasks.} Our method refines the cameras and depth predicted by a 3DFM by aligning edge maps. The same solver serves three settings, shown here on one scene from TerraSky3D with inputs and cameras color-coded. \textcolor{OnlineBlue}{Online reconstruction} from a monocular video stream. \textcolor{OfflineGreen}{Offline reconstruction} from an unordered collection of unposed, uncalibrated images. The point cloud shown is this reconstruction. \textcolor{RelocOrange}{Visual relocalization} of held-out individual query images against \textcolor{OfflineGreen}{map images} with known cameras. 
        }
        \label{fig:teaser}
    \end{center}
}]

\patchcmd{\abstract}{\vspace*{12pt}}{\vspace*{4pt}}{}{}
\begin{abstract}
Multi-view 3D foundation models (3DFMs) reconstruct scenes in seconds, but their camera poses are less accurate than those of classical Structure-from-Motion (SfM), which relies on feature matching and bundle adjustment. We show that edge alignment, with no keypoint matching or tracks, closes the gap once its ambiguity, discretization, and conditioning are addressed. Our method jointly optimizes the cameras and depth of a frozen 3DFM by aligning image edges with sub-pixel residuals on a coarse-to-fine schedule. It serves offline and online reconstruction and visual relocalization.
On ETH3D, it lifts the AUC@1 of VGGT-$\Omega$ from 23.1 to 86.4 (87.4 with the featuremetric stage) and matches or exceeds COLMAP+LoMa on every offline pose benchmark at up to 16$\times$ lower runtime. Applied unchanged to six 3DFMs, it brings all of them above 80 AUC@1 averaged over ETH3D and DTU. Online, it has the lowest trajectory error on six of eight datasets, and in relocalization it matches or exceeds the state of the art.
\noindent Code is available at \url{https://github.com/mattiadurso/EPO}.%
\enlargethispage{\baselineskip}

\end{abstract}
    
\section{Introduction}
\label{sec:intro}

Offline and online reconstruction and visual relocalization are fundamental tasks of 3D vision. All three recover poses and geometry, and their precision sets the quality of downstream tasks such as Multi-View Stereo (MVS)~\cite{schonberger2016pixelwise} and Novel View Synthesis (NVS)~\cite{kerbl3Dgaussians,mildenhall2020nerf}. Classical pipelines, Structure-from-Motion (SfM)~\cite{schonberger2016structure,pan2024global}, Simultaneous Localization and Mapping (SLAM)~\cite{murartal2017orbslam2,campos2021orbslam3}, and structure-based localization~\cite{sarlin2019coarse}, remain the reference for precision, but depend on feature matching and track building, which are slow and struggle where features are scarce or repetitive and across wide baselines. 3DFMs~\cite{wang2025vggt,wang2026vggt,wang2026pi} replace these steps with a single forward pass and now serve all three tasks~\cite{maggio2025vggtslam,dong2025reloc3r}, producing cameras and depth in seconds. Yet their poses lack the precision of classical pipelines, while staying close enough for a local optimization to converge. Refining them can thus restore classical precision while keeping the speed and robustness of the 3DFM, taking the best of both worlds.
\newpage

Several works refine 3DFM outputs, along two routes. Bundle adjustment (BA) on feature tracks or dense matches~\cite{triggs1999bundle,wang2024vggsfm,chen2026ggpt} can restore the precision, as GGPT~\cite{chen2026ggpt} does, but brings back the runtime the 3DFM had removed. Edge-based Pose Optimization (EPO)~\cite{durso2026epo} needs no keypoint matching or tracks. It reprojects image edge maps using the 3DFM depth, measures the alignment through distance transform fields, and jointly optimizes cameras and depth in seconds. So far, however, it has remained far from the accuracy of feature-based SfM. On ETH3D, it reaches a pose Area Under the Curve at 1 degree (AUC@1) of 47.5, while COLMAP~\cite{schonberger2016structure} + LoMa~\cite{nordstrom2026loma} achieves 84.7. We trace this gap to three causes. The nearest edge is often not the corresponding one (\emph{ambiguity}). Edge maps and their distance transform fields live on the pixel grid (\emph{discretization}). Poses, intrinsics, and depth enter every residual jointly, and the coupling between focal length and depth makes the cost ill-conditioned. The choice of using a first-order optimizer, blind to the curvature, is suboptimal, as it converges too slowly for sub-pixel precision (\emph{conditioning}).

In this work, we show that addressing these three causes closes the gap in seconds. Our method runs on top of a frozen 3DFM, with no keypoint detection, descriptor matching, or multi-view tracks. 
To reduce the ambiguity, we align each edge only with edges of similar orientation and down-weight edges that fail a mutual check. To reduce the discretization error, we measure sub-pixel residuals on a coarse-to-fine schedule. 
To handle the conditioning, we solve for explicit camera and depth unknowns with a Levenberg--Marquardt (LM) solver on a fixed set of image pairs. The result is, to our knowledge, the first refinement without keypoint matching to reach the precision of feature-based SfM. 
Edge alignment alone matches or exceeds COLMAP+LoMa on every pose benchmark while running up to 16$\times$ faster end to end, and an optional featuremetric stage adds up to one AUC@1 point on ETH3D and DTU.
Applied unchanged to six 3DFMs, it brings all of them above 80 AUC@1 averaged over ETH3D and DTU.
The depth refinement estimated at the edges is then carried to the full depth map, so the output keeps the dense depth of the 3DFM and nothing it provides is lost, while the cameras and geometry become more accurate.

\noindent
Our main contributions are:
\begin{enumerate}
\item A refinement of 3DFM outputs that addresses the ambiguity, discretization, and conditioning of edge alignment and, with no keypoint matching or tracks, reaches the precision of classical SfM at up to 16$\times$ lower runtime.
\item A single back-end for three tasks, with the same residuals and solver serving \emph{offline} reconstruction, \mbox{\emph{online}} reconstruction, and visual \emph{relocalization} (\Cref{fig:teaser}).
\item An extensive evaluation on 17 datasets and six 3DFMs, competitive with or better than the state of the art.
\end{enumerate}

\section{Related Work}
\label{sec:related}
\begin{figure*}[t]
\centering
\IfFileExists{figs/method.pdf}{\includegraphics[width=\textwidth]{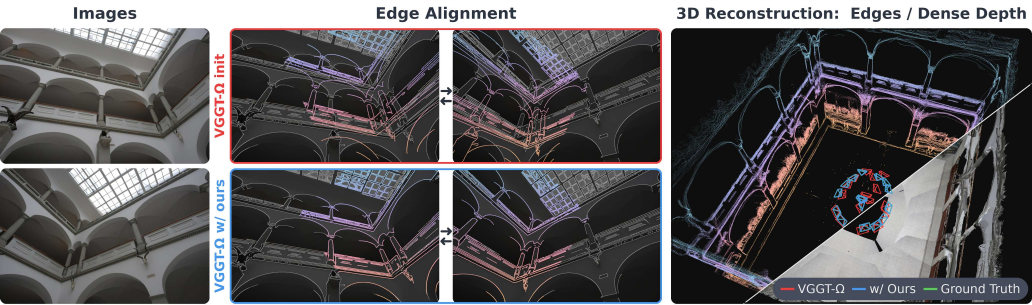}}{%
\fbox{\begin{minipage}[c][\dimexpr 146pt-2\fboxsep-2\fboxrule\relax][c]{\dimexpr\textwidth-2\fboxsep-2\fboxrule\relax}\centering
\textbf{[Placeholder: method figure]}
\end{minipage}}}
\caption{\textbf{Qualitative example on ETH3D.} Left, two images of the same scene. Middle, the edge map of each image reprojected onto the other (A$\rightarrow$B and B$\rightarrow$A), with the initial \vomega poses (top) and after our refinement (bottom). Right, the edges and the refitted dense depth, both lifted to 3D. Ground-truth cameras are hidden behind our cameras due to the very small displacement between them.}\label{fig:method}
\end{figure*}

\noindent\textbf{3D Foundation Models and Their Refinement.}
3DFMs offer a data-driven alternative to classical SfM~\cite{schonberger2016structure,pan2024global} and to pipelines augmented with learned components~\cite{wang2024vggsfm,pataki2025mp,pan2026gluemap,pataki2026vidmap,deng2026glob3r}.
DUSt3R~\cite{wang2024dust3r} introduced matching-free pairwise pointmap regression, which MASt3R~\cite{leroy2024mast3r} extended with dense features to build a complete system~\cite{duisterhof2025mast3rsfm}.
Moving beyond pairs, VGGTs~\cite{wang2025vggt, wang2026vggt} jointly estimate cameras and depth for many unordered views in a single forward pass.
Subsequent works predict metric scale and accept optional geometric priors~\cite{keetha2026mapanything}, enforce permutation equivariance~\cite{wang2026pi}, and reduce model size with looped architectures~\cite{burzio2026dejaview}, while Depth Anything~\cite{yang2024depth2,Lin2026DepthAnything3} has grown from monocular depth to multi-view pose estimation.

Yet 3DFMs still fall short of the accuracy of classical SfM, which MVS~\cite{schonberger2016pixelwise} and NVS~\cite{kerbl3Dgaussians, mildenhall2020nerf, park2023camp} require. Post-inference refinement~\cite{chen2026ggpt} can recover the precision, but BA~\cite{triggs1999bundle} needs feature tracks~\cite{wang2024vggsfm, karaev2025cotracker3}, which cancels the feed-forward speed advantage.
EPO~\cite{durso2026epo} avoids this cost but is less accurate than SfM below one degree.

\vspace{0.5em}
\noindent\textbf{Edges and Lines in Optimization.}
Keypoints~\cite{d2026streamlined, detone2018superpoint, tyszkiewicz2020disk, lowe2004distinctive, santellani2023s, edstedt2024dedode, zhao2023aliked, dusmanu2019d2} are the most common primitive in 3D reconstruction, but become unreliable where texture is poor or repetitive. They also need to be matched \cite{lindenberger2023lightglue, sarlin2020superglue}, which is usually computationally expensive. Lines and edges instead follow object boundaries, which are present in almost any scene and are typically abundant where keypoints are scarce. 
Lines~\cite{bartoli2005structure} and curves~\cite{nurutdinova2015towards} can be triangulated and bundle-adjusted much like points, an idea scaled to large scenes by Line3D++~\cite{hofer2017efficient} and revisited by LIMAP~\cite{liu2023limap} with learned detectors and matchers~\cite{pautrat2021sold2,pautrat2023deeplsd,pautrat2023gluestick}. Jointly optimizing points, lines, and vanishing points further improves the robustness and accuracy of SfM~\cite{liu2024robust,liu2026stable}.
In SLAM, point-line systems~\cite{pumarola2017pl,gomez2019pl,he2018pl} add line residuals to keypoint pipelines, while edge-based tracking along edge normals~\cite{drummond2002real} and odometry on distance transforms~\cite{kuse2016robust,schenk2017robust,zhou2019canny,schenk2019reslam} align reprojected edges without explicit correspondences.

These odometry methods, however, rely on video and often on depth from an RGB-D sensor. Small baselines and motion priors keep each pose within the narrow convergence basin of edge alignment, which unordered image collections cannot offer, and the measured depth anchors the edges in 3D. 3DFMs close this gap by providing both camera poses, close enough for the alignment to converge, and dense depth for every image.

\vspace{0.5em}
\vspace{0.5em}
\noindent\textbf{Online Reconstruction.}
Classical~\cite{murartal2017orbslam2, campos2021orbslam3, engel2018dso} and learned SLAM~\cite{teed2021droidslam, lipson2024deep} rely on frame-to-frame data association and typically assume known intrinsics. 3DFMs remove both requirements, and recent uncalibrated systems build on them, differing in how they correct the predictions.
Streaming methods~\cite{cabon2025must3r, wang2025continuous, chen2026geometric, liu2025slam3r, slam-former} keep a working memory across frames or register local pointmaps against reference frames. They mostly do not revise past predictions, so errors accumulate.
Optimization-based methods~\cite{huang2025vipe, murai2025mast3rslam, leroy2026blast3r} refine the map with a dense BA, which is accurate but costly.
Submap methods~\cite{maggio2025vggtslam, maggio2025vggt-slam2, deng2025vggtlongchunkitloop, zhang2026vistaslam, wang2026amb3rslam} align feed-forward submaps by a similarity or projective transformation, with loop closure. This is cheap, but keeps the errors uncorrected inside each submap.
Our method also builds on feed-forward keyframe windows, but refines each with our offline edge alignment.

\vspace{0.5em}
\noindent\textbf{Visual Relocalization.}
Structure-based pipelines~\cite{sarlin2019coarse} match keypoints against a pre-built SfM map and solve Perspective-n-Point (PnP), which is accurate but requires feature matching and triangulation. Structureless pipelines~\cite{panek2026guide} keep only posed images as a map and triangulate or estimate relative poses at query time, but still match features. Scene coordinate regression~\cite{brachmann2023ace, wang2024glace, bruns2025aceg} stores the map in a network and Reloc3r~\cite{dong2025reloc3r} regresses relative poses. 

Like structureless pipelines, our method needs only posed images as a map, but no keypoint matching or per-scene training. It predicts the query and its retrieved map images with the 3DFM, aligns them to the known map cameras, and refines the query against the fixed map.

\section{Preliminaries}
\label{sec:preliminaries}
\noindent\textbf{3D Foundation Models.}
3DFMs~\cite{wang2025vggt,wang2026vggt} reconstruct a scene from a set of unordered images $\{I_i\}_{i=1}^N$ in a single forward pass. A transformer~\cite{vaswani2017attention} exchanges information across all views, and its outputs are decoded by several heads, of which we use two. A \textit{camera head} predicts, for each image, the world-to-camera pose $\mathbf{P}_i = [\mathbf{R}_i \mid \mathbf{t}_i]$ and the intrinsics $\mathbf{K}_i$, and a \textit{dense head} predicts a depth map $\mathbf{Z}_i$ and its confidence, which unprojects into a 3D point cloud. The camera model is a pinhole with the principal point at the image center and no lens distortion. Our method keeps the network frozen, so any 3DFM that predicts cameras and depth can serve as initialization. 
Throughout this work, we use \vomega~\cite{wang2026vggt} as our 3DFM.

\vspace{0.5em}
\noindent\textbf{Edge-based Pose Optimization.}
In EPO~\cite{durso2026epo}, each image's 3DFM estimate $(\mathbf{K}_i^0,\mathbf{P}_i^0,\mathbf{Z}_i^0)$ is augmented with a Canny~\cite{canny1986canny} edge map $\mathbf{E}_i$ and its distance transform field $\mathbf{DTF}_i$, which stores at every pixel the distance to the nearest edge pixel. The view graph $\mathcal{E}$ keeps the image pairs where enough pixels survive a mutual round-trip reprojection: lifted with the source depth, projected into the target, lifted with the target depth and projected back, they return within a few pixels. For an ordered pair of images $(i,j)$, each edge pixel $\mathbf{p}\in\mathbf{E}_i$ is lifted to the world point $\mathbf{X}=\mathbf{R}_i^\top\big(\mathbf{Z}_i[\mathbf{p}]\,\mathbf{K}_i^{-1}\tilde{\mathbf{p}}-\mathbf{t}_i\big)$, with $\tilde{\mathbf{p}}$ in homogeneous coordinates, and reprojected as $\mathbf{p}_{i\to j}=\pi\big(\mathbf{K}_j(\mathbf{R}_j\mathbf{X}+\mathbf{t}_j)\big)$, where $\pi$ divides by the last coordinate. The residual is the target's field value sampled there, $d_{i\to j}(\mathbf{p})=\mathbf{DTF}_j[\mathbf{p}_{i\to j}]$. At every step $s$, EPO minimizes the clamped Huber cost
\begin{equation}
\mathcal{L}_s=\frac{1}{|\mathcal{E}_s|}\sum_{(i,j)\in\mathcal{E}_s}\operatorname*{mean}_{\mathbf{p}\in\mathbf{E}_i}\ \mathcal{H}\big(\min(|d_{i\to j}(\mathbf{p})|,\lambda)\big),
\label{eq:cost}
\end{equation}
where $\mathcal{E}_s$ holds both directions of 1024 image pairs drawn at random from $\mathcal{E}$, the mean runs over the edge pixels that reproject inside the target image, $\mathcal{H}$ is the Huber loss, and the clamp $\lambda$ bounds the influence of outlier edges.
Poses are refined by a multi-layer perceptron (MLP) shared across all cameras, which predicts a residual $[\Delta\mathbf{R}_i^s\mid\Delta\mathbf{t}_i^s]$ from the flattened $\mathbf{P}_i^0$, and a free per-image translation offset $\mathbf{o}_i^s$,
\begin{equation}
\mathbf{P}_i^{s}=\big[\,\phi\big(\mathbf{R}_i^0+\Delta\mathbf{R}_i^s\big)\;\big|\;\mathbf{t}_i^0+\Delta\mathbf{t}_i^s+\mathbf{o}_i^s\,\big],
\label{eq:epo_pose}
\end{equation}
where $\phi$ orthonormalizes the $3\times3$ block by Gram--Schmidt. Focal lengths are refined through a scale per lens, and depths through a scale $a_{i,(x,y)}$ and shift $b_{i,(x,y)}$ per pixel, all optimized with Adam~\cite{kingma2015adam}.

\section{Method}
\label{sec:method}
Given $N$ unordered images $\mathcal{I} = \{I_i\}_{i=1}^N$, we first run a 3DFM to obtain their camera parameters $\mathbf{K}_i^0$ and $\mathbf{P}_i^0$ and depth maps $\mathbf{Z}_i^0$. Our method then refines them for every image by aligning edges across views (\Cref{eq:cost}, \Cref{fig:method}). %
It works from coarse to fine and addresses the three causes identified in \Cref{sec:intro}.
The \textit{coarse stage} corrects the initialization down to a few pixels. It first pulls each reprojected edge to the nearest edge of the other view, which roughly aligns the views, and then only to edges of the same gradient orientation, which reduces the ambiguity.
The \textit{fine stage} doubles the image resolution and measures each residual to the tangent line of that nearest edge, which reduces the discretization error.
An optional \textit{featuremetric stage} refines the result in feature space.
After a short EPO~\cite{durso2026epo} warm start, every stage is solved with standard LM, which handles the conditioning.
This refinement is the core of our \textit{offline} and \textit{online} reconstruction and visual \textit{relocalization}.

\subsection{Proposed Refinement Scheme}
\label{sec:refinement}

\noindent\textbf{Parametrization.}
Every unknown is a free parameter, not the output of a network shared across cameras as in EPO. We refine each camera's focal length, lens distortion, and principal point $\mathbf{c}_i$, which a Gaussian prior keeps near the image center. We assume it is known which images share a camera, but not its parameters. 
At iteration $s$, the pose is updated as
\begin{equation}
\mathbf{P}_i^{s+1}=\big[\,e^{[\omega_i]_\times}\mathbf{R}_i^{s}\;\big|\;e^{[\omega_i]_\times}\mathbf{t}_i^{s}+\delta_i\,\big],
\label{eq:params}
\end{equation}
where $(\omega_i,\delta_i)\in\mathbb{R}^6$ is the step of image $i$ on $SO(3)\times\mathbb{R}^3$. After the warm start, the first camera stays fixed. We parametrize the depth as
\begin{equation}
\mathbf{Z}^{s}_{i,(x,y)}=\zeta_i\,\alpha_{i,(x,y)}\,\mathbf{Z}^0_{i,(x,y)},
\label{eq:depth}
\end{equation}
where $\alpha_{i,(x,y)}$ is a scale carried only by the edge pixels $(x,y)\in\mathbf{E}_i$ and initialized to one, and $\zeta_i$ is a depth scale shared by all images taken with the same lens. We observe that a 3DFM often predicts each lens's depth at a slightly different scale. Without $\zeta_i$, the cost can compensate only by distorting the focal length and poses of those images. We group cameras into lenses by their focal length and use $\zeta_i$ only in scenes with more than one lens, fixed to one for the first lens, since only the ratios between lenses are observable. 
In the rounds that estimate the per-edge scales, cameras and lens scales first move alone, with $\alpha_{i,(x,y)}$ fixed. When the per-edge scales join, $\zeta_i$ is folded into them and no longer optimized.
\begin{figure}[t]
\centering
\begin{minipage}[t]{0.32\linewidth}\centering
\includegraphics[width=\linewidth]{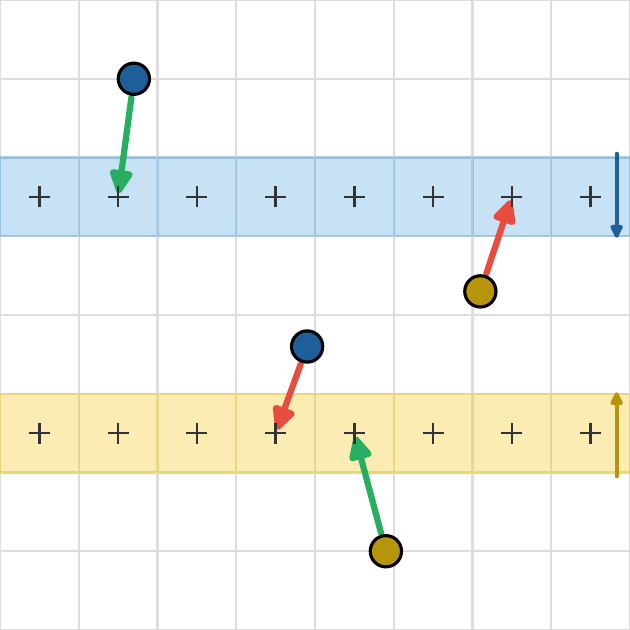}\\{\small (a)}
\end{minipage}\hfill
\begin{minipage}[t]{0.32\linewidth}\centering
\includegraphics[width=\linewidth]{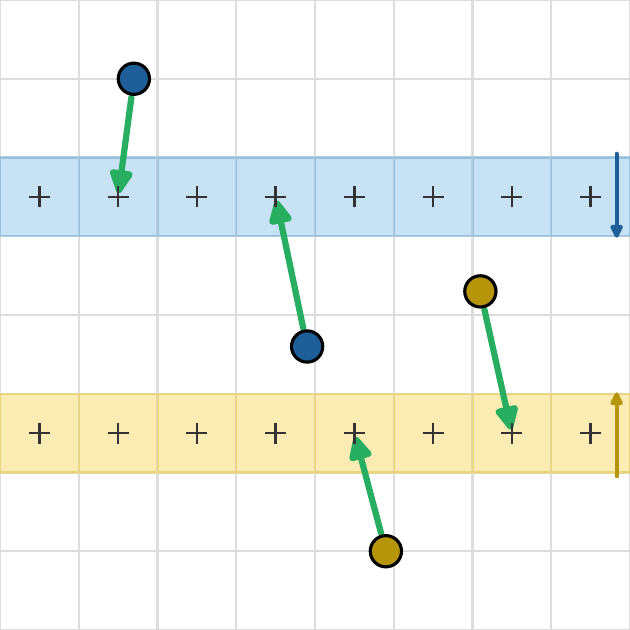}\\{\small (b)}
\end{minipage}\hfill
\begin{minipage}[t]{0.32\linewidth}\centering
\includegraphics[width=\linewidth]{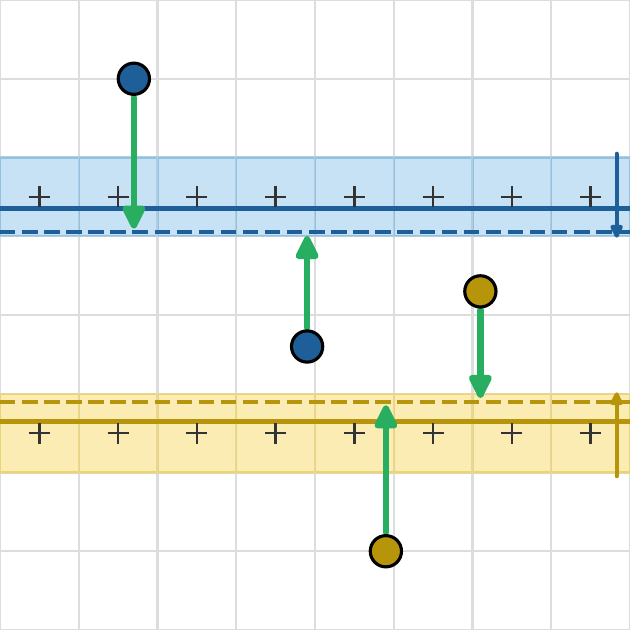}\\{\small (c)}
\end{minipage}
\caption{\textbf{Residuals of the coarse and fine stages.} Two edges of opposite polarity (blue, yellow) and four reprojected edge pixels, colored by their true edge. Coarse stage: (a)~plain DTF of the first rounds, where two pixels snap to the wrong nearest edge (red) and (b)~oriented fields. Fine stage: (c)~tangent residual (solid lines) with photometric shift (dashed lines).}
\vspace{-1em}
\label{fig:residual}
\end{figure}
\begin{figure*}[t]
\centering
\includegraphics[width=\textwidth]{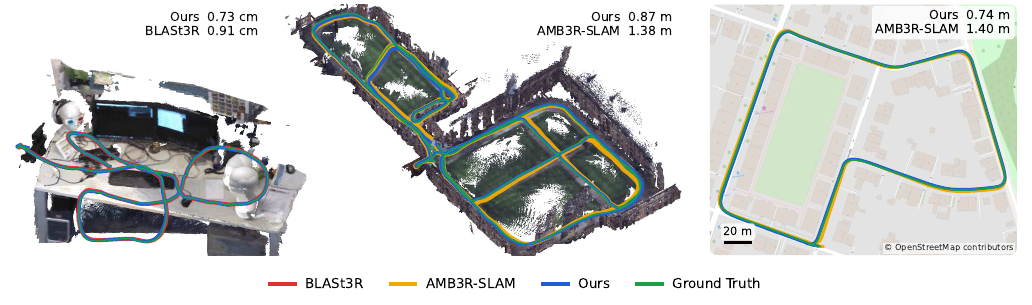}
\caption{\textbf{Trajectories over our reconstruction.}
From left to right, a scene from 7-Scenes, Oxford Spires, and KITTI, the last with ground-truth (GT) scale.
Each panel compares our trajectory with the strongest competitor on that sequence. The ground truth is \mbox{drawn on top.}}
\label{fig:online_reconstruction}
\end{figure*}

\vspace{0.5em}

\noindent\textbf{Optimization Scheme.}
\label{sec:solver}
Poses, intrinsics, and depth are strongly coupled in \Cref{eq:cost}, so the cost is ill-conditioned and first-order steps converge slowly. We therefore minimize it with standard LM~\cite{levenberg1944method,marquardt1963analgorithm} with analytic Jacobians, recomputing the Huber weights of the residuals at every step. Two choices adapt it to edge alignment. First, LM compares the cost of two states, so the image pairs must not change between them. Instead of drawing pairs at random as EPO does, we fix one set of at most 4096 image pairs, spread evenly over the images. Second, each depth scale couples only with the cameras, so we eliminate the depth scales with a Schur complement, as BA does with landmarks~\cite{triggs1999bundle}, and the system keeps the size of the camera unknowns. More details in \Cref{sec:supp_refinement}.

\vspace{0.5em}
\noindent\textbf{Coarse Stage.}
The refinement starts with a first-order warm start, a hundred steps of EPO~\cite{durso2026epo}. Its shared pose network moves whole groups of cameras together, which empirically makes it robust far from the solution but imprecise near it. We therefore use it only to bring the cameras close to the solution, and only its poses and focal \mbox{lengths carry over.}

The view graph of EPO (\Cref{sec:preliminaries}) is gated once, at the 3DFM poses. We soften this gate and repeat it after the warm start and after the coarse stage. Image pairs just below the threshold join with a weight that falls smoothly to zero with their number of round-trip inliers.

The coarse stage then runs three rounds of LM, each until the cost plateaus. 
The first round moves only the poses, the second also the intrinsics, and the third, once the cameras settle, the per-edge depth scales $\alpha_{i,(x,y)}$. 
In the first two rounds, the residual is EPO's distance to the nearest target edge, which may belong to a different structure (\Cref{fig:residual}a). A camera is constrained by thousands of edges and tolerates this, unlike a per-edge depth. From the third round on, we therefore use oriented fields, which align each edge only with target edges of the same orientation. 
We group the target edges into eight overlapping bins by the direction of their image gradient, which encodes the orientation of an edge and which of its sides is brighter, and compute one DTF per bin, each bin's DTF also including the edges of its two neighboring bins within half a bin width. At the start of every round, the gradient of each source edge is transferred into the target view by the current cameras and depth, and the edge reads only the DTF of the bin it falls into~\cite{zhou2019canny} (\Cref{fig:residual}b).
In this round, a mutual check also down-weights edges whose nearest target edge does not map back onto them, so that the depth ignores them.

\vspace{0.5em}
\noindent\textbf{Fine Stage.} \label{par:feat}
The coarse stage brings each edge within a few pixels of its counterpart, but no closer. For this stage, we resize the images to 1024 pixels on the long side instead of 512, where edges are thinner and localize better, and repeat the third coarse round, mutual check included, on edges extracted by Canny~\cite{canny1986canny}, with the per-edge and lens depth scales restarted at one and estimated again.

What remains is the discretization. A DTF is limited to pixel precision, since it measures distances to edge pixel centers rather than to the true edge. Two more rounds therefore go sub-pixel and anneal the thresholds, each halving $\lambda$ and the Huber threshold, so that as the residuals shrink, edges that no longer agree stop pulling. In these rounds, the residual is the signed distance to the tangent of the nearest target edge~\cite{censi2008icp,zhou2019canny} (\Cref{fig:residual}c),
\begin{equation}
d^{\perp}_{i\to j}(\mathbf{p})=\mathbf{n}_{\mathbf{q}}^{\top}(\mathbf{p}_{i\to j}-\mathbf{q})-\eta_{\mathbf{q}}-\nu_{i\to j}(\mathbf{p}),
\label{eq:tangent}
\end{equation}
where $\mathbf{q}=\mathbf{q}_{i\to j}(\mathbf{p})$ is the nearest target edge pixel, reached by following the DTF gradient, $\mathbf{n}_{\mathbf{q}}$ its image-gradient normal, and $\eta_{\mathbf{q}}$ the sub-pixel offset of the edge along it, at the peak of the gradient magnitude~\cite{devernay1995non,von2017sub}. Source edges are placed at sub-pixel positions in the same way. Unlike the DTF, this residual is signed and not tied to the pixel grid. 

The gradient peak locates an edge only up to the blur and resolution of each view, which differ across views, so the tangent residual keeps a bias of a fraction of a pixel. We therefore also compare the image intensities across the two edges, and shift the residual along the normal by the offset $\nu_{i\to j}(\mathbf{p})$ that aligns them best (\Cref{fig:residual}c, dashed). For each edge and image pair, it is found by normalized cross-correlation of the intensity profiles across the two edges, within $\pm0.75$\,px of the sub-pixel tangent.

After the first of these rounds, we replace each image's per-edge depth scales by their affine fit
\begin{equation}
    \log\alpha_{i,(x,y)}\approx\kappa_{i,0}+\kappa_{i,1}x+\kappa_{i,2}y.
\end{equation}
The per-edge depth can absorb a misplaced camera edge by edge, while the 3DFM depth error it should correct is smooth, so the fit returns that misplacement to the cameras. After the second round, we refit the per-edge depth alone with frozen cameras, so that it matches the final cameras, and run that round again.

\vspace{0.5em}
\noindent\textbf{Featuremetric Stage.}
\label{sec:featuremetric}
Following \citet{lindenberger2021pixel}, we add an optional featuremetric stage after the fine stage, on the same edges. Each image passes once through the first block of an ImageNet VGG-16~\cite{simonyan2015very}, at up to 3200 pixels on the long side, and its 64 channels are projected onto their eight principal directions, fitted per scene, and $L_2$-normalized into dense maps $\mathbf{F}_i$. Each edge keeps its source descriptor as a fixed reference, and its residual becomes
\begin{equation}
\mathbf{r}^{\text{feat}}_{i\to j}(\mathbf{p})=\mathbf{F}_j[\mathbf{p}_{i\to j}]-\mathbf{F}_i[\mathbf{p}]\in\mathbb{R}^8,
\label{eq:feat}
\end{equation}
whose norm replaces $\min(|d|,\lambda)$ in \Cref{eq:cost}, under Tukey's biweight $\rho_\tau$ instead of the Huber loss. As in \citet{lindenberger2021pixel}, LM linearizes the vector, so each edge constrains its reprojection in both image directions, with weight $w=\rho_\tau'(\|\mathbf{r}\|)/\|\mathbf{r}\|$, zero beyond the cut-off $\tau$. The stage runs three rounds, each until the cost plateaus, with $\tau$ set at the 75\textsuperscript{th}, 50\textsuperscript{th}, and 25\textsuperscript{th} quantiles of the residual norms at the round start, moving only poses and per-edge depth.

\begin{table*}[t]
\centering
\setlength{\tabcolsep}{3pt}
\resizebox{\textwidth}{!}{%
\begin{tabular}{cl*{6}{>{\centering\arraybackslash}p{2.8em}}cp{1.2em}*{10}{>{\centering\arraybackslash}p{2.8em}}c}
\toprule
 & & \multicolumn{3}{c}{ETH3D~\cite{schops2017eth3d}} & \multicolumn{3}{c}{DTU~\cite{aanaes2016dtu}} & & & \multicolumn{2}{c}{TerraSky3D~\cite{durso2026terrasky}} & \multicolumn{2}{c}{ScanNet++~\cite{yeshwanth2023scannetpp}} & \multicolumn{2}{c}{Mip-NeRF~\cite{barron2022mipnerf360}} & \multicolumn{2}{c}{T\&T~\cite{knapitsch2017tanks}} & \multicolumn{2}{c}{7-Scenes~\cite{shotton2013scene}} & \\
\cmidrule(lr){3-5} \cmidrule(lr){6-8} \cmidrule(lr){11-12} \cmidrule(lr){13-14} \cmidrule(lr){15-16} \cmidrule(lr){17-18} \cmidrule(lr){19-20}
 & Method & @1$\uparrow$ & @3$\uparrow$ & @5$\uparrow$ & @1$\uparrow$ & @3$\uparrow$ & @5$\uparrow$ & s & & @3$\uparrow$ & @5$\uparrow$ & @3$\uparrow$ & @5$\uparrow$ & @3$\uparrow$ & @5$\uparrow$ & @3$\uparrow$ & @5$\uparrow$ & @3$\uparrow$ & @5$\uparrow$ & s \\
\midrule
\multirow{11}{*}{\rotatebox{90}{With 3DFM priors}} & MASt3R-SfM~\cite{duisterhof2025mast3rsfm} & 42.8 & 58.4 & 62.8 & 71.6 & 90.1 & 93.9 & 152 &  & 41.8 & 54.5 & 43.2 & 57.7 & 48.8 & 59.9 & 51.4 & 64.9 & 37.8 & 56.5 & \phantom{0}392 \\
 & GlueMap~\cite{pan2026gluemap} & 78.0 & 89.8 & 92.8 & 82.7 & 94.1 & 96.4 & 346 &  & 84.4 & 90.2 & 63.4 & 76.9 & 94.8 & 96.9 & 67.6 & 77.9 & 42.4 & 60.9 & 1485 \\
 & Glob3R~\cite{deng2026glob3r} & 42.2 & 64.3 & 70.9 & 57.4 & 84.9 & 90.9 & \phantom{0}23 &  & 77.7 & 83.4 & 76.0 & 84.3 & 84.0 & 89.8 & 78.2 & 84.2 & 55.7 & 70.4 & \phantom{00}77 \\
 & BLASt3R~\cite{leroy2026blast3r} & 55.9 & 75.7 & 81.0 & 56.3 & 82.9 & 89.3 & \phantom{0}38 &  & 66.1 & 74.6 & 70.0 & 80.8 & 87.4 & 92.1 & 67.8 & 75.7 & 38.0 & 55.9 & \phantom{0}140 \\
 & VGGT-$\Omega^{\dag}$~\cite{wang2026vggt} & 23.1 & 55.5 & 68.7 & 21.2 & 69.6 & 81.7 & \phantom{00}2 &  & 55.5 & 70.0 & 57.6 & 72.3 & 74.7 & 84.5 & 70.8 & 81.5 & 43.3 & 60.9 & \phantom{000}7 \\
 & \quad$\hookrightarrow$ w/ VGGSfM~\cite{wang2024vggsfm} & 47.2 & 75.2 & 83.2 & 66.1 & 88.6 & 93.1 & 103 &  & 74.8 & 82.5 & 67.4 & 78.8 & 87.7 & 92.5 & 66.6 & 76.8 & 48.0 & 65.1 & \phantom{0}423 \\
 & \quad$\hookrightarrow$ w/ LoMa~\cite{nordstrom2026loma} & 32.0 & 59.1 & 69.8 & 45.7 & 81.0 & 88.5 & \phantom{0}41 &  & 61.9 & 74.3 & 64.9 & 77.4 & 81.7 & 88.8 & 77.5 & 85.8 & 51.7 & 67.2 & \phantom{0}265 \\
 & \quad$\hookrightarrow$ w/ GGPT${^\ddag}$~\cite{chen2026ggpt} & \snd{86.9} & \fst{95.2} & \fst{97.1} & \snd{84.2} & \snd{94.7} & \snd{96.8} & \phantom{0}72 &  & 84.6 & 90.4 & 61.5 & 75.4 & 94.9 & 96.9 & 59.3 & 71.5 & 44.3 & 61.5 & \phantom{0}392 \\
 & \quad$\hookrightarrow$ w/ EPO~\cite{durso2026epo} & 47.5 & 77.0 & 85.1 & 49.1 & 79.4 & 86.9 & \phantom{00}4 &  & 78.3 & 85.0 & 78.9 & 86.6 & 90.3 & 94.1 & 82.2 & 89.0 & 62.7 & 75.7 & \phantom{00}10 \\
 & \quad$\hookrightarrow$ w/ \textbf{Ours} & 86.4 & \snd{94.8} & 96.8 & 84.1 & \snd{94.7} & \snd{96.8} & \phantom{00}5 &  & \snd{91.2} & \fst{94.4} & \fst{87.0} & \fst{91.9} & \snd{95.3} & \snd{97.2} & \fst{92.6} & \fst{95.4} & \snd{65.6} & \snd{77.8} & \phantom{00}20 \\
 & \quad$\hookrightarrow$ w/ \textbf{Ours+feat} & \fst{87.4} & \fst{95.2} & \snd{97.0} & \fst{85.0} & \fst{95.0} & \fst{97.0} & \phantom{00}8 &  & \fst{91.3} & \fst{94.4} & \snd{86.9} & \snd{91.8} & \fst{95.5} & \fst{97.3} & \snd{92.3} & \snd{95.3} & \fst{66.7} & \fst{78.6} & \phantom{00}32 \\
\midrule
\multirow{3}{*}{\rotatebox{90}{Classic}} & COLMAP~\cite{schonberger2016structure} + LoMa~\cite{nordstrom2026loma} & 84.7 & 92.3 & 93.9 & 83.8 & 94.6 & \snd{96.8} & \phantom{0}48 &  & 89.9 & \snd{93.2} & \fst{87.0} & \fst{91.9} & 95.0 & 97.0 & 88.7 & 90.7 & 62.6 & 75.9 & \phantom{0}332 \\
 & GLOMAP~\cite{pan2024global} + LoMa~\cite{nordstrom2026loma} & 85.0 & 93.0 & 95.0 & 82.8 & 93.9 & 96.2 & \phantom{0}41 &  & 83.0 & 86.2 & 84.0 & 89.8 & 92.9 & 95.2 & 79.1 & 83.1 & 17.9 & 29.2 & \phantom{0}309 \\
 & FastMap~\cite{li2026fastmap} & 60.3 & 71.6 & 75.2 & 34.5 & 39.6 & 40.7 & \phantom{0}33 &  & 67.9 & 73.7 & 52.6 & 61.7 & 95.0 & 96.9 & 79.0 & 85.1 & 35.7 & 49.1 & \phantom{00}95 \\
\bottomrule
\end{tabular}}

\caption{\textbf{Camera pose.} Mean pose AUC on scenes with up to 150 images and end-to-end runtime in seconds, averaged per dataset group. $\hookrightarrow$ w/: run on the output of VGGT-$\Omega$.
$\dag$: optimized inference (\Cref{sec:implementation}). $\ddag$: run on an NVIDIA H200 with 141\,GB, as it runs out of memory (OOM) on 24\,GB. %
}
\vspace{-1em}
\label{tab:pose}
\end{table*}

\begin{table}[t]
\centering
\setlength{\tabcolsep}{4pt}
\resizebox{\linewidth}{!}{%
\begin{tabular}{l ccc ccc ccc}
\toprule
& \multicolumn{3}{c}{ScanNet++~\cite{yeshwanth2023scannetpp}} & \multicolumn{3}{c}{T\&T~\cite{knapitsch2017tanks}} & \multicolumn{3}{c}{ETH3D~\cite{schops2017eth3d}} \\
\cmidrule(lr){2-4} \cmidrule(lr){5-7} \cmidrule(lr){8-10}
Method & AR$\downarrow$ & $\delta_{1.05}\uparrow$ & Cov.$\uparrow$ & AR$\downarrow$ & $\delta_{1.05}\uparrow$ & Cov.$\uparrow$ & AR$\downarrow$ & $\delta_{1.05}\uparrow$ & Cov.$\uparrow$ \\
\midrule
COLMAP~\cite{schonberger2016structure, schonberger2016pixelwise} & 3.65 & 91.1 & \phantom{0}21.7 & 6.09 & \fst{89.9} & \phantom{0}55.4 & 1.25 & 97.4 & \phantom{0}71.3 \\
\quad$\hookrightarrow$ w/ Any2Full~\cite{zhou2026any} & 3.66 & 83.4 & \fst{100.0} & 7.23 & 81.2 & \fst{100.0} & 3.14 & 88.8 & \fst{100.0} \\
\vomega~\cite{wang2026vggt} & 2.03 & 94.5 & \snd{\phantom{0}97.8} & 4.16 & 84.1 & \phantom{0}97.0 & 1.34 & 97.5 & \snd{\phantom{0}97.1} \\
\quad$\hookrightarrow$ w/ GGPT~\cite{chen2026ggpt} & 2.41 & \snd{94.7} & \fst{100.0} & 5.47 & 82.2 & \fst{100.0} & \fst{0.56} & \fst{99.4} & \fst{100.0} \\
\quad$\hookrightarrow$ w/ EPO~\cite{durso2026epo} & \snd{1.99} & 94.4 & \snd{\phantom{0}97.8} & \snd{3.80} & 86.7 & \snd{\phantom{0}97.3} & 1.26 & 97.6 & \snd{\phantom{0}97.1} \\
\quad$\hookrightarrow$ w/ \textbf{Ours} & \fst{1.85} & \fst{94.8} & \snd{\phantom{0}97.8} & \fst{3.78} & \snd{87.4} & \snd{\phantom{0}97.3} & \snd{0.90} & \snd{98.4} & \snd{\phantom{0}97.1} \\
\bottomrule
\end{tabular}}
\caption{\textbf{Geometry accuracy.} Absolute relative error (AR), $\delta_{1.05}$ and coverage in percent on per-image \textit{dense} depth maps, after scale alignment. EPO and Ours carry the edge correction to the full depth map alike.}
\vspace{-1em}
\label{tab:depth}
\end{table}

\subsection{Offline Reconstruction}
\label{sec:offline}
\vspace{-0.4em}
Offline, we run our full refinement on the 3DFM output.

\vspace{0.5em}
\noindent\textbf{From Sparse to Dense Depth.}
Our refinement returns depth only at edges, while the 3DFM depth map $\mathbf{Z}_i^0$ is dense but less accurate. Its error is mostly a scale that varies smoothly across the image, so we carry our correction to the full map with a field refit. Each edge gives a sample of this scale, the log-ratio between our depth and $\mathbf{Z}_i^0$, and edges more than 3\% away from a robust per-image affine fit are discarded. We then solve for a log-scale field at a quarter of the image resolution that matches these samples and is smooth elsewhere~\cite{diebel2005application}, with the smoothness relaxed across intensity discontinuities~\cite{perona1990scale}, where object boundaries lie.

\subsection{Online Reconstruction}
\label{sec:SLAM}
\vspace{-0.4em}
Our online pipeline follows VGGT-SLAM~\cite{maggio2025vggtslam,maggio2025vggt-slam2} and refines the map after each window and loop closure.

\vspace{0.5em}
\noindent\textbf{Windows and Keyframes.}
As in VGGT-SLAM, a frame becomes a keyframe when the median Lucas--Kanade~\cite{lucas1981iterative} flow of corners tracked from the last keyframe exceeds 25 pixels at 512 pixels on the long side. If one of the two frames before it is clearly sharper, that frame becomes the keyframe instead.
Each window holds 16 keyframes, with a 4-keyframe overlap between consecutive windows.
Initialization refines the first four windows jointly and calibrates the camera. We then keep the camera fixed until the next loop closure.
Each new window is placed into the map by one scale and one rigid transformation, both estimated from its overlapping keyframes.
The scale is the median ratio of map to window depth at their shared high-confidence pixels, and we apply it to the window's depths and translations. %
The rigid transformation is the mean of the transforms that take each rescaled overlapping keyframe's pose to its pose in the map.
The window is then refined jointly with the three windows before it, with the oldest window fixed to anchor the map and its scale. After each solve, the median depth correction of each refined keyframe is applied to its whole stored depth map, which keeps the depths consistent with the refined poses for later windows and loop candidates.

\begin{table}[t]
\centering
\setlength{\tabcolsep}{3pt}
\resizebox{\columnwidth}{!}{%
\begin{tabular}{cl*{6}{r}}
\toprule
 & & \multicolumn{2}{c}{Mip-NeRF~\cite{barron2022mipnerf360}} & \multicolumn{2}{c}{T\&T~\cite{knapitsch2017tanks}} & \multicolumn{2}{c}{7-Scenes~\cite{shotton2013scene}} \\
\cmidrule(lr){3-4} \cmidrule(lr){5-6} \cmidrule(lr){7-8}
 & Method & PSNR$\uparrow$ & LPIPS$\downarrow$ & PSNR$\uparrow$ & LPIPS$\downarrow$ & PSNR$\uparrow$ & LPIPS$\downarrow$ \\
\midrule
\multirow{11}{*}{\rotatebox{90}{With 3DFM priors}} & MASt3R-SfM~\cite{duisterhof2025mast3rsfm} & 23.26 & 0.260 & 20.74 & 0.221 & 26.49 & 0.191 \\
 & GlueMap~\cite{pan2026gluemap} & 25.54 & \snd{0.175} & 21.20 & 0.205 & 26.50 & 0.188 \\
 & Glob3R~\cite{deng2026glob3r} & 25.16 & 0.187 & 21.07 & 0.215 & 26.80 & 0.180 \\
 & BLASt3R~\cite{leroy2026blast3r} & 24.97 & 0.189 & 20.35 & 0.239 & 26.28 & 0.191 \\
 & VGGT-$\Omega$~\cite{wang2026vggt} & 24.16 & 0.207 & 20.01 & 0.256 & 25.63 & 0.210 \\
 & \quad$\hookrightarrow$ w/ VGGSfM~\cite{wang2024vggsfm} & 25.25 & 0.181 & 20.70 & 0.221 & 26.40 & 0.190 \\
 & \quad$\hookrightarrow$ w/ LoMa~\cite{nordstrom2026loma} & 24.61 & 0.196 & 20.80 & 0.232 & 26.17 & 0.197 \\
 & \quad$\hookrightarrow$ w/ GGPT~\cite{chen2026ggpt} & 25.54 & \snd{0.175} & 20.63 & 0.220 & 26.44 & 0.189 \\
 & \quad$\hookrightarrow$ w/ EPO~\cite{durso2026epo} & 25.50 & 0.177 & 21.60 & \snd{0.197} & 27.00 & 0.179 \\
 & \quad$\hookrightarrow$ w/ \textbf{Ours} & \fst{25.66} & \fst{0.174} & \fst{22.06} & \fst{0.183} & \snd{27.08} & \snd{0.178} \\
 & \quad$\hookrightarrow$ w/ \textbf{Ours+feat} & \snd{25.64} & \fst{0.174} & \snd{22.04} & \fst{0.183} & \fst{27.24} & \snd{0.178} \\
\midrule
\multirow{3}{*}{\rotatebox{90}{Classic}} & COLMAP~\cite{schonberger2016structure} + LoMa~\cite{nordstrom2026loma} & 25.57 & \snd{0.175} & 21.02 & 0.208 & 27.07 & \fst{0.176} \\
 & GLOMAP~\cite{pan2024global} + LoMa~\cite{nordstrom2026loma} & 25.35 & 0.181 & 20.81 & 0.225 & 21.42 & 0.314 \\
 & FastMap~\cite{li2026fastmap} & 25.63 & \fst{0.174} & 21.41 & 0.203 & 25.34 & 0.216 \\

 \bottomrule
\end{tabular}}
\caption{\textbf{Novel view synthesis.} PSNR and LPIPS of feed-forward ReSplat~\cite{xu2026resplat} from the poses of each method, on 15 held-out views (every 10th of 150 images) rendered from the other 135. All methods feed the same images to the same ReSplat model, so only the cameras differ.}
\vspace{-1em}
\label{tab:nvs}
\end{table}

\vspace{0.5em}
\noindent\textbf{Loop Closure Handling.}
Loop candidates have two sources. By appearance, each window proposes the keyframe, at least 30 keyframes older, whose global token from the image encoder of the 3DFM is closest to that of a new keyframe. Otherwise, by geometry, it proposes an older keyframe with a similar position and viewing direction, which catches revisits that the tokens miss.
To verify a candidate, we re-run the 3DFM on the current keyframe, the candidate keyframe, and their neighbors and apply the round-trip check (\Cref{sec:preliminaries}).
Each verified keyframe pair adds a constraint to a Sim(3) pose graph, with their relative pose and scale from the re-run. We optimize the graph with a robust loss, which removes part of the accumulated drift, and reject a loop when its constraint is down-weighted.
We then run our refinement (\Cref{sec:refinement}), with poses and depth free, on a subset of the map: a uniform keyframe subsample, the windows of the two loop keyframes, and the 10 keyframes most covisible with each. Each remaining keyframe receives a correction and depth rescale interpolated from its two nearest refined keyframes.

\begin{table}[t]
\centering
\setlength{\tabcolsep}{3pt}
\resizebox{0.99\columnwidth}{!}{%
\begin{tabular}{cl*{4}{>{\centering\arraybackslash}p{2.4em}}*{4}{>{\centering\arraybackslash}p{2.4em}}}
\toprule
 & & \multicolumn{4}{c}{ETH3D and DTU} & \multicolumn{4}{c}{Other five datasets} \\
\cmidrule(lr){3-6} \cmidrule(lr){7-10}
 & 3DFM & @1 & @3 & @30 & s & @3 & @5 & @30 & s \\
\midrule
\multirow{6}{*}{\rotatebox[origin=c]{90}{Feed-forward}} & VGGT-$\Omega^{\dag}$~\cite{wang2026vggt} & 22.2 & 62.6 & 94.5 & \phantom{0}2 & 60.4 & 73.8 & 94.5 & \phantom{0}7 \\
 & \quad$\hookrightarrow$ w/ \textbf{Ours} & \fst{85.3} & \fst{94.8} & \fst{99.4} & \phantom{0}5 & \fst{86.3} & \fst{91.3} & \fst{98.3} & 20 \\
 & Pi3X~\cite{wang2026pi} & 16.6 & 52.3 & 89.4 & 11 & 49.5 & 64.7 & 91.4 & 36 \\
 & \quad$\hookrightarrow$ w/ \textbf{Ours} & \fst{82.9} & \fst{92.6} & \fst{97.9} & 15 & \fst{83.4} & \fst{89.0} & \fst{97.5} & 53 \\
 & DA3-Giant~\cite{Lin2026DepthAnything3} & 21.3 & 59.8 & 90.0 & \phantom{0}5 & 57.7 & 71.9 & 94.1 & 19 \\
 & \quad$\hookrightarrow$ w/ \textbf{Ours} & \fst{80.2} & \fst{89.9} & \fst{95.7} & \phantom{0}9 & \fst{81.9} & \fst{88.1} & \fst{97.5} & 36 \\
\midrule
\multirow{6}{*}{\rotatebox[origin=c]{90}{Looped}} & Déjà View~\cite{burzio2026dejaview} & 20.8 & 60.0 & 93.8 & \phantom{0}7 & 51.3 & 65.7 & 90.6 & 16 \\
 & \quad$\hookrightarrow$ w/ \textbf{Ours} & \fst{81.9} & \fst{92.1} & \fst{98.0} & 11 & \fst{81.7} & \fst{87.7} & \fst{96.7} & 32 \\
 & Solv3R~\cite{kwak2026solv3r} & 24.4 & 65.0 & 95.4 & \phantom{0}8 & 54.7 & 68.4 & 91.2 & 18 \\
 & \quad$\hookrightarrow$ w/ \textbf{Ours} & \fst{83.9} & \fst{94.0} & \fst{99.3} & 12 & \fst{82.4} & \fst{88.0} & \fst{96.0} & 35 \\
 & LoopMap~\cite{pan2026loopmap} & 69.4 & 88.4 & 98.7 & 12 & 77.7 & 86.1 & 97.6 & 86 \\
 & \quad$\hookrightarrow$ w/ \textbf{Ours} & \fst{86.2} & \fst{95.2} & \fst{99.5} & 14 & \fst{86.6} & \fst{91.5} & \fst{98.4} & 98 \\
\midrule
 & Mean & 29.1 & 64.7 & 93.6 & \phantom{0}7 & 58.6 & 71.8 & 93.2 & 30 \\
 & \quad$\hookrightarrow$ w/ \textbf{Ours} & \fst{83.4} & \fst{93.1} & \fst{98.3} & 11 & \fst{83.7} & \fst{89.3} & \fst{97.4} & 46 \\
\bottomrule
\end{tabular}}
\caption{\textbf{Our refinement on other 3DFMs.} Mean pose AUC and runtime in seconds per scene over the dataset groups of \Cref{tab:pose}. AUC@30 measures coarse accuracy. $\hookrightarrow$ w/: refines the 3DFM above. $\dag$: optimized inference (\Cref{sec:implementation}).}
\vspace{-1em}
\label{tab:other_3dfm}
\end{table}

\subsection{Visual Relocalization}
Given a map of images with known poses and intrinsics and a query with known intrinsics, we estimate the query pose. We retrieve the map images most similar to the query with MegaLoc~\cite{berton2025megaloc}, skip those within $3^\circ$ in viewing direction of one already kept~\cite{park2026diversity}, and run the 3DFM on the 20 best and the query. A Sim(3), estimated RANSAC-style~\cite{fischler1981random} from camera triplets and refitted on the inliers, carries the predicted cameras and depths into the map frame. Map images that disagree with it are replaced by the next retrieved ones, and the 3DFM and the Sim(3) run again. The map images then take their known poses and intrinsics, and our refinement (\Cref{sec:refinement}) fits only their depth. With the map fixed, our refinement then estimates only the query pose and depth. If fewer than four map images pair with the query, we repeat this on the 10 best-retrieved images.

\section{Experiments}
\label{sec:experiments}

\noindent\textbf{Implementation.}\label{sec:implementation}
We initialize from the \vomega~\cite{wang2026vggt} checkpoint at 416 pixels on the long side, recommended for benchmarking. We write custom Triton~\cite{tillet2019triton} kernels for the solver and for \vomega, whose inference also uses SageAttention~\cite{zhang2025sageattention}. Unless stated otherwise, every method runs on one NVIDIA RTX 4090 (24\,GB), and runtimes are end to end, 3DFM inference included.

All methods use their default settings. COLMAP and GLOMAP run on LoMa~\cite{nordstrom2026loma} matches, FastMap on SIFT~\cite{lowe2004distinctive}, and VGGSfM and LoMa run PyCOLMAP BA on their tracks. \textbf{Ours} is edge alignment alone, and \textbf{Ours+feat} adds the featuremetric stage.
\begin{table}[t]
\centering
\setlength{\tabcolsep}{2pt}
\resizebox{0.99\columnwidth}{!}{%
\begin{tabular}{l*{8}{c}}
\toprule
 & \multicolumn{2}{c}{4 views} & \multicolumn{2}{c}{8 views} & \multicolumn{2}{c}{16 views} & \multicolumn{2}{c}{32 views} \\
\cmidrule(lr){2-3} \cmidrule(lr){4-5} \cmidrule(lr){6-7} \cmidrule(lr){8-9}
Method & @3 & PSNR & @3 & PSNR & @3 & PSNR & @3 & PSNR \\
\midrule
GT poses & 100\phantom{.0} & 22.33 & 100\phantom{.0} & 25.20 & 100\phantom{.0} & 26.73 & 100\phantom{.0} & 26.24 \\
\midrule
COLMAP~\cite{schonberger2016structure} + LoMa~\cite{nordstrom2026loma} & \phantom{0}90.2 & 22.23 & \phantom{0}90.4 & \snd{25.07} & \snd{\phantom{0}90.8} & \snd{26.54} & \snd{\phantom{0}91.2} & \snd{26.06} \\
VGGT-$\Omega^{\dag}$~\cite{wang2026vggt} & \phantom{0}81.6 & 21.85 & \phantom{0}81.2 & 24.30 & \phantom{0}80.8 & 25.40 & \phantom{0}80.8 & 24.74 \\
\quad$\hookrightarrow$ w/ LoMa~\cite{nordstrom2026loma} & \phantom{0}89.6 & \snd{22.24} & \phantom{0}89.3 & 25.00 & \phantom{0}89.3 & 26.42 & \phantom{0}88.6 & 25.78 \\
\quad$\hookrightarrow$ w/ GGPT~\cite{chen2026ggpt} & \snd{\phantom{0}90.4} & 22.07 & \snd{\phantom{0}90.6} & 24.80 & \phantom{0}90.7 & 26.21 & \phantom{0}89.2$^{\ddag}$ & 25.65 \\
\quad$\hookrightarrow$ w/ EPO~\cite{durso2026epo} & \phantom{0}82.7 & 22.21 & \phantom{0}83.3 & 24.97 & \phantom{0}84.1 & 26.37 & \phantom{0}85.3 & 25.82 \\
\quad$\hookrightarrow$ w/ \textbf{Ours} & \fst{\phantom{0}91.1} & \fst{22.33} & \fst{\phantom{0}91.4} & \fst{25.16} & \fst{\phantom{0}92.1} & \fst{26.68} & \fst{\phantom{0}91.4} & \fst{26.19} \\
\bottomrule
\end{tabular}}
\caption{\textbf{Sparse views on DL3DV~\cite{ling2024dl3dv}.} Mean pose AUC@3 and PSNR with ReSplat~\cite{xu2026resplat} over 140 scenes. $\hookrightarrow$ w/ and $\dag$ as in \Cref{tab:other_3dfm}. $\ddag$: run on an NVIDIA H200 with 141\,GB due to OOM.}
\vspace{-1em}
\label{tab:dl3dv_sparse}
\end{table}

\begin{table*}[t]
\centering
\setlength{\tabcolsep}{3pt}
\resizebox{\textwidth}{!}{%
\begin{tabular}{cl*{10}{>{\centering\arraybackslash}p{3em}}p{0.8em}*{7}{>{\centering\arraybackslash}p{3em}}}
\toprule
 & & \multicolumn{10}{c}{Indoor -- ATE (cm)} & & \multicolumn{7}{c}{Outdoor -- ATE (m)} \\
\cmidrule(lr){3-12} \cmidrule(lr){14-20}
 & & \multicolumn{2}{c}{TUM fr1~\cite{sturm2012benchmark}} & \multicolumn{2}{c}{ETH3D~\cite{schops2019bad}} & \multicolumn{2}{c}{Replica~\cite{straub2019replica}} & \multicolumn{2}{c}{7-Scenes~\cite{shotton2013scene}} & \multicolumn{2}{c}{EuRoC~\cite{burri2016euroc}} & & \multicolumn{2}{c}{T\&T~\cite{knapitsch2017tanks, chen2026geometric}} & \multicolumn{2}{c}{Oxford Sp.~\cite{tao2026oxford}} & \multicolumn{3}{c}{KITTI~\cite{geiger2013vision}} \\
\cmidrule(lr){3-4} \cmidrule(lr){5-6} \cmidrule(lr){7-8} \cmidrule(lr){9-10} \cmidrule(lr){11-12} \cmidrule(lr){14-15} \cmidrule(lr){16-17} \cmidrule(lr){18-20}
 & Method & ATE & FPS & ATE & FPS & ATE & FPS & ATE & FPS & ATE & FPS &  & ATE & FPS & ATE & FPS & ATE & ATE$^{\S}$ & FPS \\
\midrule
 & StreamVGGT~\cite{streamVGGT}
    & 18.39 & \phantom{0}2.6 & 3.73 & \phantom{0}3.1 & 16.03 & \phantom{00}3.3 & 7.64 & \phantom{00}2.6 & OOM & -- &  & 0.31$^{(4)}$ & \phantom{0}2.9 & 32.86 & \phantom{00}2.4 & 207.43 & \phantom{0}$\times$ & 44.5 \\
 & ViSTA-SLAM~\cite{zhang2026vistaslam}
    & \phantom{0}6.18 & \phantom{0}6.8 & 9.48 & \phantom{0}7.0 & 12.93 & \phantom{0}16.2 & 5.47 & \phantom{0}15.1 & 152.53 & 13.3 &  & 2.96 & \phantom{0}1.8 & 22.02 & \phantom{0}26.6 & 150.67 & 133.78 & 12.4 \\
 & VGGT-Long ~\cite{deng2025vggtlongchunkitloop}
    & \phantom{0}8.24 & \phantom{0}2.1 & 6.38 & \phantom{0}2.5 & \phantom{0}7.07 & \phantom{00}3.6 & 6.75 & \phantom{00}2.2 & \phantom{0}43.96 & \phantom{0}2.6 &  & 1.96 & \phantom{0}2.3 & 11.07 & \phantom{00}2.0 & \phantom{0}25.76 & \phantom{0}14.47 & \phantom{0}5.3 \\
 & DROID-SLAM~\cite{teed2021droidslam,veicht2024geocalib}
    & \phantom{0}6.22 & 23.0 & 1.57 & 22.6 & 12.03 & \phantom{0}44.6 & 1.93 & \phantom{0}36.5 & \phantom{0}20.54 & 23.1 &  & 1.19 & \phantom{0}8.8 & 21.32 & \phantom{0}27.4 & 142.65 & \phantom{0}$\times$ & 16.1 \\
 & MASt3R-SLAM~\cite{murai2025mast3rslam}
    & \phantom{0}6.08 & 22.3 & 6.58 & 19.1 & \phantom{0}4.48 & \phantom{0}20.3 & 4.52 & \phantom{0}24.1 & \phantom{0}21.01 & 18.2 &  & 2.40 & \phantom{0}5.8 & 16.61 & \phantom{0}13.6 & \phantom{0}27.68 & \phantom{0}$\times$ & 11.5 \\
 & LingBot-Map ~\cite{chen2026geometric}
    & \phantom{0}4.51 & 10.4 & 6.21 & 10.2 & \phantom{0}5.07 & \phantom{0}11.0 & 4.13 & \phantom{00}7.6 & \phantom{0}44.21 & 12.3 &  & 0.57 & \phantom{0}7.3 & \phantom{0}9.03 & \phantom{0}12.4 & \phantom{0}32.99 & \phantom{0}$\times$ & 11.7 \\
 & VGGT-SLAM 2.0~\cite{maggio2025vggt-slam2}
    & \phantom{0}4.12 & 72.4 & 2.64 & 75.2 & \phantom{0}3.99 & \phantom{0}87.3 & 3.12 & \phantom{0}78.4 & \phantom{0}35.48 & 85.6 &  & 2.36 & 13.3 & 14.08 & \phantom{0}52.8 & \phantom{0}79.77 & \phantom{0}75.12 & 57.7 \\
 & \quad$\hookrightarrow$ w/ VGGT-$\Omega$~\cite{wang2026vggt}
    & \phantom{0}2.82 & 28.1 & 1.29 & 25.2 & \phantom{0}1.08 & \phantom{0}43.3 & 3.22 & \phantom{0}27.1 & \phantom{00}9.83 & 51.0 &  & 0.50 & \phantom{0}4.3 & \phantom{0}1.88 & \phantom{0}48.3 & \phantom{0}25.92 & \phantom{0}19.99 & 28.6 \\
 & SLAM-Former~\cite{slam-former}
    & \phantom{0}3.99 & 11.0 & 1.95 & 11.3 & \phantom{0}2.92 & \phantom{0}10.4 & 3.24 & \phantom{0}11.6 & \phantom{0}38.51 & \phantom{0}7.5 &  & 0.80 & \phantom{0}3.1 & 22.29$^{(2)}$ & \phantom{00}6.3 & 186.70$^{(3)}$ & \phantom{0}$\times$ & \phantom{0}2.6 \\
 & AMB3R-SLAM ~\cite{wang2026amb3rslam}
    & \fst{\phantom{0}2.26} & 13.8 & 4.52 & \phantom{0}9.4 & \phantom{0}1.36 & \phantom{0}10.8 & 1.74 & \phantom{00}8.4 & \phantom{00}8.77 & 10.4 &  & 0.48 & \phantom{0}5.3 & \phantom{0}2.17 & \phantom{00}9.0 & \fst{\phantom{0}13.27} & \fst{\phantom{00}9.38} & 13.6 \\
 & ViPE~\cite{huang2025vipe}
    & \phantom{0}4.85 & \phantom{0}8.7 & 1.53 & 10.1 & \phantom{0}1.59 & \phantom{0}14.8 & \snd{1.31} & \phantom{0}15.1 & \phantom{0}51.27 & \phantom{0}7.0 &  & 0.65 & \phantom{0}1.3 & \phantom{0}3.32 & \phantom{00}6.4 & \phantom{0}34.76 & \phantom{0}$\times$ & \phantom{0}4.7 \\
 & BLASt3R~\cite{leroy2026blast3r}
    & \phantom{0}3.07 & \phantom{0}1.8 & \snd{1.24} & \phantom{0}1.7 & \snd{\phantom{0}0.94} & \phantom{00}2.3 & 1.45 & \phantom{00}2.0 & \snd{\phantom{00}8.36} & \phantom{0}1.7 &  & \snd{0.44} & \phantom{0}1.6 & 33.11$^{(1)}$ & \phantom{00}0.9 & 159.51 & \phantom{0}$\times$ & \phantom{0}2.2 \\
 & Solv3R~\cite{kwak2026solv3r}
    & \phantom{0}3.81 & \phantom{0}9.2 & 1.57 & 10.9 & \phantom{0}2.69 & \phantom{0}10.0 & 2.60 & \phantom{0}9.8 & \phantom{0}17.27 & \phantom{0}8.6 &  & 0.63 & 10.5 & 21.69 & \phantom{00}5.4 & 113.25 & \phantom{0}88.61 & 13.0 \\
\midrule
   & VGGT-$\Omega^{\dag}$~\cite{wang2026vggt}
    & \phantom{0}3.33 & 38.6 & 1.33 & 74.2 & \phantom{0}1.80 & 176.7 & 1.62 & 116.0 & \phantom{00}9.31 & 72.2 &  & \snd{0.44} & 23.5 & \snd{\phantom{0}1.38} & 108.0 & \phantom{0}25.65 & \phantom{0}11.48 & 66.1 \\
 & \quad$\hookrightarrow$ w/ \textbf{Ours}
    & \snd{\phantom{0}2.62} & 12.3 & \fst{0.97} & 24.4 & \fst{\phantom{0}0.39} & \phantom{0}65.2 & \fst{1.03} & \phantom{0}36.2 & \fst{\phantom{00}4.73} & 16.4 &  & \fst{0.40} & \phantom{0}6.6 & \fst{\phantom{0}1.22} & \phantom{0}35.3 & \snd{\phantom{0}22.73} & \snd{\phantom{0}10.83} & 22.6 \\
\bottomrule
\end{tabular}}
\caption{\textbf{Online reconstruction.} ATE RMSE of the keyframe poses each method outputs, and frames per second (FPS) over all input frames, model loading excluded, on one NVIDIA H100 (80\,GB). $\dag$ and our rows: optimized \vomega inference (\Cref{sec:implementation}); VGGT-SLAM~2.0 uses the official one. VGGT-$\Omega$: our pipeline without the refinement. $^{\S}$: each window or submap is scaled to the ground truth (GT) when it joins the map. $\times$: no support for input scale. $^{(n)}$: fails on $n$ scenes of the dataset, averaged over the others and not ranked. }
\vspace{-1em}
\label{tab:slam}
\end{table*}

\subsection{Offline Reconstruction}
\vspace{-0.4em}
We report the Area Under the recall Curve (AUC) of the maximum relative rotation and translation \mbox{angular error}. The reference poses of ETH3D~\cite{schops2017eth3d} and DTU~\cite{aanaes2016dtu} come from laser scans and a calibrated robotic arm, so we report AUC@1. We also use TerraSky3D~\cite{durso2026terrasky}, ScanNet++~\cite{yeshwanth2023scannetpp, Lin2026DepthAnything3}, Mip-NeRF 360~\cite{barron2022mipnerf360}, Tanks and Temples (T\&T)~\cite{knapitsch2017tanks}, and 7-Scenes~\cite{shotton2013scene}, whose reference poses come from COLMAP runs with the full image sets. Hence, we report AUC@3 and AUC@5. 
On ETH3D and DTU (\Cref{tab:pose}, left), our method is on par with the strongest baselines at about a tenth of their runtime. On the other five datasets (right), it matches or exceeds every baseline in its default settings while running about 16$\times$ faster than COLMAP+LoMa.
In NVS (\Cref{tab:nvs}), renders from our poses match or exceed every baseline.

\vspace{0.5em}
\noindent\textbf{Geometry.}
On per-image depth maps (\Cref{tab:depth}), our method improves both the AbsRel (AR) and the $\delta_{1.05}$ of \vomega on all three datasets without losing coverage, and is more accurate than GGPT~\cite{chen2026ggpt} on ScanNet++ and T\&T.

\vspace{0.5em}
\noindent\textbf{Other 3DFMs.}
Unchanged, our method lifts all six 3DFMs of \Cref{tab:other_3dfm} to over 80 AUC@1, from below 25, or from 69.4 for LoopMap~\cite{pan2026loopmap}, so even a stronger 3DFM still benefits.

\vspace{0.5em}
\noindent\textbf{Sparse Views.}
We also test a sparse-view setting on DL3DV~\cite{ling2024dl3dv} (\Cref{tab:dl3dv_sparse}), following the protocol of ReSplat~\cite{xu2026resplat} with twice the window size, which makes the views sparser. From 4 to 32 views, our method has the highest pose AUC@3 and PSNR among the compared methods.

\subsection{Online Reconstruction}
\vspace{-0.4em}

We evaluate on five indoor datasets, TUM fr1~\cite{sturm2012benchmark}, ETH3D SLAM~\cite{schops2019bad}, Replica~\cite{straub2019replica}, 7-Scenes~\cite{shotton2013scene}, and EuRoC~\cite{burri2016euroc}, and on three outdoor ones, T\&T~\cite{knapitsch2017tanks}, Oxford Spires~\cite{tao2026oxford}, and KITTI~\cite{geiger2013vision}, against 12 SLAM baselines. We report the Absolute Trajectory Error (ATE) and the FPS.

\begin{table}[t]
\centering
\setlength{\tabcolsep}{2pt}
\resizebox{\columnwidth}{!}{%
\begin{tabular}{cl*{4}{cc}}
\toprule
& & \multicolumn{2}{c}{7-Scenes~\cite{shotton2013scene}} & \multicolumn{2}{c}{Indoor-6~\cite{do2022indoor6}} & \multicolumn{2}{c}{Cambridge~\cite{kendall2015posenet}} & \multicolumn{2}{c}{LaMAR~\cite{sarlin2022lamar}} \\
\cmidrule(lr){3-4} \cmidrule(lr){5-6} \cmidrule(lr){7-8} \cmidrule(lr){9-10}
& Method & 5\,cm/5$^\circ$ & s & 5\,cm/5$^\circ$ & s & 50\,cm/5$^\circ$ & s & 1\,m/5$^\circ$ & s \\
\midrule
\multirow{4}{*}{\rotatebox{90}{Classic}} & HLoc+LightGlue~\cite{sarlin2019coarse,lindenberger2023lightglue} & 86.1 & 0.15 & 73.2 & 0.17 & \fst{95.1} & 0.16 & 64.3 & 0.24 \\
& HLoc+LoMa~\cite{sarlin2019coarse,nordstrom2026loma} & 86.0 & 0.46 & 86.0 & 0.54 & 93.8 & 0.42 & 77.3 & 0.48 \\
& Local triang.+LightGlue~\cite{panek2026guide,lindenberger2023lightglue} & 84.2 & 0.22 & 64.0 & 0.20 & 92.6 & 0.33 & 55.3 & 0.31 \\
& Local triang.+LoMa~\cite{panek2026guide,nordstrom2026loma} & 87.7 & 1.08 & 84.3 & 1.02 & 93.8 & 0.97 & 71.1 & 0.96 \\
\midrule
\multirow{3}{*}{\rotatebox{90}{SCR}} & ACE~\cite{brachmann2023ace} & 96.8 & 0.01 & 37.3 & 0.23 & 82.8 & 0.04 & \phantom{0}0.0 & 0.14 \\
& GLACE~\cite{wang2024glace} & 95.4 & 0.02 & 43.7 & 0.07 & 92.7 & 0.02 & \phantom{0}0.0 & 0.17 \\
& ACE-G~\cite{bruns2025aceg} & 83.9 & 0.02 & 66.2 & 0.02 & 80.9 & 0.03 & \phantom{0}1.3 & 0.03 \\
\midrule
\multirow{4}{*}{\rotatebox{90}{3DFM}} & Reloc3r~\cite{dong2025reloc3r} & 78.7 & 0.21 & 47.4 & 0.23 & 64.2 & 0.22 & 49.3 & 0.25 \\
& \vomega~\cite{wang2026vggt} & 94.6 & 0.16 & 85.2 & 0.19 & 81.3 & 0.17 & 55.6 & 0.20 \\
& \quad$\hookrightarrow$ w/ \textbf{Ours} & \snd{97.7} & 0.50 & \fst{90.3} & 0.53 & 94.4 & 0.50 & \snd{78.8} & 0.85 \\
& \quad$\hookrightarrow$ w/ \textbf{Ours+feat} & \fst{98.0} & 0.56 & \snd{90.1} & 0.60 & \snd{94.9} & 0.58 & \fst{79.0} & 0.88 \\
\bottomrule
\end{tabular}}
\caption{\textbf{Visual relocalization.} Recall of queries within both position and rotation thresholds, averaged over scenes. Median time per query, with retrieval. \vomega: our pipeline unrefined.
}
\vspace{-1em}
\label{tab:reloc_full}
\end{table}

Our method has the lowest ATE on six of the eight datasets (\Cref{tab:slam}, \Cref{fig:online_reconstruction}) and is second on TUM and KITTI, behind AMB3R-SLAM~\cite{wang2026amb3rslam}. On KITTI, the gap comes mostly from scale drift and shrinks from 9.5 to 1.5\,m given the scale, at 1.7$\times$ its FPS. Our refinement lowers the mean ATE of \vomega on every dataset (\Cref{tab:slam}) and beats VGGT-SLAM~2.0 with the same 3DFM.

\subsection{Visual Relocalization}
In \Cref{tab:reloc_full}, we evaluate on 7-Scenes~\cite{shotton2013scene}, \mbox{Indoor-6}~\cite{do2022indoor6}, Cambridge~\cite{kendall2015posenet}, and LaMAR~\cite{sarlin2022lamar}. \vomega with our refinement is the best method on all of them but Cambridge, where it trails HLoc~\cite{sarlin2019coarse,lindenberger2023lightglue} by 0.2 points.

\begin{table}[t]
\centering
\setlength{\tabcolsep}{3pt}
\resizebox{\columnwidth}{!}{%
\begin{tabular}{cl*{8}{c}}
\toprule
 & & \multicolumn{3}{c}{ETH3D~\cite{schops2017eth3d}} & \multicolumn{3}{c}{DTU~\cite{aanaes2016dtu}} & \multicolumn{2}{c}{Mean}\\
\cmidrule(lr){3-5} \cmidrule(lr){6-8} \cmidrule(lr){9-10}
 & Method & @1 & @5 & s & @1 & @5 & s & @1 & @5 \\
\midrule
& VGGT-$\Omega^{\dag}$~\cite{wang2026vggt} & 23.1 & 68.7 & 2 & 21.2 & 81.7 & 2 & 22.2 & 75.2 \\
& Edge alignment of EPO~\cite{durso2026epo} & 47.5 & 85.1 & 4 & 49.1 & 86.9 & 3 & 48.3 & 86.0 \\
& + Explicit parametrization and LM & 60.2 & 89.7 & 3 & 70.1 & 93.9 & 3 & 65.2 & 91.8 \\

\midrule
& + Fine stage, fixed thresholds & 58.4 & 89.0 & 5 & 54.1 & 89.2 & 5 & 56.3 & 89.1 \\
& + Threshold annealing & 67.3 & 91.5 & 7 & 63.6 & 91.5 & 6 & 65.5 & 91.5 \\
& + Oriented fields & 72.1 & 92.8 & 8 & 68.1 & 93.0 & 7 & 70.1 & 92.9 \\
& + Tangent residual & 75.2 & 93.5 & 8 & 68.5 & 93.3 & 8 & 71.9 & 93.4 \\
& + Photometric shift & 76.6 & 93.8 & 8 & 68.9 & 93.5 & 8 & 72.8 & 93.7 \\
& + Explicit parametrization and LM & 84.7 & 96.2 & 5 & 83.9 & 96.7 & 5 & 84.3 & 96.5 \\
\rowcolor{finalrow}
& + Warm start (\textbf{Ours}) & 86.4 & 96.8 & 4 & 84.1 & 96.8 & 5 & 85.3 & 96.8 \\
\rowcolor{finalrow}
& + Featuremetric stage (\textbf{Ours+feat}) & 87.4 & 97.0 & 7 & 85.0 & 97.0 & 8 & 86.2 & 97.0 \\

\bottomrule
\end{tabular}}
\caption{\textbf{Ablation.} Each row adds to the one above. Ours in green. $\dag$ as in \Cref{tab:pose}. Pose AUC and runtime (s).}
\vspace{-1em}
\label{tab:ablation}
\end{table}

\subsection{Ablation}
On mean AUC@1 of \Cref{tab:ablation}, against discretization, the fine stage adds 8.0, threshold annealing 9.2, tangent residuals 1.8, and photometric shift 0.9. Against ambiguity, oriented fields add 4.6, and against ill-conditioning, explicit parametrization and LM add 11.5, and the warm start 1.0.

\section{Conclusion}
\label{sec:conclusion}

We showed that edge alignment on a frozen 3DFM can reach the precision of feature-based SfM without keypoint matching or tracks. Addressing the ambiguity, discretization, and conditioning of edge alignment lifts it from 47.5 to 86.4 AUC@1 on ETH3D. The same refinement brings six 3DFMs above 80 AUC@1 on average and serves offline and online reconstruction and visual relocalization. A better 3DFM can be plugged in without retraining, and learning edge maps for alignment is a natural next step. We will release our code to support future research and applications.

\vspace{0.5em}
\noindent\textbf{Limitations.}
Our method is a refiner, so it inherits the failures of its initialization. Cameras that the 3DFM places far from their true pose are not recovered, and weakly connected cameras might be refined less precisely or not at all.

\vspace{0.5em}
{\noindent\textbf{Acknowledgments.}
We thank Giacomo Cirò, Zador Pataki, and Philipp Lindenberger for helpful discussions.\par}

\clearpage
\maketitlesupplementary
\section*{Contents}
\label{sec:supp_contents}
{\small\noindent
\noindent\hyperref[sec:supp_scalability]{\textbf{\phantom{0}\ref*{sec:supp_scalability}~~Scalability}}: up to 1874 images.\nobreak\hfill\pageref{sec:supp_scalability}\par
\noindent\hyperref[sec:supp_abl_all]{\textbf{\phantom{0}\ref*{sec:supp_abl_all}~~Extended Ablation}}: offline and online.\nobreak\hfill\pageref{sec:supp_abl_all}\par
\noindent\hyperref[sec:supp_results]{\textbf{\phantom{0}\ref*{sec:supp_results}~~Detailed Results}}: errors, seeds, KITTI scale.\nobreak\hfill\pageref{sec:supp_results}\par
\noindent\hyperref[sec:supp_qualitative]{\textbf{\ref*{sec:supp_qualitative}~~Qualitative Results}}: renders, trajectories.\nobreak\hfill\pageref{sec:supp_qualitative}\par
\noindent\hyperref[sec:supp_refinement]{\textbf{\ref*{sec:supp_refinement}~~Refinement Details}}: rounds, dense depth.\nobreak\hfill\pageref{sec:supp_refinement}\par
\noindent\hyperref[sec:supp_pipelines]{\textbf{\ref*{sec:supp_pipelines}~~Pipelines}}: online, relocalization.\nobreak\hfill\pageref{sec:supp_pipelines}\par
\noindent\hyperref[sec:supp_protocols]{\textbf{\ref*{sec:supp_protocols}~~Protocols and Baselines}}: datasets, metrics, settings.\nobreak\hfill\pageref{sec:supp_protocols}\par
\noindent\hyperref[sec:supp_gui]{\textbf{\ref*{sec:supp_gui}~~Graphical Interface}}: to be released with our code.\nobreak\hfill\pageref{sec:supp_gui}\par
}
\suppressfloats[t]  %

\section{Scalability}
\label{sec:supp_scalability}

\label{sec:supp_scaling}
\label{sec:supp_large}

\begin{figure*}[t]
\centering
\includegraphics[width=0.95\textwidth]{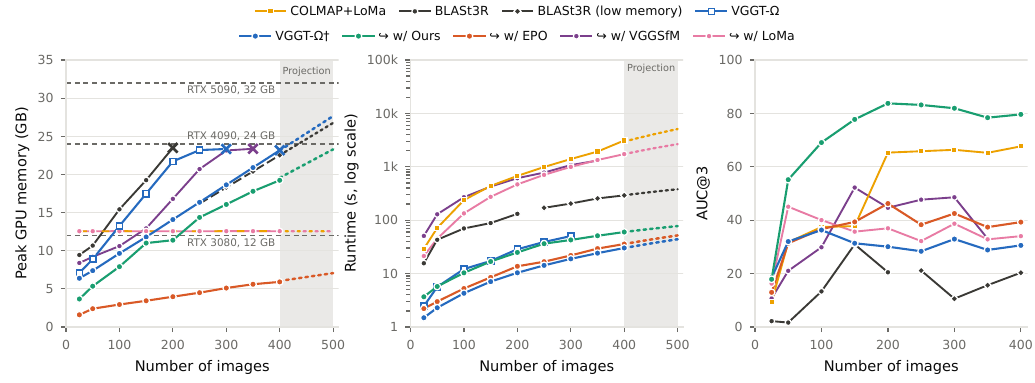}
\caption{\textbf{Scaling with the number of images} on one TerraSky3D~\cite{durso2026terrasky} scene. $\dag$: optimized inference (\Cref{sec:implementation}). $\hookrightarrow$ w/: refines VGGT-$\Omega^{\dag}$, runtime included, memory not. $\times$: out of memory at the next size. Gray: linear (memory) and quadratic (runtime) projection.}
\label{fig:supp_scaling}
\vspace{-0.3em}
\end{figure*}

\noindent\textbf{Within One Pass.}
On an RTX 4090, up to 400 images fit in one \vomega pass with our optimized inference, against 300 with the official code (\Cref{fig:supp_scaling}). Our refinement adds no memory on top of it, since its peak is lower (19.2 against 23.2\,GB at 400 images). At 400 images, our method takes 60\,s, against 52 minutes for COLMAP+LoMa, 54\% of them for the LoMa features and matches, and 30\,s for \vomega. We test on one scene, but expect similar runtime and memory on others.

\vspace{0.5em}
\noindent\textbf{Beyond One Pass.}
Larger scenes are reconstructed in chunks. We group the images by their MegaLoc~\cite{berton2025megaloc} descriptors into chunks of at most 100, a quarter of each shared with similar chunks, and run \vomega and our refinement on each. Image pairs are checked again at the refined cameras (\Cref{sec:preliminaries}), and chunks are split where too few pairs agree. They are then merged through their shared images by rotation and similarity averaging~\cite{pan2026gluemap}. Last, our refinement runs in overlapping windows of 250 images, and the few cameras that agree with almost none of their most similar images are left out. On the four scenes of Zip-NeRF~\cite{barron2023zipnerf}, with 990 to 1874 images, our method keeps 96.4 to 99.7\% of the images and takes 7 to 13 minutes (\Cref{tab:supp_large}). COLMAP+LoMa is slightly more accurate, at higher runtime and \textit{without} dense depth. Beyond 1000 images, COLMAP switches its bundle adjustment from a direct to an iterative solver, which may explain the jump in runtime.

\begin{table}[t]
\centering
\setlength{\tabcolsep}{4pt}
\resizebox{\columnwidth}{!}{%
\begin{tabular}{lc*{3}{c}r*{3}{c}r}
\toprule
 & & \multicolumn{4}{c}{\textbf{Ours}} & \multicolumn{4}{c}{COLMAP~\cite{schonberger2016structure} + LoMa~\cite{nordstrom2026loma}} \\
\cmidrule(lr){4-5} \cmidrule(lr){8-9}
Scene & Images & Kept\,\% & @3 & @10 & Time & Kept\,\% & @3 & @10 & Time \\
\midrule
NYC & \phantom{0}990 & 99.7 & 97.0 & 99.1 & 7m & 100.0 & 97.3 & 99.2 & 19m \\
Berlin & 1511 & 97.8 & 93.4 & 98.0 & 13m & 100.0 & 93.4 & 98.0 & 3h 11m \\
Alameda & 1734 & 96.4 & 95.7 & 98.7 & 11m & 100.0 & 96.8 & 99.0 & 4h 15m \\
London & 1874 & 98.4 & 95.1 & 98.4 & 13m & 100.0 & 96.8 & 99.1 & 4h \phantom{0}6m \\
\bottomrule
\end{tabular}}
\caption{\textbf{Scenes larger than one pass.} Pose AUC over the images kept and end-to-end runtime on Zip-NeRF~\cite{barron2023zipnerf}.}
\label{tab:supp_large}
\end{table}
\section{Extended Ablation}
\label{sec:supp_abl_all}

\subsection{Offline}
\label{sec:supp_ablations}

\noindent\textbf{Leave-One-Out.}
We extend \Cref{tab:ablation} with TerraSky3D and remove the main components of \textbf{Ours} one at a time (\Cref{tab:supp_loo}). 
All help on ETH3D and TerraSky3D, while on DTU only the fine stage, oriented fields, and annealing add over 0.2 AUC@1. %

\begin{table}[t]
\centering
\footnotesize
\setlength{\tabcolsep}{3pt}
\begin{tabular}{@{}l*{6}{>{\centering\arraybackslash}p{2.1em}}@{}}
\toprule
 & \multicolumn{2}{c}{ETH3D} & \multicolumn{2}{c}{DTU} & \multicolumn{2}{c}{TerraSky3D}\\
\cmidrule(lr){2-3} \cmidrule(lr){4-5} \cmidrule(lr){6-7}
Method & @1 & @5 & @1 & @5 & @3 & @5 \\
\midrule
\rowcolor{finalrow}
\textbf{Ours} & 86.4 & 96.8 & 84.1 & 96.8 & 91.2 & 94.4 \\
\midrule
w/o fine stage & 62.7 & 90.0 & 73.9 & 94.7 & 85.7 & 90.8 \\
w/o oriented fields & 80.8 & 94.6 & 83.4 & 96.5 & 88.4 & 92.2 \\
w/o threshold annealing & 80.9 & 95.7 & 82.5 & 96.5 & 90.3 & 93.7 \\
w/o tangent residual & 81.0 & 95.2 & 84.0 & 96.8 & 90.8 & 94.2 \\
w/o photometric shift & 84.4 & 96.1 & 84.0 & 96.8 & 90.9 & 94.2 \\
w/o warm start & 84.7 & 96.2 & 83.9 & 96.7 & 90.9 & 94.2 \\
w/o mutual check & 84.8 & 96.2 & 84.1 & 96.8 & 90.7 & 94.1 \\
\bottomrule
\end{tabular}
\caption{\textbf{Leave-one-out.} Pose AUC of our method (Ours in \Cref{tab:ablation}) with one main component removed at a time.}
\label{tab:supp_loo}
\end{table}

\begin{table}[t]
\centering
\footnotesize
\setlength{\tabcolsep}{6pt}
\begin{tabular}{@{}lccc@{}}
\toprule
 & ETH3D & DTU & TerraSky3D \\
Method & @1 & @1 & @3 \\
\midrule
EPO~\cite{durso2026epo} & 47.5 & 49.1 & 78.3 \\
\quad$\hookrightarrow$ w/ our parametrization and LM & 60.2 & 70.1 & 84.0 \\
\quad$\hookrightarrow$ w/ our edge components & 76.6 & 68.9 & 83.9 \\
\quad$\hookrightarrow$ w/ both & 84.7 & 83.9 & 90.9 \\
\bottomrule
\end{tabular}
\caption{\textbf{LM and edge components.} Pose AUC of EPO with our parametrization and LM, our edge components, and both.}
\label{tab:supp_solver_edges}
\end{table}

\vspace{0.5em}
\noindent\textbf{LM and Edge Components.}
\Cref{tab:supp_solver_edges} adds to EPO the two groups of \Cref{tab:ablation}, the LM group (explicit parametrization and LM, with mutual check and softened gate) and the edge components (fine stage to photometric shift), without warm start. On ETH3D, LM adds 12.7 AUC@1, the edge components 29.1, and both 37.2.

\begin{table}[t]
\centering
\footnotesize
\setlength{\tabcolsep}{4pt}
\begin{tabular}{@{}lcccc@{}}
\toprule
Method & AUC@1 & AUC@3 & AUC@5 & s \\
\midrule
\vomega~\cite{wang2026vggt} & 23.1 & 55.5 & 68.7 & 2.3 \\
\quad$\hookrightarrow$ w/ feat. only, one size & 32.3 & 59.7 & 71.3 & 6.7 \\
\quad$\hookrightarrow$ w/ feat. only, coarse to fine & 71.0 & 82.7 & 87.6 & 9.9 \\
\quad$\hookrightarrow$ w/ \textbf{Ours} & 86.4 & 94.8 & 96.8 & 4.4 \\
\quad$\hookrightarrow$ w/ \textbf{Ours+feat} & 87.4 & 95.2 & 97.0 & 6.6 \\
\bottomrule
\end{tabular}
\caption{\textbf{Featuremetric stage alone} on ETH3D~\cite{schops2017eth3d}. Pose AUC and runtime. Feat. only: without our edge stages.}
\vspace{-1.5em}
\label{tab:supp_featonly}
\end{table}

\begin{table*}[t]
\centering
\setlength{\tabcolsep}{3pt}
\resizebox{\textwidth}{!}{%
\begin{tabular}{cl*{10}{>{\centering\arraybackslash}p{3em}}p{0.8em}*{7}{>{\centering\arraybackslash}p{3em}}}
\toprule
 & & \multicolumn{10}{c}{Indoor -- ATE (cm)} & & \multicolumn{7}{c}{Outdoor -- ATE (m)} \\
\cmidrule(lr){3-12} \cmidrule(lr){14-20}
 & & \multicolumn{2}{c}{TUM fr1~\cite{sturm2012benchmark}} & \multicolumn{2}{c}{ETH3D~\cite{schops2019bad}} & \multicolumn{2}{c}{Replica~\cite{straub2019replica}} & \multicolumn{2}{c}{7-Scenes~\cite{shotton2013scene}} & \multicolumn{2}{c}{EuRoC~\cite{burri2016euroc}} & & \multicolumn{2}{c}{T\&T~\cite{chen2026geometric,knapitsch2017tanks}} & \multicolumn{2}{c}{Oxford Sp.~\cite{tao2026oxford}} & \multicolumn{3}{c}{KITTI~\cite{geiger2013vision}} \\
\cmidrule(lr){3-4} \cmidrule(lr){5-6} \cmidrule(lr){7-8} \cmidrule(lr){9-10} \cmidrule(lr){11-12} \cmidrule(lr){14-15} \cmidrule(lr){16-17} \cmidrule(lr){18-20}
GPU & Method & ATE & FPS & ATE & FPS & ATE & FPS & ATE & FPS & ATE & FPS &  & ATE & FPS & ATE & FPS & ATE & ATE$^\S$ & FPS \\
\midrule
\textcolor{gray}{5090} & \textcolor{gray}{Ours (keyframes)}
    & \textcolor{gray}{2.59} & \textcolor{gray}{15.6} & \textcolor{gray}{0.99} & \textcolor{gray}{32.7} & \textcolor{gray}{0.39} & \textcolor{gray}{\phantom{0}86.4} & \textcolor{gray}{1.04} & \textcolor{gray}{\phantom{0}47.3} & \textcolor{gray}{\phantom{0}4.07} & \textcolor{gray}{21.9} &  & \textcolor{gray}{0.40} & \textcolor{gray}{\phantom{0}7.9} & \textcolor{gray}{1.42} & \textcolor{gray}{\phantom{0}44.3} & \textcolor{gray}{23.03} & \textcolor{gray}{10.65} & \textcolor{gray}{28.9} \\
\midrule
\multirow{4}{*}{H100} & Ours (keyframes)
    & 2.62 & 12.3 & 0.97 & 24.4 & 0.39 & \phantom{0}65.2 & 1.03 & \phantom{0}36.2 & \phantom{0}4.73 & 16.4 &  & 0.40 & \phantom{0}6.6 & 1.22 & \phantom{0}35.3 & 22.73 & 10.83 & 22.6 \\
 & \quad w/o refinement
    & 3.33 & 38.6 & 1.33 & 74.2 & 1.80 & 176.7 & 1.62 & 116.0 & \phantom{0}9.31 & 72.2 &  & 0.44 & 23.5 & 1.38 & 108.0 & 25.65 & 11.48 & 66.1 \\
 & \quad w/o loop refinement
    & 3.87 & 21.9 & 1.22 & 40.1 & 1.11 & \phantom{0}91.2 & 1.11 & \phantom{0}54.2 & \phantom{0}9.90 & 36.4 &  & 0.43 & 11.8 & 1.33 & \phantom{0}57.4 & 21.90 & \phantom{0}9.03 & 32.5 \\
 & \quad w/o loop closure
    & 5.62 & 32.3 & 1.72 & 55.4 & 1.03 & 102.4 & 1.28 & \phantom{0}63.6 & 37.43 & 48.7 &  & 0.66 & 14.8 & 4.77 & \phantom{0}74.3 & 35.49 & 15.23 & 38.4 \\
\midrule
H100 & Ours (all frames)
    & 2.47 & 12.0 & 0.98 & 23.8 & 0.44 & \phantom{0}60.9 & 1.07 & \phantom{0}33.9 & \phantom{0}5.58 & 16.4 &  & 0.36 & \phantom{0}6.6 & 1.15 & \phantom{0}33.0 & 22.54 & 11.34 & 21.8 \\
\bottomrule
\end{tabular}}

\caption{\textbf{Ablation of the online pipeline.} Mean ATE and FPS per dataset. $\S$ as in \Cref{tab:slam}.}
\label{tab:slam_ablation}
\vspace{-1em}
\end{table*}

\begin{table*}[t]
\centering
\setlength{\tabcolsep}{3pt}
\resizebox{\textwidth}{!}{%
\begin{tabular}{cl*{21}{>{\centering\arraybackslash}p{2.3em}}}
\toprule
 & & \multicolumn{3}{c}{ETH3D~\cite{schops2017eth3d}} & \multicolumn{3}{c}{DTU~\cite{aanaes2016dtu}} & \multicolumn{3}{c}{TerraSky3D~\cite{durso2026terrasky}} & \multicolumn{3}{c}{ScanNet++~\cite{yeshwanth2023scannetpp}} & \multicolumn{3}{c}{Mip-NeRF~\cite{barron2022mipnerf360}} & \multicolumn{3}{c}{T\&T~\cite{knapitsch2017tanks}} & \multicolumn{3}{c}{7-Scenes~\cite{shotton2013scene}} \\
\cmidrule(lr){3-5} \cmidrule(lr){6-8} \cmidrule(lr){9-11} \cmidrule(lr){12-14} \cmidrule(lr){15-17} \cmidrule(lr){18-20} \cmidrule(lr){21-23}
 & Method & mean & med. & p90 & mean & med. & p90 & mean & med. & p90 & mean & med. & p90 & mean & med. & p90 & mean & med. & p90 & mean & med. & p90 \\
\midrule
\multirow{10}{*}{\rotatebox{90}{With 3DFM priors}} & MASt3R-SfM~\cite{duisterhof2025mast3rsfm} & 3.11 & 0.25 & 8.24 & 0.18 & 0.17 & 0.31 & 1.94 & 1.07 & 3.11 & 1.85 & 1.13 & 2.26 & 1.53 & 1.69 & 2.34 & 1.20 & 0.85 & 1.75 & 1.45 & 1.33 & 2.93 \\
 & GlueMap~\cite{pan2026gluemap} & 0.07 & 0.07 & 0.14 & \snd{0.11} & \snd{0.10} & 0.19 & 0.26 & 0.26 & 0.46 & 0.83 & 0.74 & 1.48 & 0.14 & 0.13 & 0.24 & 0.54 & 0.51 & 0.98 & 1.59 & 1.33 & 3.04 \\
 & Glob3R~\cite{deng2026glob3r} & 0.38 & 0.25 & 1.45 & 0.29 & 0.25 & 0.52 & 0.30 & 0.28 & 0.51 & 0.40 & 0.31 & 0.75 & 0.25 & 0.20 & 0.41 & 0.82 & 0.27 & 0.98 & 0.64 & 0.60 & 1.12 \\
 & BLASt3R~\cite{leroy2026blast3r} & 0.16 & 0.15 & 0.33 & 0.30 & 0.26 & 0.52 & 0.50 & 0.41 & 0.77 & 0.54 & 0.48 & 0.87 & 0.23 & 0.21 & 0.38 & 0.44 & 0.42 & 0.72 & 1.17 & 1.10 & 2.24 \\
 & VGGT-$\Omega$~\cite{wang2026vggt} & 0.59 & 0.48 & 0.99 & 0.61 & 0.59 & 1.04 & 0.83 & 0.75 & 1.65 & 0.86 & 0.81 & 1.40 & 0.56 & 0.55 & 0.94 & 0.48 & 0.40 & 0.92 & 1.32 & 1.17 & 2.29 \\
 & \quad$\hookrightarrow$ w/ VGGSfM~\cite{wang2024vggsfm} & 0.30 & 0.22 & 0.51 & 0.22 & 0.21 & 0.39 & 0.39 & 0.36 & 0.71 & 0.58 & 0.49 & 1.00 & 0.25 & 0.23 & 0.43 & 0.53 & 0.47 & 0.95 & 1.17 & 1.07 & 2.13 \\
 & \quad$\hookrightarrow$ w/ GGPT~\cite{chen2026ggpt} & \fst{0.05} & \snd{0.05} & \fst{0.11} & \fst{0.10} & \fst{0.09} & \fst{0.17} & 0.26 & 0.24 & 0.46 & 0.76 & 0.68 & 1.35 & 0.13 & 0.11 & 0.23 & 0.74 & 0.64 & 1.38 & 1.15 & 1.06 & 2.03 \\
 & \quad$\hookrightarrow$ w/ EPO~\cite{durso2026epo} & 0.27 & 0.23 & 0.54 & 0.33 & 0.31 & 0.58 & 0.45 & 0.36 & 0.85 & 0.38 & 0.31 & 0.70 & 0.17 & 0.17 & 0.28 & 0.32 & 0.29 & 0.57 & 0.60 & 0.55 & \snd{1.00} \\
 & \quad$\hookrightarrow$ w/ \textbf{Ours} & \snd{0.06} & \fst{0.04} & \snd{0.12} & \fst{0.10} & \fst{0.09} & \fst{0.17} & \fst{0.13} & \fst{0.13} & \fst{0.23} & \fst{0.19} & \fst{0.15} & \fst{0.33} & 0.12 & 0.11 & 0.21 & \snd{0.10} & \snd{0.10} & \snd{0.17} & \fst{0.48} & 0.44 & \fst{0.84} \\
 & \quad$\hookrightarrow$ w/ \textbf{Ours+feat} & \fst{0.05} & \fst{0.04} & \snd{0.12} & \fst{0.10} & \fst{0.09} & \fst{0.17} & \fst{0.13} & \snd{0.14} & \snd{0.24} & \fst{0.19} & \fst{0.15} & \snd{0.34} & 0.12 & 0.11 & \snd{0.20} & 0.11 & 0.11 & 0.18 & \fst{0.48} & \snd{0.43} & \fst{0.84} \\
\midrule
\multirow{3}{*}{\rotatebox{90}{Class.}} & COLMAP~\cite{schonberger2016structure} + LoMa~\cite{nordstrom2026loma} & \snd{0.06} & \snd{0.05} & \snd{0.12} & \fst{0.10} & \snd{0.10} & \snd{0.18} & \snd{0.16} & \snd{0.14} & 0.28 & \fst{0.19} & \fst{0.15} & 0.36 & \fst{0.10} & \snd{0.10} & \fst{0.18} & \fst{0.09} & \fst{0.08} & \fst{0.14} & \snd{0.54} & \fst{0.42} & 1.05 \\
 & GLOMAP~\cite{pan2024global} + LoMa~\cite{nordstrom2026loma} & \fst{0.05} & \snd{0.05} & \snd{0.12} & \snd{0.11} & \snd{0.10} & 0.19 & 0.17 & 0.15 & 0.33 & \snd{0.23} & \snd{0.17} & 0.41 & \fst{0.10} & \fst{0.09} & \fst{0.18} & 0.16 & 0.15 & 0.27 & 4.35 & 2.34 & 8.79 \\
 & FastMap~\cite{li2026fastmap} & 0.11 & 0.08 & 0.18 & 28.3 & 27.2 & 47.4 & 0.34 & 0.24 & 0.58 & 1.34 & 0.56 & 2.35 & \snd{0.11} & 0.11 & 0.21 & 0.30 & 0.26 & 0.53 & 0.93 & 0.84 & 1.67 \\
\bottomrule
\end{tabular}}
\caption{\textbf{Relative rotation error} ($^\circ$). Median over the scenes of the per-scene mean, median, and 90th percentile.}
\label{tab:err_rot}
\vspace{-0.3em}
\vspace{1.5em}
\centering
\setlength{\tabcolsep}{3pt}
\resizebox{\textwidth}{!}{%
\begin{tabular}{cl*{21}{>{\centering\arraybackslash}p{2.3em}}}
\toprule
 & & \multicolumn{3}{c}{ETH3D~\cite{schops2017eth3d}} & \multicolumn{3}{c}{DTU~\cite{aanaes2016dtu}} & \multicolumn{3}{c}{TerraSky3D~\cite{durso2026terrasky}} & \multicolumn{3}{c}{ScanNet++~\cite{yeshwanth2023scannetpp}} & \multicolumn{3}{c}{Mip-NeRF~\cite{barron2022mipnerf360}} & \multicolumn{3}{c}{T\&T~\cite{knapitsch2017tanks}} & \multicolumn{3}{c}{7-Scenes~\cite{shotton2013scene}} \\
\cmidrule(lr){3-5} \cmidrule(lr){6-8} \cmidrule(lr){9-11} \cmidrule(lr){12-14} \cmidrule(lr){15-17} \cmidrule(lr){18-20} \cmidrule(lr){21-23}
 & Method & mean & med. & p90 & mean & med. & p90 & mean & med. & p90 & mean & med. & p90 & mean & med. & p90 & mean & med. & p90 & mean & med. & p90 \\
\midrule
\multirow{10}{*}{\rotatebox{90}{With 3DFM priors}} & MASt3R-SfM~\cite{duisterhof2025mast3rsfm} & 13.3\phantom{0} & 0.46 & 31.1\phantom{0} & 0.21 & 0.19 & 0.38 & 3.01 & 1.94 & 5.73 & 2.18 & 1.04 & 3.17 & 1.20 & 0.92 & 1.87 & 1.02 & 0.83 & 1.51 & 1.93 & 1.29 & \phantom{0}3.38 \\
 & GlueMap~\cite{pan2026gluemap} & \phantom{0}0.19 & 0.09 & \phantom{0}0.33 & 0.15 & 0.13 & 0.27 & 0.34 & 0.26 & 0.67 & 0.95 & 0.63 & 1.82 & \snd{0.10} & 0.09 & 0.20 & 0.41 & 0.33 & 0.64 & 1.71 & 1.27 & \phantom{0}3.40 \\
 & Glob3R~\cite{deng2026glob3r} & \phantom{0}1.44 & 0.37 & \phantom{0}2.64 & 0.33 & 0.27 & 0.60 & 0.32 & 0.22 & 0.61 & 0.70 & 0.31 & 1.41 & 0.25 & 0.20 & 0.45 & 0.57 & 0.29 & 1.06 & 2.12 & 0.92 & \phantom{0}3.66 \\
 & BLASt3R~\cite{leroy2026blast3r} & \phantom{0}0.45 & 0.24 & \phantom{0}0.79 & 0.36 & 0.28 & 0.65 & 0.67 & 0.45 & 1.20 & 0.77 & 0.45 & 1.45 & 0.31 & 0.18 & 0.61 & 0.58 & 0.34 & 0.74 & 1.89 & 1.31 & \phantom{0}3.51 \\
 & VGGT-$\Omega$~\cite{wang2026vggt} & \phantom{0}1.55 & 0.84 & \phantom{0}3.05 & 0.76 & 0.73 & 1.23 & 1.27 & 0.77 & 2.38 & 1.30 & 0.74 & 2.22 & 0.52 & 0.42 & 0.82 & 0.55 & 0.37 & 1.04 & 2.05 & 1.09 & \phantom{0}4.12 \\
 & \quad$\hookrightarrow$ w/ VGGSfM~\cite{wang2024vggsfm} & \phantom{0}0.75 & 0.41 & \phantom{0}1.34 & 0.26 & 0.23 & 0.46 & 0.48 & 0.31 & 0.91 & 0.98 & 0.53 & 1.84 & 0.27 & 0.18 & 0.50 & 0.48 & 0.35 & 0.75 & 1.65 & 1.12 & \phantom{0}3.12 \\
 & \quad$\hookrightarrow$ w/ GGPT~\cite{chen2026ggpt} & \snd{\phantom{0}0.11} & \snd{0.06} & \fst{\phantom{0}0.18} & \snd{0.14} & \snd{0.12} & \fst{0.24} & 0.42 & 0.20 & 0.74 & 1.08 & 0.73 & 1.96 & 0.11 & 0.10 & 0.19 & 0.76 & 0.59 & 1.48 & 1.54 & 1.15 & \phantom{0}2.76 \\
 & \quad$\hookrightarrow$ w/ EPO~\cite{durso2026epo} & \phantom{0}0.69 & 0.38 & \phantom{0}1.34 & 0.38 & 0.32 & 0.68 & 0.34 & 0.28 & 0.54 & 0.53 & 0.29 & 1.01 & 0.22 & 0.13 & 0.44 & 0.29 & 0.23 & 0.52 & \snd{1.12} & \snd{0.68} & \snd{\phantom{0}2.05} \\
 & \quad$\hookrightarrow$ w/ \textbf{Ours} & \phantom{0}0.14 & \snd{0.06} & \phantom{0}0.23 & \snd{0.14} & \snd{0.12} & \snd{0.25} & \fst{0.16} & \fst{0.11} & 0.26 & \fst{0.30} & \fst{0.16} & \snd{0.61} & \snd{0.10} & 0.09 & \fst{0.16} & \snd{0.14} & \snd{0.10} & \snd{0.23} & 1.28 & 0.73 & \phantom{0}2.27 \\
 & \quad$\hookrightarrow$ w/ \textbf{Ours+feat} & \snd{\phantom{0}0.11} & \snd{0.06} & \phantom{0}0.21 & \fst{0.13} & \fst{0.11} & \fst{0.24} & \fst{0.16} & \snd{0.12} & \snd{0.24} & \fst{0.30} & \fst{0.16} & 0.65 & \snd{0.10} & 0.09 & \snd{0.17} & \snd{0.14} & \snd{0.10} & 0.24 & 1.16 & 0.72 & \phantom{0}2.40 \\
\midrule
\multirow{3}{*}{\rotatebox{90}{Class.}} & COLMAP~\cite{schonberger2016structure} + LoMa~\cite{nordstrom2026loma} & \fst{\phantom{0}0.10} & \fst{0.05} & \snd{\phantom{0}0.19} & \snd{0.14} & 0.13 & 0.26 & 0.20 & 0.13 & \fst{0.20} & \snd{0.31} & \fst{0.16} & \fst{0.60} & \snd{0.10} & \snd{0.07} & 0.18 & \fst{0.12} & \fst{0.07} & \fst{0.22} & \fst{0.86} & \fst{0.66} & \fst{\phantom{0}1.57} \\
 & GLOMAP~\cite{pan2024global} + LoMa~\cite{nordstrom2026loma} & \phantom{0}0.12 & \fst{0.05} & \snd{\phantom{0}0.19} & \snd{0.14} & 0.13 & 0.26 & \snd{0.19} & 0.13 & 0.37 & 0.39 & \snd{0.18} & 0.75 & \fst{0.09} & \fst{0.06} & 0.18 & 0.50 & 0.18 & 1.25 & 9.49 & 4.08 & 22.3\phantom{0} \\
 & FastMap~\cite{li2026fastmap} & 0.88 & 0.13 & 0.57 & 26.9 & 21.5 & 50.9 & 0.40 & 0.19 & 0.85 & 2.82 & 0.64 & 5.88 & \snd{0.10} & 0.09 & \fst{0.16} & 0.19 & 0.16 & 0.35 & 2.36 & 1.70 & 3.97 \\
\bottomrule
\end{tabular}}
\caption{\textbf{Relative translation direction error} ($^\circ$). As \Cref{tab:err_rot}.}
\label{tab:err_tdir}
\vspace{-0.3em}
\vspace{1.5em}
\centering
\setlength{\tabcolsep}{3pt}
\resizebox{0.8\textwidth}{!}{%
\begin{tabular}{cl*{15}{>{\centering\arraybackslash}p{2.3em}}}
\toprule
 & & \multicolumn{3}{c}{ETH3D~\cite{schops2017eth3d}} & \multicolumn{3}{c}{DTU~\cite{aanaes2016dtu}} & \multicolumn{3}{c}{ScanNet++~\cite{yeshwanth2023scannetpp}} & \multicolumn{3}{c}{T\&T~\cite{knapitsch2017tanks}} & \multicolumn{3}{c}{7-Scenes~\cite{shotton2013scene}} \\
\cmidrule(lr){3-5} \cmidrule(lr){6-8} \cmidrule(lr){9-11} \cmidrule(lr){12-14} \cmidrule(lr){15-17}
 & Method & mean & med. & p90 & mean & med. & p90 & mean & med. & p90 & mean & med. & p90 & mean & med. & p90 \\
\midrule
\multirow{10}{*}{\rotatebox{90}{With 3DFM priors}} & MASt3R-SfM~\cite{duisterhof2025mast3rsfm} & 37.3\phantom{0} & 1.49 & 99.3\phantom{0} & \snd{0.12} & 0.11 & 0.19 & 4.84 & 2.47 & 7.70 & 5.16 & 4.16 & \phantom{0}9.93 & 1.68 & 1.18 & \phantom{0}2.50 \\
 & GlueMap~\cite{pan2026gluemap} & \phantom{0}0.33 & 0.23 & \phantom{0}0.55 & \fst{0.07} & \snd{0.07} & \snd{0.12} & 1.84 & 1.23 & 3.48 & 4.02 & 3.40 & \phantom{0}7.54 & 1.12 & 0.82 & \phantom{0}1.91 \\
 & Glob3R~\cite{deng2026glob3r} & \phantom{0}2.96 & 0.91 & \phantom{0}6.16 & 0.19 & 0.17 & 0.31 & 1.14 & 0.84 & 2.21 & 7.27 & 3.45 & \phantom{0}5.95 & 1.00 & 0.82 & \phantom{0}1.70 \\
 & BLASt3R~\cite{leroy2026blast3r} & \phantom{0}0.98 & 0.58 & \phantom{0}1.82 & 0.21 & 0.18 & 0.36 & 1.28 & 1.09 & 2.20 & 3.77 & 3.43 & \phantom{0}6.25 & 1.82 & 1.48 & \phantom{0}2.73 \\
 & VGGT-$\Omega$~\cite{wang2026vggt} & \phantom{0}4.16 & 2.16 & \phantom{0}6.55 & 0.37 & 0.35 & 0.58 & 1.62 & 1.41 & 3.04 & 3.72 & 3.34 & \phantom{0}6.45 & 1.07 & 0.93 & \phantom{0}1.91 \\
 & \quad$\hookrightarrow$ w/ VGGSfM~\cite{wang2024vggsfm} & \phantom{0}1.14 & 0.86 & \phantom{0}2.54 & 0.15 & 0.13 & 0.23 & 1.65 & 1.13 & 3.14 & 4.33 & 3.96 & \phantom{0}7.13 & 1.27 & 0.84 & \phantom{0}1.87 \\
 & \quad$\hookrightarrow$ w/ GGPT~\cite{chen2026ggpt} & \fst{\phantom{0}0.17} & \fst{0.14} & \fst{\phantom{0}0.27} & \fst{0.07} & \fst{0.06} & \fst{0.11} & 2.11 & 1.92 & 3.61 & 6.27 & 5.61 & 11.6\phantom{0} & 1.39 & 1.07 & \phantom{0}2.17 \\
 & \quad$\hookrightarrow$ w/ EPO~\cite{durso2026epo} & \phantom{0}1.47 & 0.92 & \phantom{0}2.53 & 0.22 & 0.20 & 0.37 & 0.93 & 0.74 & 1.67 & 2.67 & 2.45 & \phantom{0}4.45 & \fst{0.66} & \fst{0.56} & \fst{\phantom{0}1.11} \\
 & \quad$\hookrightarrow$ w/ \textbf{Ours} & \phantom{0}0.24 & \fst{0.14} & \phantom{0}0.40 & \fst{0.07} & \fst{0.06} & \fst{0.11} & \snd{0.56} & \fst{0.39} & \fst{0.97} & \snd{0.96} & \snd{0.80} & \snd{\phantom{0}1.72} & 0.74 & 0.70 & \snd{\phantom{0}1.17} \\
 & \quad$\hookrightarrow$ w/ \textbf{Ours+feat} & \phantom{0}0.23 & \fst{0.14} & \phantom{0}0.36 & \fst{0.07} & \snd{0.07} & \fst{0.11} & 0.58 & \snd{0.40} & \snd{1.02} & 1.00 & 0.85 & \phantom{0}1.73 & 0.73 & 0.72 & \snd{\phantom{0}1.17} \\
\midrule
\multirow{3}{*}{\rotatebox{90}{Class.}} & COLMAP~\cite{schonberger2016structure} + LoMa~\cite{nordstrom2026loma} & \phantom{0}0.20 & \snd{0.15} & \snd{\phantom{0}0.30} & \fst{0.07} & \snd{0.07} & \snd{0.12} & \fst{0.54} & 0.43 & 1.07 & \fst{0.81} & \fst{0.79} & \fst{\phantom{0}1.33} & \snd{0.71} & \snd{0.67} & \snd{\phantom{0}1.17} \\
 & GLOMAP~\cite{pan2024global} + LoMa~\cite{nordstrom2026loma} & \snd{\phantom{0}0.19} & \fst{0.14} & \phantom{0}0.34 & \fst{0.07} & \snd{0.07} & \snd{0.12} & 0.68 & 0.50 & 1.16 & 9.21 & 2.09 & 12.8\phantom{0} & 6.93 & 2.72 & 12.0\phantom{0} \\
 & FastMap~\cite{li2026fastmap} & 2.41 & 0.30 & 2.15 & 15.0 & 8.49 & 24.7 & 5.30 & 1.04 & 7.21 & 3.66 & 2.95 & 7.40 & 1.94 & 1.55 & 3.69 \\
\bottomrule
\end{tabular}}
\caption{\textbf{Camera position error} (cm) on the datasets with metric ground truth. As \Cref{tab:err_rot}.}
\label{tab:err_pos}
\vspace{-1em}
\end{table*}

\vspace{0.5em}
\noindent\textbf{Featuremetric Stage Alone.}
Run directly on \vomega, the featuremetric stage reaches 32.3 AUC@1 at 3200 pixels and 71.0 coarse to fine over four sizes (\Cref{tab:supp_featonly}), 15.4 below our edge stages in over twice the time. %

\subsection{Online}
\label{sec:slam_ablation}
\noindent\textbf{Leave-One-Out.}
\Cref{tab:slam_ablation} removes parts of our method. \emph{W/o refinement} keeps windows and loop closure, but with the poses, depths, and camera of the 3DFM. \emph{W/o loop refinement} skips the refinement after the pose graph, so the camera is not re-estimated after initialization. \emph{W/o loop closure} skips loop detection, pose graph, and loop refinement.

Removing the refinement or the loop closure raises the error on every dataset. The refinement helps most on Replica (1.80 to 0.39\,cm) and loop closure on EuRoC (37.43 to 4.73\,cm). Most of the gain of loop closure comes from the pose graph, 58 to 97\% on six datasets, and the loop refinement adds the rest. On Replica, the loop refinement brings all of the gain, while on KITTI it adds 0.83\,m.

\begin{figure}[t]
\centering
\includegraphics[width=0.75\linewidth]{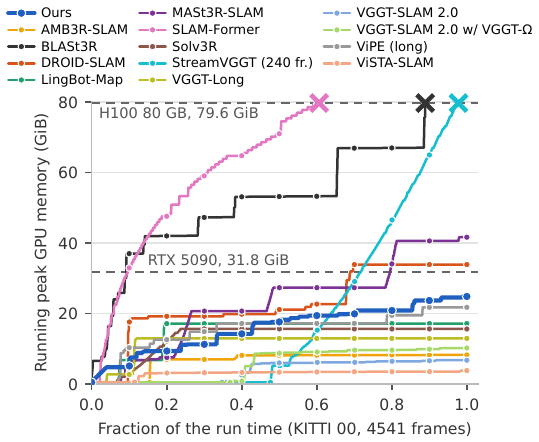}
\caption{\textbf{GPU memory over KITTI~00} on an H100 80\,GB. Peak with allocator cache. $\times$: out of memory.}
\label{fig:memory}
\vspace{-1em}
\end{figure}

\vspace{0.5em}
\noindent\textbf{Runtime and Memory.}
\label{sec:supp_memory}
The refinements take 63 to 77\% of the runtime: 22 to 36\% for the sliding refinement and 29 to 55\% for the loop refinement. The rest of loop closure takes 8 to 18\%. On a consumer RTX~5090 (gray row), our method has 20 to 34\% higher FPS than on the H100.
\Cref{fig:memory} shows the GPU memory on KITTI~00. Methods with a bounded state end between 3.8 and 22\,GiB, while those that keep every keyframe reach 34\,GiB (DROID-SLAM) or 42\,GiB (MASt3R-SLAM), or run out of memory (SLAM-Former, BLASt3R, StreamVGGT). Ours ends at 25\,GiB. Its memory grows with the loop refinements, which hold about half of the keyframes, and stays below 9.5\,GiB on the five KITTI sequences without loops.

\vspace{0.5em}
\noindent\textbf{Poses of All Frames.}
Over all input frames, the ATE is within 0.1\,cm of the keyframes on ETH3D, Replica, and 7-Scenes and within 0.2\,m on the outdoor datasets. It is lower on TUM (2.47 against 2.62\,cm) and higher on EuRoC (5.58 against 4.73\,cm). FPS drops by at most 7\%.

\section{Detailed Results}
\label{sec:supp_results}

\subsection{Offline}
\label{sec:supp_errors}
\label{sec:eth3d_per_scene}

\noindent\textbf{Pose Errors.}
\Cref{tab:err_rot,tab:err_tdir,tab:err_pos} give the errors behind \Cref{tab:pose}: rotation and translation direction over the pairs of registered images, and camera position after a robust similarity alignment where the ground truth is metric. Ours lowers every error of \vomega on every dataset. Medians over the scenes hide failures, which count as zero in \Cref{tab:pose} and explain part of our lead over COLMAP there. %

\begin{table*}[t]
\centering
\setlength{\tabcolsep}{4pt}
\resizebox{\textwidth}{!}{%
\begin{tabular}{l*{13}{c}}
\toprule
 & \multicolumn{10}{c}{With 3DFM priors} & \multicolumn{3}{c}{Classic} \\
\cmidrule(lr){2-11} \cmidrule(lr){12-14}
 & & & & & & \multicolumn{5}{c}{\vomega w/} & & & \\
\cmidrule(lr){7-11}
Scene & MASt3R-SfM & GlueMap & Glob3R & BLASt3R & \vomega & VGGSfM & GGPT & EPO & \textbf{Ours} & \textbf{Ours+feat} & COLMAP & GLOMAP & FastMap \\
\midrule
botanical\_garden & 29.0 & 82.4 & 16.7 & 33.7 & \phantom{0}9.3 & 64.5 & \fst{87.4} & 32.9 & 76.3 & 77.7 & \snd{84.9} & 84.5 & 39.3 \\
boulders & 57.1 & \fst{88.9} & 59.3 & 66.5 & 14.3 & 72.2 & \snd{88.4} & 53.1 & 83.8 & 84.7 & 87.2 & 87.1 & 80.5 \\
bridge & \phantom{0}7.5 & 91.1 & 18.7 & 14.1 & 11.0 & 38.2 & 91.2 & 35.3 & 86.4 & 87.3 & \snd{91.4} & \fst{92.2} & 68.0 \\
courtyard & 13.9 & 82.2 & 57.7 & 68.4 & 19.7 & 57.3 & 90.0 & 66.6 & 89.6 & \snd{90.2} & \fst{90.8} & 85.9 & 10.3 \\
delivery\_area & 41.3 & 74.9 & 53.5 & 61.6 & 15.5 & 48.3 & \snd{93.9} & 45.3 & 93.1 & 93.1 & \snd{93.9} & \fst{94.1} & \phantom{0}3.2 \\
door & 78.4 & 88.8 & 66.7 & 73.8 & 19.8 & 49.1 & 86.5 & 61.6 & \fst{96.5} & \snd{96.4} & 91.7 & 93.6 & 81.2 \\
electro & 52.1 & 78.9 & 49.0 & 57.0 & 27.6 & 43.2 & \fst{91.2} & 56.5 & 89.0 & \snd{90.4} & 90.1 & 80.0 & 79.6 \\
exhibition\_hall & \phantom{0}2.5 & 82.6 & \phantom{0}0.1 & \phantom{0}0.0 & \phantom{0}1.4 & 16.4 & \snd{84.0} & 68.6 & \fst{84.9} & \fst{84.9} & 50.5 & 82.1 & \phantom{0}0.0 \\
facade & 55.0 & 80.8 & 56.5 & 60.9 & 22.2 & 51.6 & 90.7 & 61.2 & 90.4 & 90.4 & \snd{91.3} & \fst{91.7} & 72.3 \\
kicker & 79.5 & 85.9 & 63.2 & 76.3 & 47.7 & 63.4 & 95.7 & 74.9 & \fst{96.2} & \snd{95.8} & 94.3 & 93.9 & 91.7 \\
lecture\_room & 25.7 & 78.5 & 51.0 & 63.5 & 39.7 & 36.0 & \fst{86.9} & 34.5 & 83.9 & 83.9 & \snd{85.7} & 85.5 & 60.3 \\
living\_room & 55.4 & 83.5 & 51.2 & 71.9 & 22.6 & 48.1 & 88.0 & 53.1 & 86.0 & \snd{88.5} & \fst{89.5} & 88.2 & 85.9 \\
lounge & 45.1 & 34.0 & 28.3 & 62.8 & 46.6 & 44.9 & \snd{86.9} & 45.4 & \fst{89.8} & \fst{89.8} & 82.4 & 46.5 & 30.2 \\
meadow & 39.9 & 32.5 & 26.9 & 54.8 & 52.7 & 24.5 & 75.2 & 19.2 & 77.8 & \snd{78.9} & \fst{79.6} & 64.7 & 42.3 \\
observatory & 24.6 & 69.5 & 46.1 & 38.3 & 11.9 & 40.3 & 65.0 & 38.5 & 68.9 & \fst{71.8} & 69.0 & \snd{70.2} & 64.0 \\
office & 46.0 & 38.7 & 28.8 & 29.5 & 19.5 & 29.3 & 55.6 & 32.6 & 53.2 & 55.0 & \fst{60.9} & \snd{60.2} & 42.6 \\
old\_computer & 12.4 & 73.3 & \phantom{0}2.2 & \phantom{0}2.6 & 11.4 & 19.0 & 76.2 & 34.5 & \fst{83.0} & \fst{83.0} & 39.2 & \snd{80.6} & 16.2 \\
pipes & 61.8 & 77.1 & 49.6 & 64.6 & 30.4 & 41.6 & 90.4 & 28.8 & 84.9 & \snd{91.3} & \fst{91.6} & \fst{91.6} & 89.2 \\
playground & 40.1 & 89.9 & 50.5 & 51.7 & 19.9 & 56.8 & \snd{91.3} & 50.4 & 88.8 & 89.4 & 90.9 & \fst{92.0} & 88.7 \\
relief & 28.6 & 89.3 & 58.9 & 77.5 & \phantom{0}4.3 & 44.2 & 95.1 & 44.5 & 93.8 & \snd{95.8} & 94.6 & 93.4 & \fst{96.1} \\
relief\_2 & 40.3 & 91.3 & 23.0 & 72.4 & \phantom{0}2.3 & 35.5 & 92.6 & 41.3 & 94.4 & \snd{95.6} & 94.2 & 94.2 & \fst{95.9} \\
statue & 86.9 & \snd{97.7} & 27.1 & 81.3 & 11.3 & 70.4 & 96.6 & 41.3 & 97.1 & \fst{98.4} & 95.6 & 94.7 & 72.5 \\
terrace & 59.6 & 89.1 & 77.2 & 78.4 & 41.0 & 75.6 & \snd{94.6} & 64.8 & \fst{95.0} & 93.9 & 93.4 & 94.1 & 90.6 \\
terrace\_2 & 63.4 & \fst{90.3} & 72.2 & 69.2 & 58.5 & 65.9 & 88.9 & 55.2 & 86.5 & 86.5 & \snd{90.2} & 89.5 & 88.0 \\
terrains & 23.6 & 78.6 & 21.2 & 67.5 & 17.7 & 44.3 & 91.1 & 48.1 & 91.5 & 93.1 & \snd{94.0} & \fst{94.2} & 19.7 \\
\midrule
Mean & 42.8 & 78.0 & 42.2 & 55.9 & 23.1 & 47.2 & \snd{86.9} & 47.5 & 86.4 & \fst{87.4} & 84.7 & 85.0 & 60.3 \\
\bottomrule
\end{tabular}}
\caption{\textbf{Per-scene pose AUC@1 on ETH3D~\cite{schops2017eth3d}.} Runs of \Cref{tab:pose}.}
\label{tab:eth3d_per_scene}
\vspace{-0.5em}
\end{table*}

\vspace{0.5em}
\noindent\textbf{Scenes and Seeds.}
\label{sec:seeds}
\Cref{tab:eth3d_per_scene} gives the AUC@1 on each ETH3D scene. Ours is above \vomega and EPO on all 25 and never below 53. COLMAP+LoMa is ahead of ours on 17, but drops to 50.5 and 39.2 on two. Every table uses one fixed seed. Over 10 seeds on ETH3D, our AUC@1 is 86.2 $\pm$ 0.5 (86.4 in \Cref{tab:pose}).

\begin{table}[t]
\centering
\setlength{\tabcolsep}{4pt}
\resizebox{\columnwidth}{!}{%
\begin{tabular}{l cc cc}
\toprule
& & & \multicolumn{2}{c}{Track length} \\
\cmidrule(lr){4-5}
Dataset & Start err. (px) & Obs. kept (\%) & LoMa & COLMAP \\
\midrule
ETH3D~\cite{schops2017eth3d} & 29 & 11 & \phantom{0}2.6 & \phantom{0}4.3 \\
TerraSky3D~\cite{durso2026terrasky} & 32 & 18 & \phantom{0}4.2 & \phantom{0}7.9 \\
Mip-NeRF~\cite{barron2022mipnerf360} & 31 & 32 & \phantom{0}5.1 & \phantom{0}6.7 \\
ScanNet++~\cite{yeshwanth2023scannetpp} & 20 & 37 & \phantom{0}4.6 & \phantom{0}5.5 \\
T\&T~\cite{knapitsch2017tanks} & \phantom{0}8 & 52 & \phantom{0}5.4 & \phantom{0}6.2 \\
DTU~\cite{aanaes2016dtu} & 30 & 61 & \phantom{0}7.6 & 10.2 \\
7-Scenes~\cite{shotton2013scene} & 11 & 88 & 10.8 & 10.8 \\
\bottomrule
\end{tabular}}
\caption{\textbf{Bundle adjustment from \vomega.} Displacement caused by the median rotation error of \vomega, observations kept in percent of COLMAP+LoMa, and mean track length.}
\label{tab:supp_loma_ba}
\vspace{-1em}
\end{table}

\vspace{0.5em}
\noindent\textbf{Bundle Adjustment from \vomega.}
\label{sec:supp_loma_ba}
The row \emph{w/ LoMa} of \Cref{tab:pose} triangulates the LoMa~\cite{nordstrom2026loma} matches on the fixed cameras of \vomega and runs one bundle adjustment, with the settings of COLMAP~\cite{schonberger2016structure}. COLMAP keeps an observation only if its reprojection error is below 4 pixels, but on ETH3D the rotation error of \vomega displaces a point by 29 pixels (\Cref{tab:supp_loma_ba}). Only 11\% of the observations survive there, and the tracks shrink from 4.3 to 2.6 images.

\begin{table*}[t]
\begin{minipage}[t]{\columnwidth}
\vspace{0pt}
\centering
\setlength{\tabcolsep}{2pt}
\resizebox{\columnwidth}{!}{%
\begin{tabular}{@{}c@{}l*{8}{c}@{}}
\toprule
 & & \multicolumn{8}{c}{7-Scenes~\cite{shotton2013scene} -- ATE (cm)} \\
\cmidrule(lr){3-10}
 & Method & Chess & Fire & Heads & Office & Pumpkin & Kitchen & Stairs & Avg. \\
\midrule
 & StreamVGGT~\cite{streamVGGT}
    & 4.60 & 2.41 & 4.65 & 7.33 & \phantom{0}6.03 & 3.62 & 24.84 & 7.64 \\
 & ViSTA-SLAM~\cite{zhang2026vistaslam}
    & 8.56 & 3.24 & 3.14 & 8.67 & \phantom{0}6.98 & 4.05 & \phantom{0}3.63 & 5.47 \\
 & VGGT-Long~\cite{deng2025vggtlongchunkitloop}
    & 4.70 & 5.49 & 5.85 & 5.36 & 14.47 & 5.63 & \phantom{0}5.80 & 6.75 \\
 & DROID-SLAM~\cite{teed2021droidslam,veicht2024geocalib}
    & 2.56 & 1.58 & 0.90 & 3.67 & \fst{\phantom{0}0.83} & 2.19 & \phantom{0}1.75 & 1.93 \\
 & MASt3R-SLAM~\cite{murai2025mast3rslam}
    & 5.09 & 3.83 & 2.95 & 3.62 & \phantom{0}7.15 & 5.66 & \phantom{0}3.36 & 4.52 \\
 & LingBot-Map~\cite{chen2026geometric}
    & 2.98 & 3.19 & 2.39 & 4.98 & \phantom{0}3.81 & 1.98 & \phantom{0}9.55 & 4.13 \\
 & VGGT-SLAM 2.0~\cite{maggio2025vggt-slam2}
    & 1.61 & 1.69 & 1.62 & 3.04 & \phantom{0}1.80 & 1.74 & 10.32 & 3.12 \\
 & \quad$\hookrightarrow$ w/ VGGT-$\Omega$~\cite{wang2026vggt}
    & 0.85 & 1.23 & 1.28 & 1.98 & \phantom{0}1.38 & 0.87 & 14.95 & 3.22 \\
 & SLAM-Former~\cite{slam-former}
    & 2.18 & 1.74 & 1.36 & 4.57 & \phantom{0}5.95 & 3.63 & \phantom{0}3.26 & 3.24 \\
 & AMB3R-SLAM~\cite{wang2026amb3rslam}
    & 1.08 & 1.56 & 1.72 & \fst{1.47} & \phantom{0}2.47 & 1.11 & \phantom{0}2.77 & 1.74 \\
 & ViPE~\cite{huang2025vipe}
    & 0.81 & 1.22 & 1.43 & 2.10 & \phantom{0}1.48 & 0.72 & \snd{\phantom{0}1.39} & 1.31 \\
 & BLASt3R~\cite{leroy2026blast3r}
    & \snd{0.60} & 1.32 & 0.86 & \fst{1.47} & \phantom{0}1.40 & 0.67 & \phantom{0}3.83 & 1.45 \\
 & Solv3R~\cite{kwak2026solv3r}
    & 1.37 & 1.71 & 1.54 & 5.94 & \phantom{0}3.30 & 1.90 & \phantom{0}2.44 & 2.60 \\
\midrule
 & VGGT-$\Omega$~\cite{wang2026vggt}
    & 1.23 & 1.39 & 1.06 & 1.86 & \snd{\phantom{0}0.88} & 1.26 & \phantom{0}3.66 & 1.62 \\
 & \quad$\hookrightarrow$ w/ \textbf{Ours} (keyframes)
    & \fst{0.49} & \snd{1.02} & \snd{0.77} & 1.71 & \phantom{0}1.44 & \fst{0.43} & \fst{\phantom{0}1.38} & \fst{1.03} \\
 & \quad$\hookrightarrow$ w/ \textbf{Ours} (all frames)
    & 0.63 & \fst{1.00} & \fst{0.74} & 1.64 & \phantom{0}1.48 & \snd{0.56} & \phantom{0}1.47 & \snd{1.07} \\

\bottomrule
\end{tabular}}

\caption{\textbf{Online reconstruction on 7-Scenes, per scene.} Runs of \Cref{tab:slam}. All frames: every input frame scored. VGGT-$\Omega$: ours without refinement. StreamVGGT: at most 240 frames.}
\vspace{-1em}
\label{tab:slam_7scenes}
\end{minipage}\hfill
\begin{minipage}[t]{\columnwidth}
\vspace{0pt}
\centering
\setlength{\tabcolsep}{2pt}
\resizebox{\columnwidth}{!}{%
\begin{tabular}{@{}c@{}l*{7}{c}@{}}
\toprule
 & & \multicolumn{7}{c}{Tanks and Temples~\cite{knapitsch2017tanks} -- ATE (m)} \\
\cmidrule(lr){3-9}
 & Method & Truck & Ignatius & Meeting & Cater. & Barn & Church & Avg. \\
\midrule
 & StreamVGGT~\cite{streamVGGT}
    & 0.291 & 0.334 & OOM & OOM & OOM & OOM & 0.312$^{(4)}$ \\
 & ViSTA-SLAM~\cite{zhang2026vistaslam}
    & 0.215 & 0.235 & 1.066 & 0.343 & 5.103 & 10.814 & 2.963 \\
 & VGGT-Long~\cite{deng2025vggtlongchunkitloop}
    & 0.082 & 0.078 & 0.151 & 0.210 & 0.531 & 10.684 & 1.956 \\
 & DROID-SLAM~\cite{teed2021droidslam,veicht2024geocalib}
    & 0.056 & 0.122 & 2.815 & 0.164 & 0.148 & \phantom{0}3.814 & 1.187 \\
 & MASt3R-SLAM~\cite{murai2025mast3rslam}
    & 0.121 & 0.091 & 0.162 & 0.167 & 0.302 & 13.549 & 2.399 \\
 & LingBot-Map~\cite{chen2026geometric}
    & 0.239 & 0.083 & 0.124 & 0.295 & 0.503 & \phantom{0}2.149 & 0.565 \\
 & VGGT-SLAM 2.0~\cite{maggio2025vggt-slam2}
    & 0.087 & 0.067 & 0.137 & 0.170 & 1.467 & 12.261 & 2.365 \\
 & \quad$\hookrightarrow$ w/ VGGT-$\Omega$~\cite{wang2026vggt}
    & 0.033 & 0.033 & 0.088 & 0.058 & 0.260 & \phantom{0}2.530 & 0.500 \\
 & SLAM-Former~\cite{slam-former}
    & 0.066 & 0.059 & 0.201 & 0.092 & 0.337 & \phantom{0}4.051 & 0.801 \\
 & AMB3R-SLAM~\cite{wang2026amb3rslam}
    & 0.160 & 0.137 & 0.111 & 0.161 & 0.253 & \snd{\phantom{0}2.032} & 0.476 \\
 & ViPE~\cite{huang2025vipe}
    & 0.039 & 0.034 & 0.133 & 0.085 & 0.158 & \phantom{0}3.439 & 0.648 \\
 & BLASt3R~\cite{leroy2026blast3r}
    & \snd{0.018} & 0.170 & 0.050 & \snd{0.032} & \snd{0.075} & \phantom{0}2.268 & 0.436 \\
 & Solv3R~\cite{kwak2026solv3r}
    & 0.067 & 0.062 & 0.125 & 0.104 & 0.378 & \phantom{0}3.025 & 0.627 \\
\midrule
 & VGGT-$\Omega$~\cite{wang2026vggt}
    & 0.026 & \snd{0.029} & 0.112 & 0.041 & 0.156 & \phantom{0}2.284 & 0.441 \\
 & \quad$\hookrightarrow$ w/ \textbf{Ours} (keyframes)
    & \fst{0.009} & \fst{0.015} & \fst{0.018} & \fst{0.013} & \fst{0.041} & \phantom{0}2.333 & \snd{0.405} \\
 & \quad$\hookrightarrow$ w/ \textbf{Ours} (all frames)
    & 0.045 & 0.038 & \snd{0.049} & 0.059 & 0.077 & \fst{\phantom{0}1.904} & \fst{0.362} \\

\bottomrule
\end{tabular}}

\caption{\textbf{Online reconstruction on T\&T, per scene.} Runs of \Cref{tab:slam}. VGGT-$\Omega$: ours without refinement. OOM: out of memory. $^{(n)}$: fails on $n$ scenes.}
\vspace{-1em}
\label{tab:slam_tnt}
\end{minipage}
\end{table*}

\subsection{Online}
\label{sec:supp_online_results}

\noindent\textbf{Scenes and Seeds.}
\Cref{tab:slam_7scenes,tab:slam_tnt} give the errors of \Cref{tab:slam} on each scene of 7-Scenes and T\&T. Over four seeds, the mean ATE is 1.03 to 1.04\,cm on 7-Scenes and 0.39 to 0.41\,m on T\&T, with a standard deviation per scene below 0.05\,cm and 0.06\,m, respectively.

\begin{figure*}[t]
\centering
\includegraphics[width=1\linewidth]{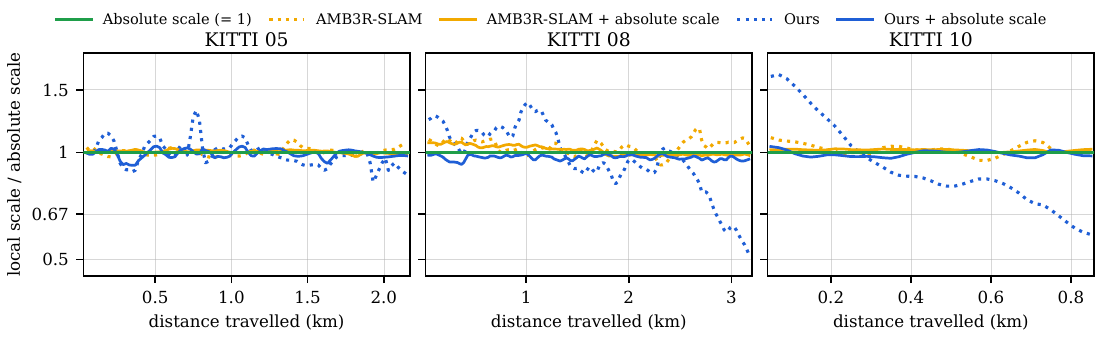}
\caption{\textbf{Scale drift on KITTI.} Scale of the map over 100\,m of path, relative to that of the whole trajectory (one means no drift), without (dotted) and with (solid) ground-truth scale.}
\label{fig:kitti_scale}
\vspace{-0.3em}
\end{figure*}

\begin{figure*}[t]
\centering
\footnotesize
\setlength{\tabcolsep}{1pt}
\begin{tabular}{ccccc}
Target view & GT poses & \textbf{Ours} & \vomega & COLMAP + LoMa \\
\includegraphics[width=0.19\textwidth]{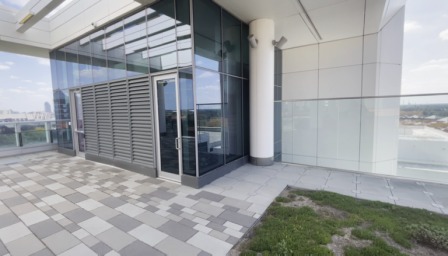} & \includegraphics[width=0.19\textwidth]{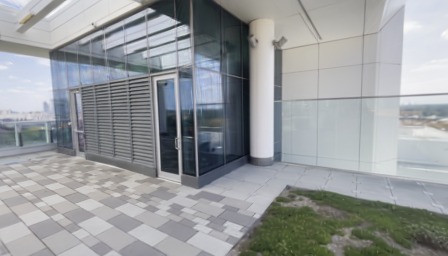} & \includegraphics[width=0.19\textwidth]{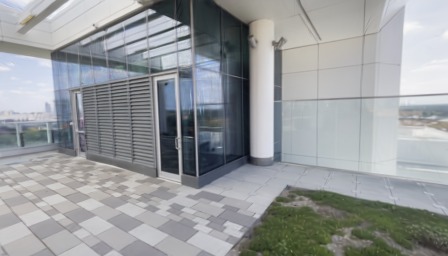} & \includegraphics[width=0.19\textwidth]{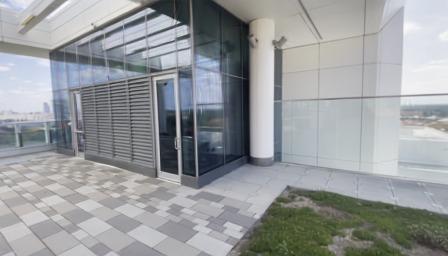} & \includegraphics[width=0.19\textwidth]{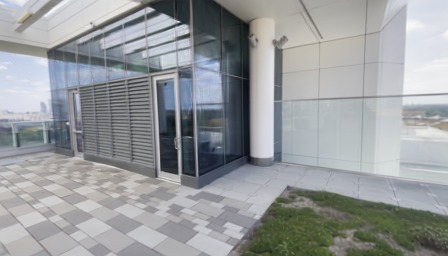} \\[-2pt]
 & 32.30\,dB & 32.36\,dB & 30.16\,dB & 31.21\,dB \\
\includegraphics[width=0.19\textwidth]{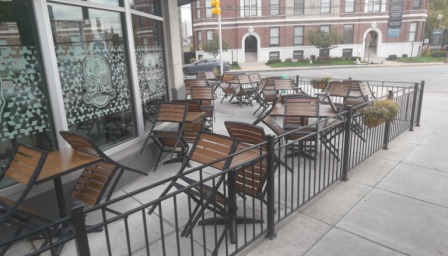} & \includegraphics[width=0.19\textwidth]{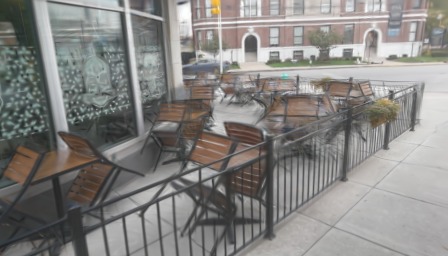} & \includegraphics[width=0.19\textwidth]{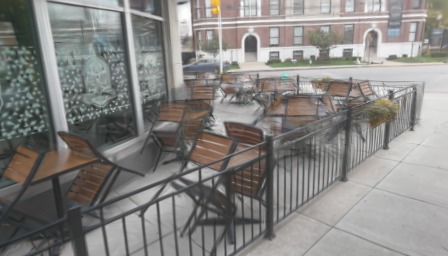} & \includegraphics[width=0.19\textwidth]{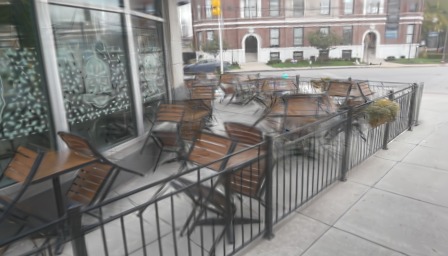} & \includegraphics[width=0.19\textwidth]{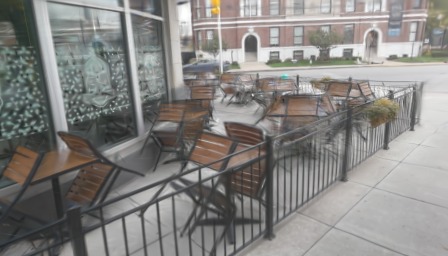} \\[-2pt]
 & 21.88\,dB & 21.85\,dB & 19.99\,dB & 21.69\,dB \\
\includegraphics[width=0.19\textwidth]{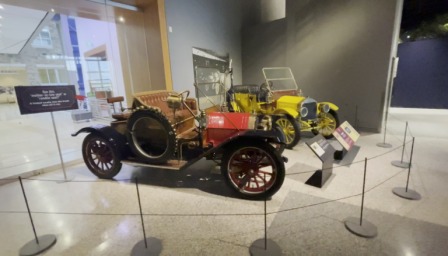} & \includegraphics[width=0.19\textwidth]{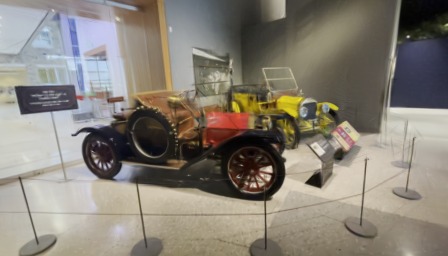} & \includegraphics[width=0.19\textwidth]{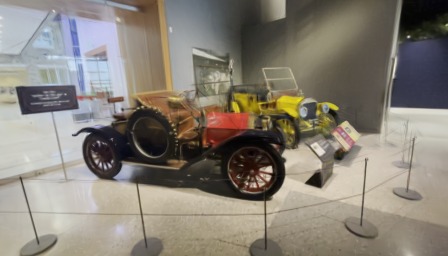} & \includegraphics[width=0.19\textwidth]{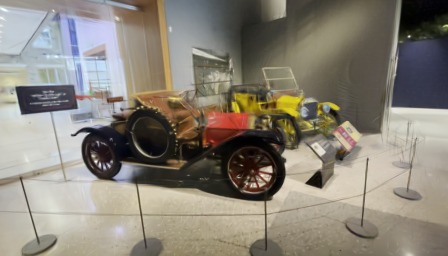} & \includegraphics[width=0.19\textwidth]{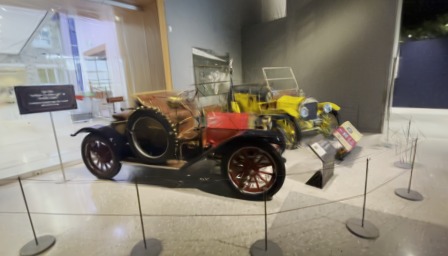} \\[-2pt]
 & 27.41\,dB & 27.75\,dB & 26.25\,dB & 27.22\,dB \\
\end{tabular}
\caption{\textbf{Sparse-view renders on DL3DV} with 8 context views, the setting of \Cref{tab:dl3dv_sparse}.}
\label{fig:nvs_doubled}
\vspace{-1em}
\end{figure*}

\begin{figure*}[t]
\centering
\includegraphics[width=\linewidth]{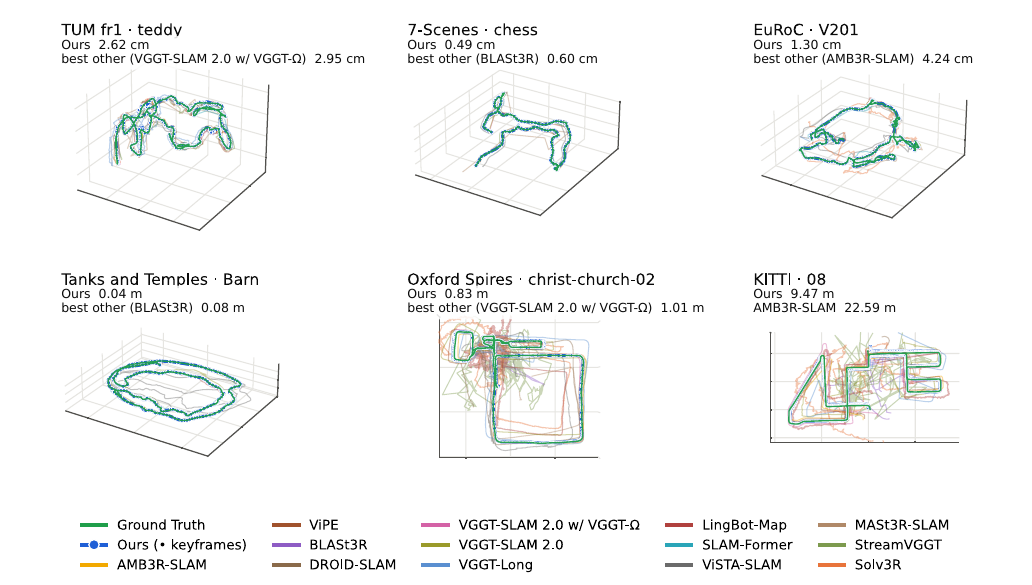}
\caption{\textbf{Trajectories of the online methods.} Ground truth (green), ours (blue, keyframes as dots), and the baselines (faint), with the ATE of ours and the closest competitor, on sequences where ours is the most accurate. KITTI~08 with ground-truth scale for ours and AMB3R-SLAM.}
\label{fig:traj_qualitative}
\vspace{-1em}
\end{figure*}

\vspace{0.5em}
\noindent\textbf{Scale Drift on KITTI.}
\label{sec:supp_kitti}
We also evaluate with the scale of each window taken from the ground truth (ATE$^\S$ in \Cref{tab:slam}). Sequences 01, a highway with few nearby structures, and 02, the longest, give more than half of our error (60 and 72\,m). With the ground-truth scale, our mean drops from 22.73 to 10.83\,m, and the gap to AMB3R-SLAM from 9.5 to 1.5\,m, so about half of our error is scale drift between windows. The same holds without the refinement (25.65 to 11.48\,m). The drift arises when the windows are placed, and our window refinement, which keeps the oldest window fixed, does not remove it. \Cref{fig:kitti_scale} shows the local scale along the route. Ours changes by a factor of 2.7 on sequence 08 and 2.8 on 10, against 1.3 and 1.2 for AMB3R-SLAM. With the ground-truth scale, both stay within 10\%.

\section{Qualitative Results}
\label{sec:supp_qualitative}

\noindent\textbf{Sparse Views.}
\label{sec:supp_renders}
\Cref{fig:nvs_doubled} shows renders from DL3DV.

\vspace{0.5em}
\noindent\textbf{Online Trajectories.}
\label{sec:supp_slam_results}
\Cref{fig:traj_qualitative} shows six sequences, one per dataset. On TUM and 7-Scenes, most methods stay within a few centimeters of the ground truth. On Oxford Spires, several drift by tens of meters, but ours does not.

\begin{table}[t]
\centering
\setlength{\tabcolsep}{3pt}
\resizebox{\columnwidth}{!}{%
\begin{tabular}{lrrrll}
\toprule
Round & px & $\lambda$ & $h$ & Moves & Residual \\
\midrule
Warm start & 512 & 10 & 1 & poses, focal & DTF \\
Coarse 1 & 512 & 25 & 0.5 & poses & DTF \\
Coarse 2 & 512 & 10 & 0.5 & $+$ camera & DTF \\
Coarse 3 & 512 & 3 & 0.5 & $+$ depth & oriented fields \\
Fine 1 & 1024 & 3 & 0.5 & poses, camera, depth & oriented fields \\
Fine 2 & 1024 & 1.5 & 0.25 & poses, camera, depth & tangent + photometric shift \\
Fine 3 & 1024 & 0.75 & 0.125 & poses, camera, depth & tangent + photometric shift \\
Featuremetric (opt.) & $\leq$3200 & \multicolumn{2}{c}{Tukey} & poses, depth & \Cref{eq:feat} \\
\bottomrule
\end{tabular}}
\caption{\textbf{Refinement rounds.} Clamp $\lambda$ and Huber threshold $h$ in pixels at 512, doubled at 1024.}
\label{tab:schedule}
\vspace{-1em}
\end{table}

\begin{table}[t]
\centering
\setlength{\tabcolsep}{3pt}
\resizebox{\linewidth}{!}{%
\begin{tabular}{l ccc ccc ccc}
\toprule
& \multicolumn{3}{c}{ScanNet++~\cite{yeshwanth2023scannetpp}} & \multicolumn{3}{c}{T\&T~\cite{knapitsch2017tanks}} & \multicolumn{3}{c}{ETH3D~\cite{schops2017eth3d}} \\
\cmidrule(lr){2-4} \cmidrule(lr){5-7} \cmidrule(lr){8-10}
Method & AR$\downarrow$ & $\delta_{1.05}\uparrow$ & Cov.$\uparrow$ & AR$\downarrow$ & $\delta_{1.05}\uparrow$ & Cov.$\uparrow$ & AR$\downarrow$ & $\delta_{1.05}\uparrow$ & Cov.$\uparrow$ \\
\midrule
\vomega~\cite{wang2026vggt} & 2.03 & 94.5 & \snd{\phantom{0}97.8} & 4.16 & 84.1 & \phantom{0}97.0 & 1.34 & \snd{97.5} & \snd{\phantom{0}97.1} \\
\quad$\hookrightarrow$ w/ \textbf{Ours} (edges only) & \textcolor{gray}{2.35} & \textcolor{gray}{92.1} & \textcolor{gray}{\phantom{00}1.1} & \textcolor{gray}{3.41} & \textcolor{gray}{87.1} & \textcolor{gray}{\phantom{00}1.6} & \textcolor{gray}{0.84} & \textcolor{gray}{96.9} & \textcolor{gray}{\phantom{00}0.8} \\
\quad$\hookrightarrow$ w/ \textbf{Ours} + Any2Full~\cite{zhou2026any} & 2.95 & 87.6 & \fst{100.0} & 6.21 & 80.7 & \fst{100.0} & 1.78 & 92.5 & \fst{100.0} \\
\quad$\hookrightarrow$ w/ \textbf{Ours} (affine refit) & \snd{1.95} & \snd{94.6} & \snd{\phantom{0}97.8} & \snd{3.83} & \snd{87.0} & \snd{\phantom{0}97.3} & \snd{1.15} & 97.4 & \snd{\phantom{0}97.1} \\
\quad$\hookrightarrow$ w/ \textbf{Ours} (field refit) & \fst{1.85} & \fst{94.8} & \snd{\phantom{0}97.8} & \fst{3.78} & \fst{87.4} & \snd{\phantom{0}97.3} & \fst{0.90} & \fst{98.4} & \snd{\phantom{0}97.1} \\
\bottomrule
\end{tabular}}
\caption{\textbf{From sparse to dense depth.} Metrics as in \Cref{tab:depth}. Edges only: edges that pass the round-trip check, not ranked.}
\label{tab:supp_dense}

\end{table}

\section{Refinement Details}
\label{sec:supp_refinement}

\noindent\textbf{Rounds.}
\label{sec:schedule}
\label{sec:supp_details}
\Cref{tab:schedule} lists the refinement rounds. The long side grows from 512 to 1024 pixels in the fine stage, where both thresholds are halved twice. Online refinements use a shorter schedule (\Cref{sec:supp_pipelines}).

\vspace{0.5em}
\noindent\textbf{Solver.}
\label{sec:supp_solver}
With $\mathbf{g}$ and $\mathbf{H}$ the gradient and Gauss--Newton matrix of \Cref{eq:cost}, each step solves
\begin{equation}
\big(\mathbf{H}+\gamma\,\mathrm{diag}(\mathbf{H})\big)\,\boldsymbol{\delta}=-\mathbf{g},
\label{eq:supp_lm}
\end{equation}
with the damping $\gamma$ starting at 0.1. The block of the depth scales is diagonal, so the Schur complement eliminates them at little cost, and back-substitution recovers them. The residuals are almost piecewise linear, so a full step is often too short. A line search doubles its length while the cost falls, or halves it until it does. An accepted step divides $\gamma$ by 10, while a rejected one multiplies it by 10. A round ends after two accepted steps in a row that each lower the cost by less than 0.01\%, or at its iteration limit.

\vspace{0.5em}
\noindent\textbf{From Sparse to Dense Depth.}
\label{sec:supp_dense}
\Cref{tab:supp_dense} compares ways to carry our edge depths to a dense map. The edge depths alone cover about 1\% of the pixels. Completing the edge depths with Any2Full~\cite{zhou2026any} gives full coverage but loses accuracy. A robust affine fit per image keeps the coverage of the 3DFM depth but cannot follow a scale that varies over the image. The field refit of \Cref{sec:offline} is the most accurate dense variant on all three datasets.

\newpage
\noindent\textbf{Field Refit.}
Each edge $e$ with refined depth $\hat{z}_e$ and 3DFM depth $z_e$ gives the sample $\ell_e=\log(\hat{z}_e/z_e)$. Edges more than 3\% away from an affine fit $\hat{z}\approx a\,z+b$, estimated by RANSAC~\cite{fischler1981random} per image, are discarded. With fewer than 50 edges, none is discarded. On cells at a quarter of the image resolution, the log-scale field $f$ minimizes
\begin{equation}
\begin{gathered}
\sum_{e}\big(f_{c(e)}-\ell_e\big)^2+\sum_{c\sim c'} w_{cc'}\big(f_c-f_{c'}\big)^2,\\
w_{cc'}=\frac{\mu}{1+\big((g_c-g_{c'})/\sigma\big)^2},
\end{gathered}
\label{eq:supp_field}
\end{equation}
where $c(e)$ is the cell of edge $e$, $c\sim c'$ are 4-neighboring cells, $g$ is the mean luma of a cell, $\mu=30$, and $\sigma=0.05$. The first term keeps the field close to the samples and the second makes it smooth, less so across luma edges, where object boundaries lie. We solve this linear system by conjugate gradients. The refitted depth is $\exp(f)\,\mathbf{Z}^0_i$.

\section{Pipelines}
\label{sec:supp_pipelines}

\subsection{Online Reconstruction}
\label{sec:supp_slam}
Every online refinement uses the residuals and the solver of \Cref{sec:refinement,sec:solver}, with a shorter schedule and 8 image pairs per keyframe, clamped to [1024, 8192].

\vspace{0.5em}
\noindent\textbf{Keyframes and Windows.}
We track 500 Shi--Tomasi corners, and a frame also becomes a keyframe when fewer than 30\% of them survive. If one of the two frames before this trigger frame is more than 20\% sharper, measured by the variance of the Laplacian, that frame becomes the keyframe instead, while tracking continues from the trigger frame.
The first and last frames are always keyframes. To place a new window, we compute for each of its four shared keyframes the median ratio of map depth to window depth, and take the median of these four ratios as the window's scale. Its rigid transform is the average of the four keyframes' transforms, using the chordal mean for the rotations. The placement uses only depths and poses, and every refinement replaces the intrinsics predicted by the 3DFM with the shared camera.

\vspace{0.5em}
\noindent\textbf{Refinements.}
The first four windows are chained without refinement.
The initial refinement runs, when the fourth is placed, over all keyframes so far, and frees the camera and every pose except the first. A sequence of at most four windows is refined once, at its end. From then on, each new window triggers a refinement over the last four windows, which keeps the keyframes of the oldest window and the camera fixed and skips the warm start and the first fine round. No online refinement doubles the resolution: the fine rounds run at the coarse-round resolution. A refinement is discarded if, after a similarity alignment to the poses before it, it rotates the keyframes, shifts the camera centers, or rescales the depth too far: a window refinement may move its new keyframes by at most $3^\circ$ and 0.2 and all keyframes it writes by $10^\circ$ and 0.3, an initial or loop refinement by $15^\circ$ and 0.3, where the shift is the RMS camera-center shift over the RMS extent of the centers; the median depth correction must lie in [0.7, 1.4]. This happens for 2.1\% of the 2816 refinements over the 71 sequences of \Cref{tab:slam}, and for none of the initial ones.

\vspace{0.5em}
\noindent\textbf{Loop Closure.}
Each window has at most one candidate loop. To be a candidate by appearance, a frame's global token needs a cosine similarity of at least 0.5, and no lower than the lowest similarity within the window. To be a candidate by geometry, its relative rotation to the new keyframe must be within 30$^\circ$ and its position within 0.3 times the median scene depth. A loop is verified when, in at least one direction, 40\% of the grid pixels sent to the other view and back return within 3 pixels and 5\% in depth. In both directions, 40\% of the pixels that land inside the other view must also pass this test. Loops are weighted with a Cauchy kernel of scale 3 on the whitened residual, and a loop whose final weight is 0.5 or less ($\lVert r\rVert \ge 3$) is rejected. The loop refinement starts from the map corrected by the pose graph, so after the warm start it skips the first two coarse rounds and runs the third and the fine rounds, with poses, camera, and per-edge depths left free.

\vspace{0.5em}
\noindent\textbf{All Frames.}
Each frame between two keyframes is registered by PnP with RANSAC on their tracked corners and stored relative to both, so later refinements move it too. With fewer than 50 inliers, it is interpolated. 
The camera centers are smoothed over neighboring frames (Gaussian, $\sigma=2$ frames).

\vspace{0.5em}
\noindent\textbf{Differences from VGGT-SLAM 2.0.}
We keep its keyframe test and its windows with loop closure and change the rest as follows. Keyframe tracks are checked both forward and backward, and the sharper frame is preferred, so the refinement works on cleaner edges. Each window holds 16 keyframes and shares 4 with the previous one, not 32 sharing 1, so each new window is placed by averaging four transforms instead of trusting one. Our refinement runs after every window and every accepted loop, and it calibrates a single camera shared by all frames. VGGT-SLAM 2.0 instead uses the intrinsics its 3DFM predicts for each frame, and it requires the two copies of a shared frame to agree in calibration. Finally, loop candidates also come from the map's geometry, are verified by the round-trip check, and are closed in a robust Sim(3) pose graph.

\subsection{Visual Relocalization}
\label{sec:supp_reloc}
A second \vomega pass runs when the Sim(3) rejects any of the 20 map images, and a repeat on the 10 best-retrieved images when fewer than four map images pair with the query. On LaMAR, a query without any pair is paired again under wider limits ($90^\circ$ between optical axes, 3 times the median depth between centers). If it still has none, \vomega runs once more on 10 map images under these limits. This third stage was designed on LaMAR and runs on no other dataset.

\section{Protocols and Baselines}
\label{sec:supp_protocols}

\subsection{Protocols}
\label{sec:protocols}
\noindent\textbf{Offline (\Cref{tab:pose}).}
Our method runs once per scene with a fixed seed. Scenes above 150 images are subsampled to 150 at uniform steps. ETH3D and DTU images are resampled to one undistorted camera with a centered principal point, and every method estimates one focal length per camera there. The error of an image pair is the larger of its relative rotation and translation direction errors. A failed scene counts as zero. The runtime goes from the images to the final cameras, 3DFM included, over the scenes a method completes. Every method runs on an RTX 4090, except GGPT, which needs an H200. On an H200, our method is about $1.7\times$ faster than on an RTX 4090. 7-Scenes uses the first test sequence and the SfM pseudo ground truth~\cite{brachmann2021limits}. COLMAP and GLOMAP run without the EXIF focal length.

\vspace{0.5em}
\noindent\textbf{Geometry (\Cref{tab:depth}).}
We use 13 ETH3D training scenes and 6 T\&T scenes with laser scans, and 20 ScanNet++ scenes with depth rendered from the meshes. Depth maps are brought to metric scale by one scale per scene, from the Sim(3) of the camera centers, and compared at 512\,px. Pixels at depth discontinuities or the scan border are left out. Coverage is the fraction of reference pixels with a prediction, and \vomega pixels below 2.5 confidence carry none. COLMAP runs PatchMatch at 1024\,px.

\vspace{0.5em}
\noindent\textbf{Novel View Synthesis (\Cref{tab:nvs,tab:dl3dv_sparse}).}
ReSplat~\cite{xu2026resplat} renders at $256{\times}384$ from the cameras of each method. Every tenth image is held out from the reconstruction, but not from the camera estimation. The 140 DL3DV~\cite{ling2024dl3dv} scenes use doubled windows of 100, 120, 160, and 320 frames for 4, 8, 16, and 32 views, rendered at $256{\times}448$. GGPT fails on one 4-view scene, and its 4-view means are over the other 139.

\vspace{0.5em}
\noindent\textbf{Online (\Cref{tab:slam}).}
We use the nine \texttt{freiburg1} sequences of TUM~\cite{sturm2012benchmark}, the eight ETH3D SLAM~\cite{schops2019bad} training sequences evaluated by BLASt3R~\cite{leroy2026blast3r}, the eight Replica~\cite{straub2019replica} sequences, and \texttt{seq-01} of each 7-Scenes~\cite{shotton2013scene} scene. We also use all 11 EuRoC~\cite{burri2016euroc} sequences, the six Tanks and Temples~\cite{knapitsch2017tanks} scenes evaluated by LingBot-Map~\cite{chen2026geometric}, the 11 Oxford Spires~\cite{tao2026oxford} sequences evaluated by AMB3R-SLAM~\cite{wang2026amb3rslam}, and KITTI~\cite{geiger2013vision} odometry sequences 00 to 10, the ones with public ground truth. We report the ATE after a Sim(3) alignment. No method receives the intrinsics, and the methods that require them get one camera estimated by GeoCalib~\cite{veicht2024geocalib}. We do not penalize frames without a pose, and we leave out failed sequences and mark them. The FPS counts every input frame, including our calibration frame (except for DROID-SLAM) but no model loading. For ATE$^\S$, each window or submap is scaled to the ground-truth cameras.

\vspace{0.5em}
\noindent\textbf{Relocalization (\Cref{tab:reloc_full}).}
A query is correct when its camera-center and rotation errors are below 5\,cm, 5$^\circ$ on 7-Scenes and Indoor-6, 50\,cm, 5$^\circ$ on Cambridge, and 1\,m, 5$^\circ$ on LaMAR. The time is the median, retrieval included.

\subsection{Online Baselines}
\label{sec:baselines}
Every baseline runs its released code and checkpoint as configured by its authors for uncalibrated monocular video, with few exceptions. DROID-SLAM keeps 4096 keyframes instead of 1024, and MASt3R-SLAM 2048 instead of 512 on Oxford Spires. VGGT-SLAM~2.0 uses submaps of 32 keyframes, with VGGT-$\Omega$ in place of VGGT where noted. DROID-SLAM and MASt3R-SLAM read every second frame, BLASt3R every fourth, and ViSTA-SLAM every third on TUM and every fifth on Replica, 7-Scenes, EuRoC, and T\&T, and run their default keyframe gate.
On Oxford Spires and KITTI, ViPE uses its long mode.

StreamVGGT runs out of memory after about 320 frames, so we feed it at most 240 per sequence and measure its FPS on those frames. On EuRoC and T\&T, \Cref{tab:slam} reports its released configuration without this limit, which runs out of memory on all 11 EuRoC and four of the six T\&T sequences. With the limit, it ends without memory issues. SLAM-Former runs out of memory on three KITTI and two Oxford Spires sequences, and BLASt3R on one of Oxford Spires.

\begin{figure*}[t]
\centering
\includegraphics[width=\textwidth]{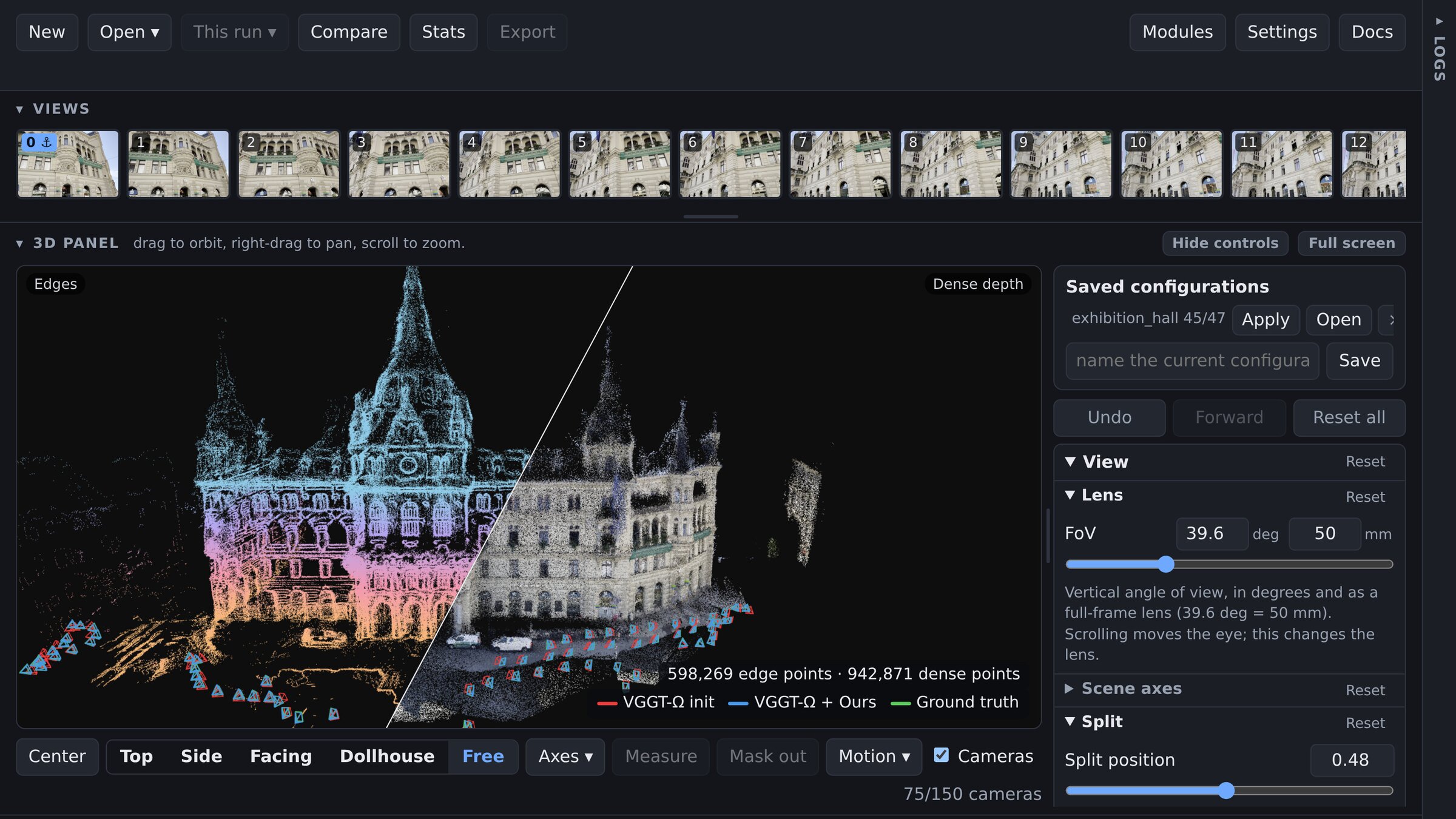}\\[0.5em]
\includegraphics[width=\textwidth]{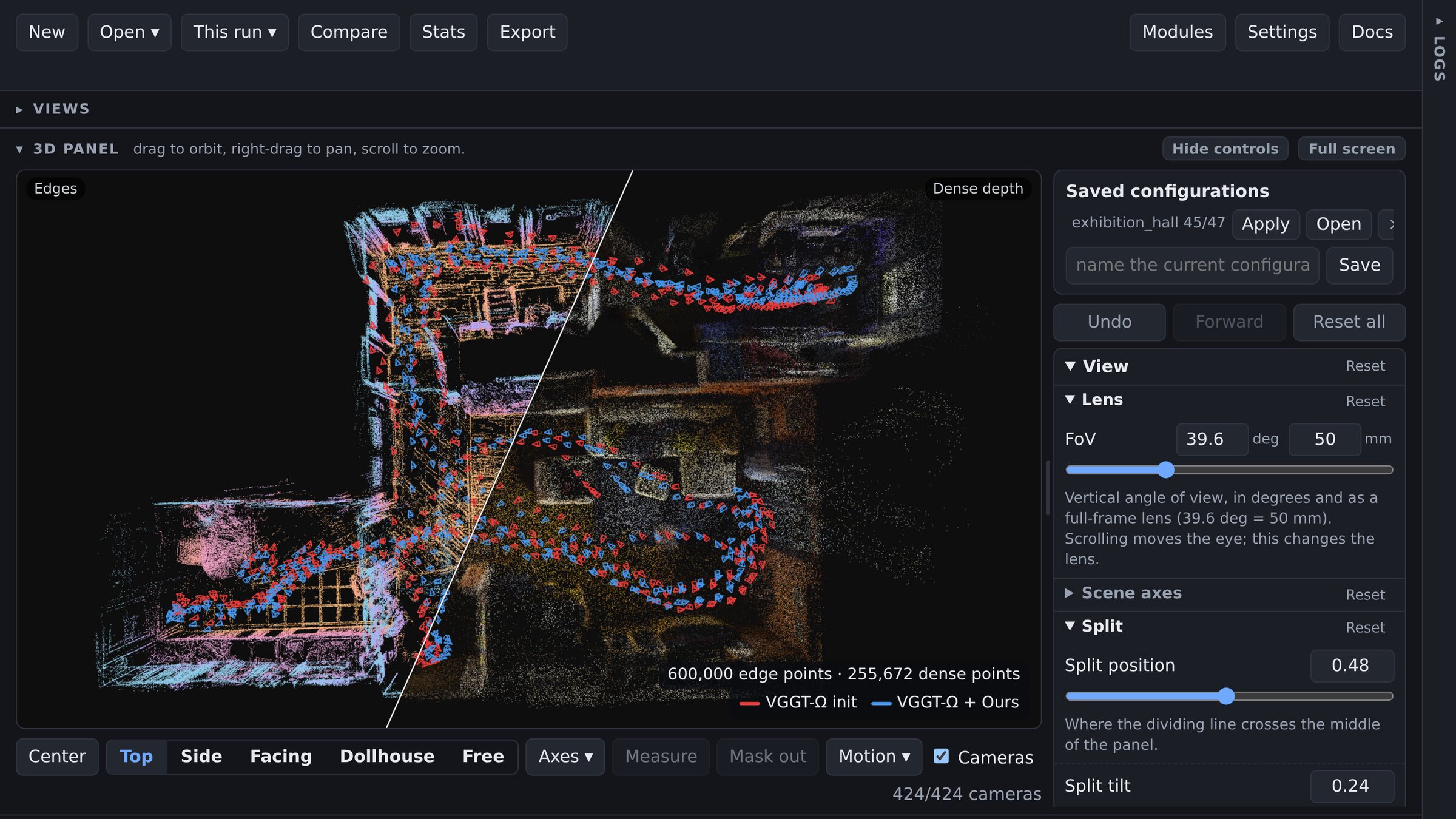}
\caption{\textbf{Graphical interface.} Town hall scene (top) with the cameras of the 3DFM (red), ours (blue), and the ground truth (green). An apartment (bottom), reconstructed online from a video.}
\label{fig:supp_gui_view}
\vspace{-1em}
\end{figure*}

\section{Graphical Interface}
\label{sec:supp_gui}
\begin{figure*}[t]
\centering
\begin{minipage}[t]{0.495\textwidth}\centering
\includegraphics[width=\linewidth]{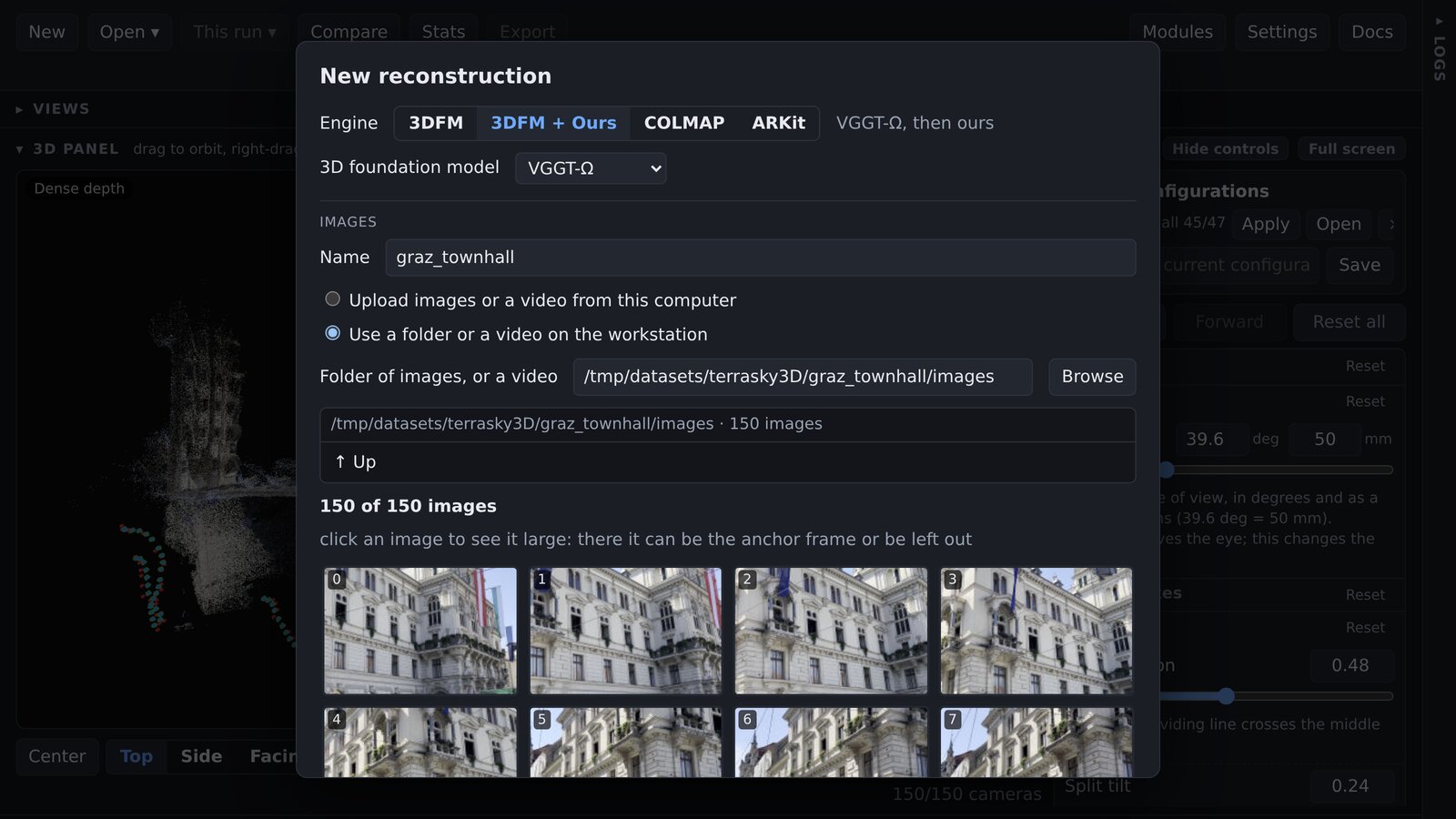}\\{\small (a)}
\end{minipage}\hfill
\begin{minipage}[t]{0.495\textwidth}\centering
\includegraphics[width=\linewidth]{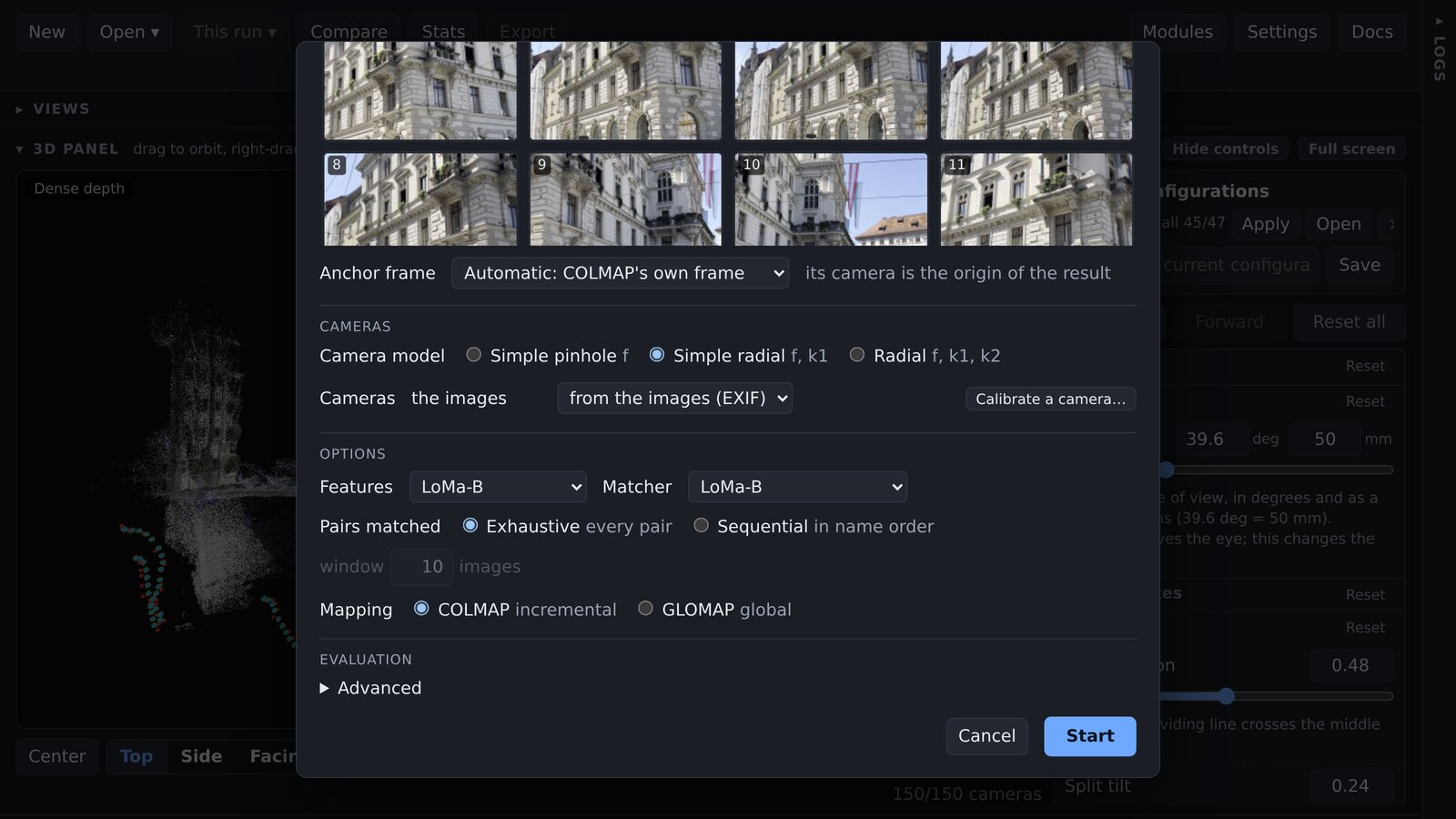}\\{\small (b)}
\end{minipage}\\[0.5em]
\begin{minipage}[t]{0.495\textwidth}\centering
\includegraphics[width=\linewidth]{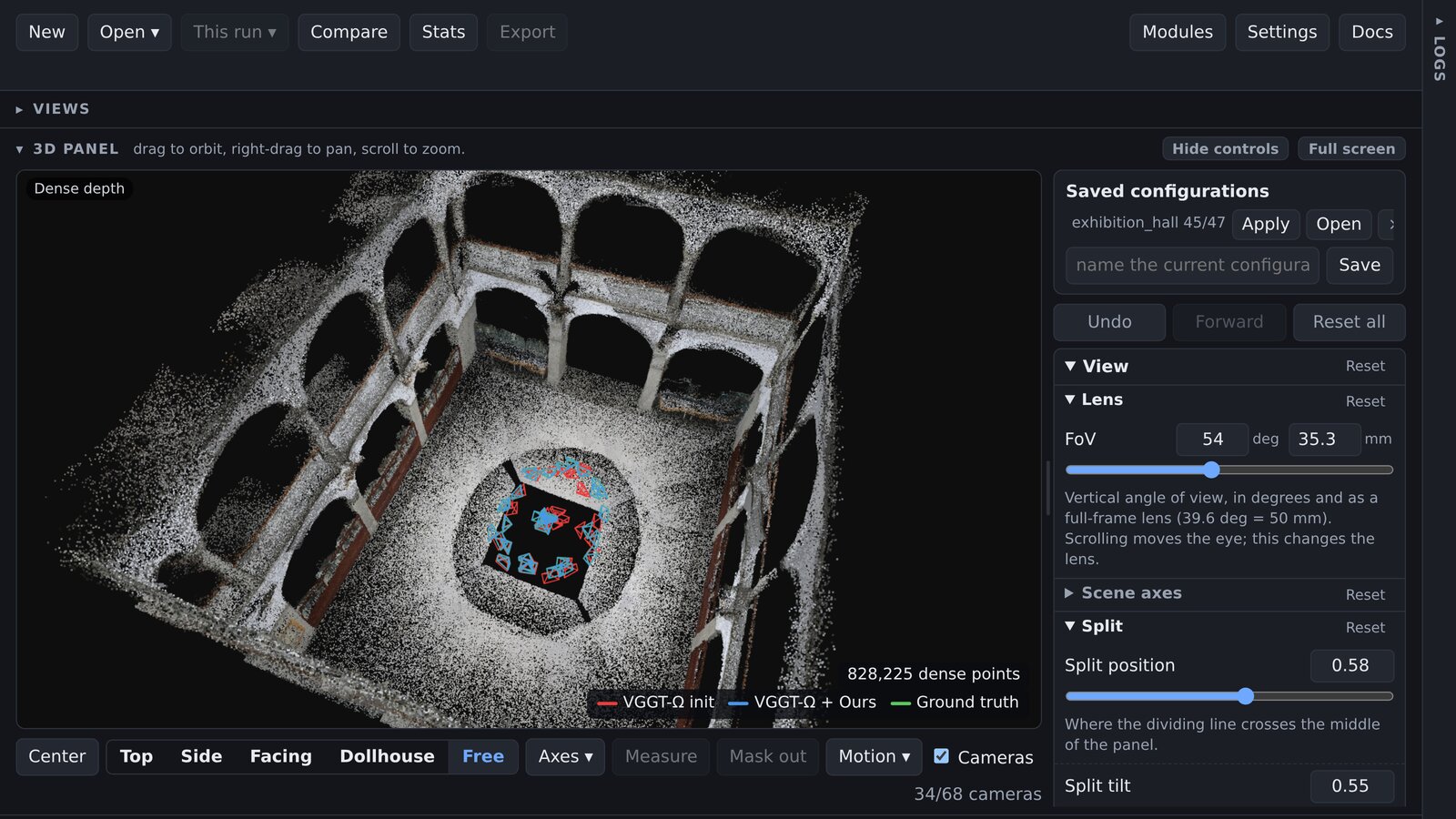}\\{\small (c)}
\end{minipage}\hfill
\begin{minipage}[t]{0.495\textwidth}\centering
\includegraphics[width=\linewidth]{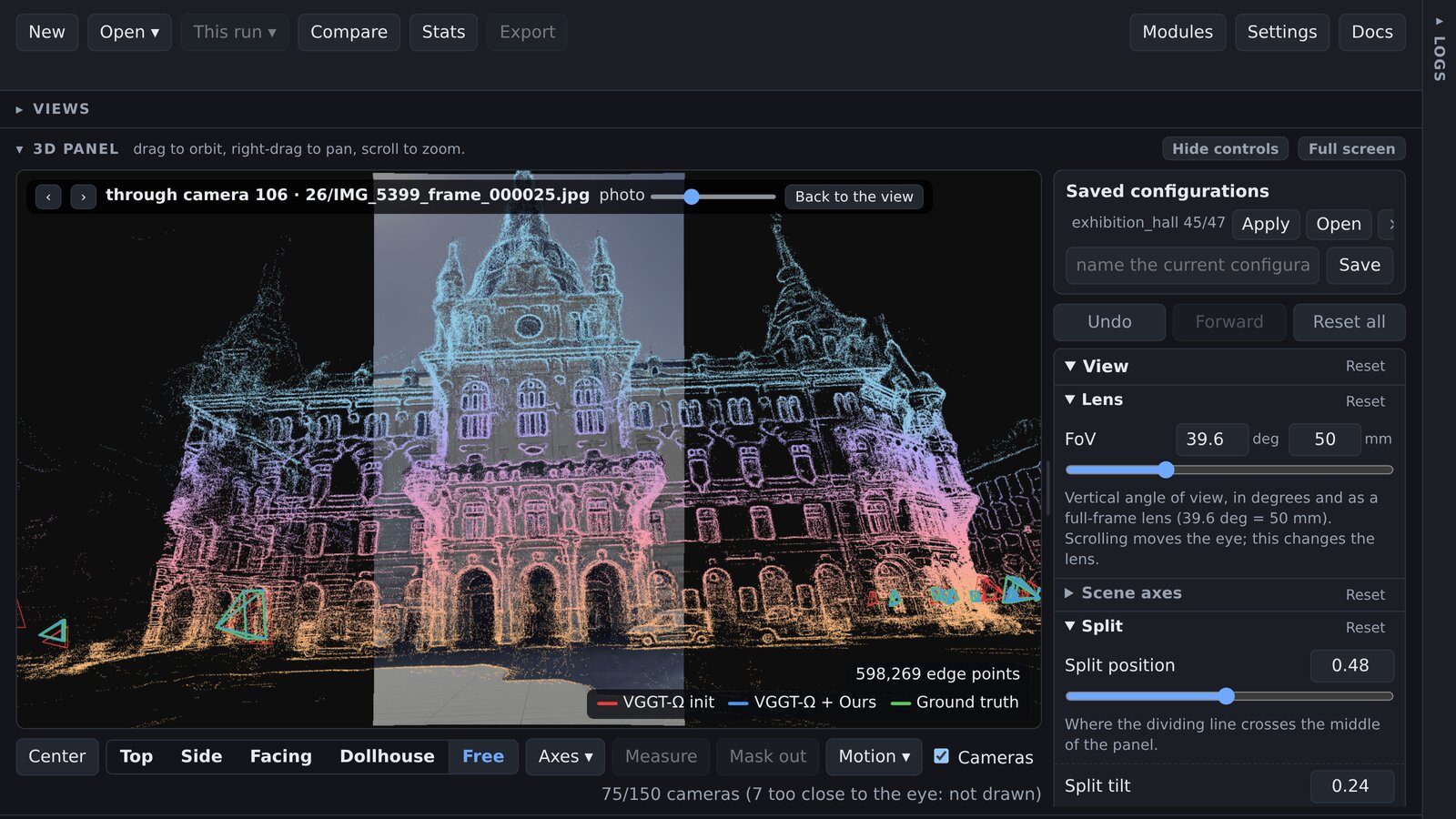}\\{\small (d)}
\end{minipage}\\[0.5em]
\begin{minipage}[t]{0.495\textwidth}\centering
\includegraphics[width=\linewidth]{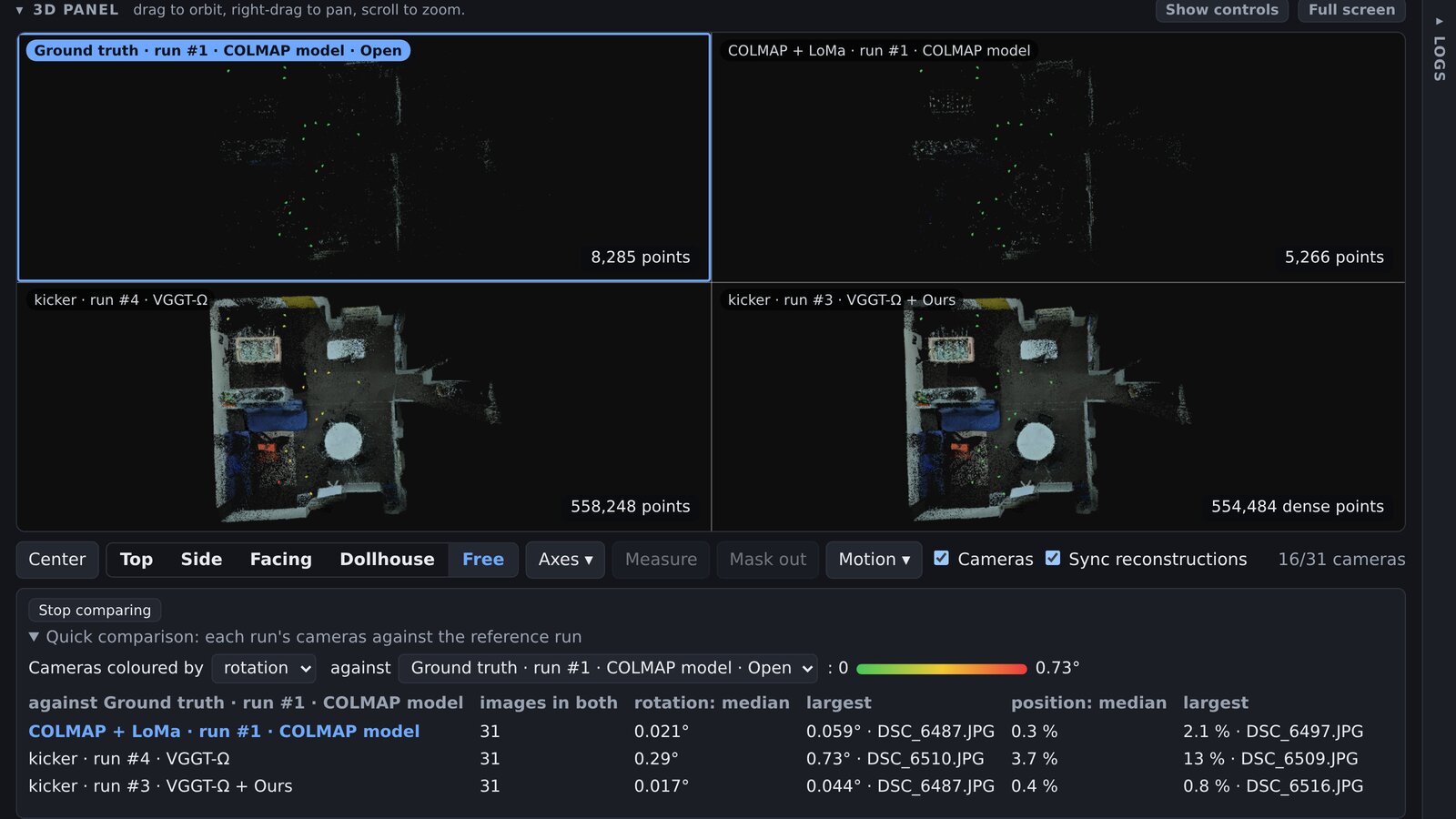}\\{\small (e)}
\end{minipage}\hfill
\begin{minipage}[t]{0.495\textwidth}\centering
\includegraphics[width=\linewidth]{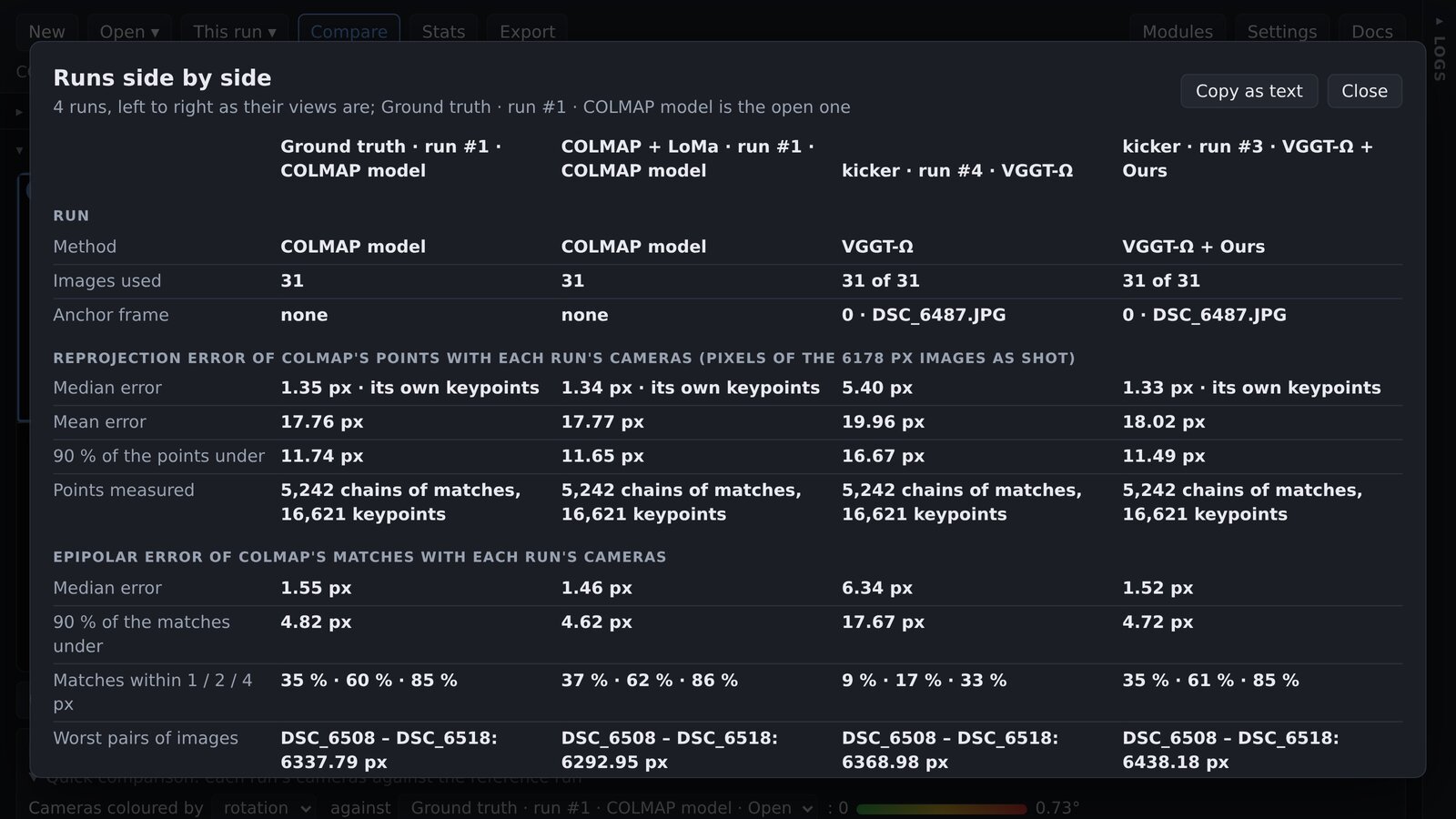}\\{\small (f)}
\end{minipage}\\[0.5em]
\caption{\textbf{Graphical interface.} New reconstruction with (a)~our method and (b)~COLMAP. (c)~Dense depth. (d)~Edge points over a photo. (e)~Runs compared, cameras colored by their rotation error. (f)~Their reprojection and epipolar errors.}
\label{fig:supp_gui_grid}
\vspace{-1em}
\end{figure*}

\begin{figure*}[t]
\centering
\begin{minipage}[t]{0.495\textwidth}\centering
\includegraphics[width=\linewidth]{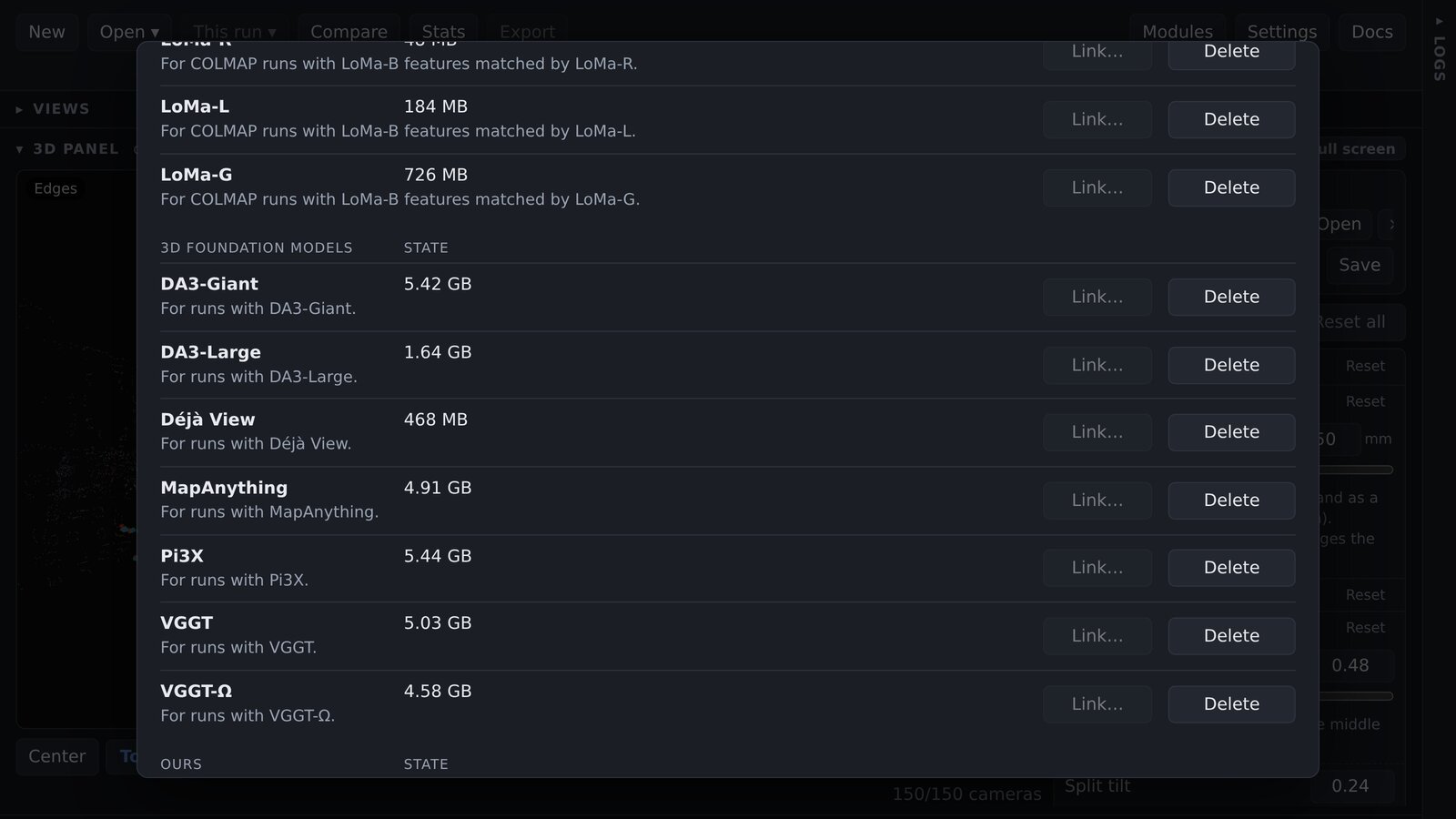}\\{\small (a)}
\end{minipage}\hfill
\begin{minipage}[t]{0.495\textwidth}\centering
\includegraphics[width=\linewidth]{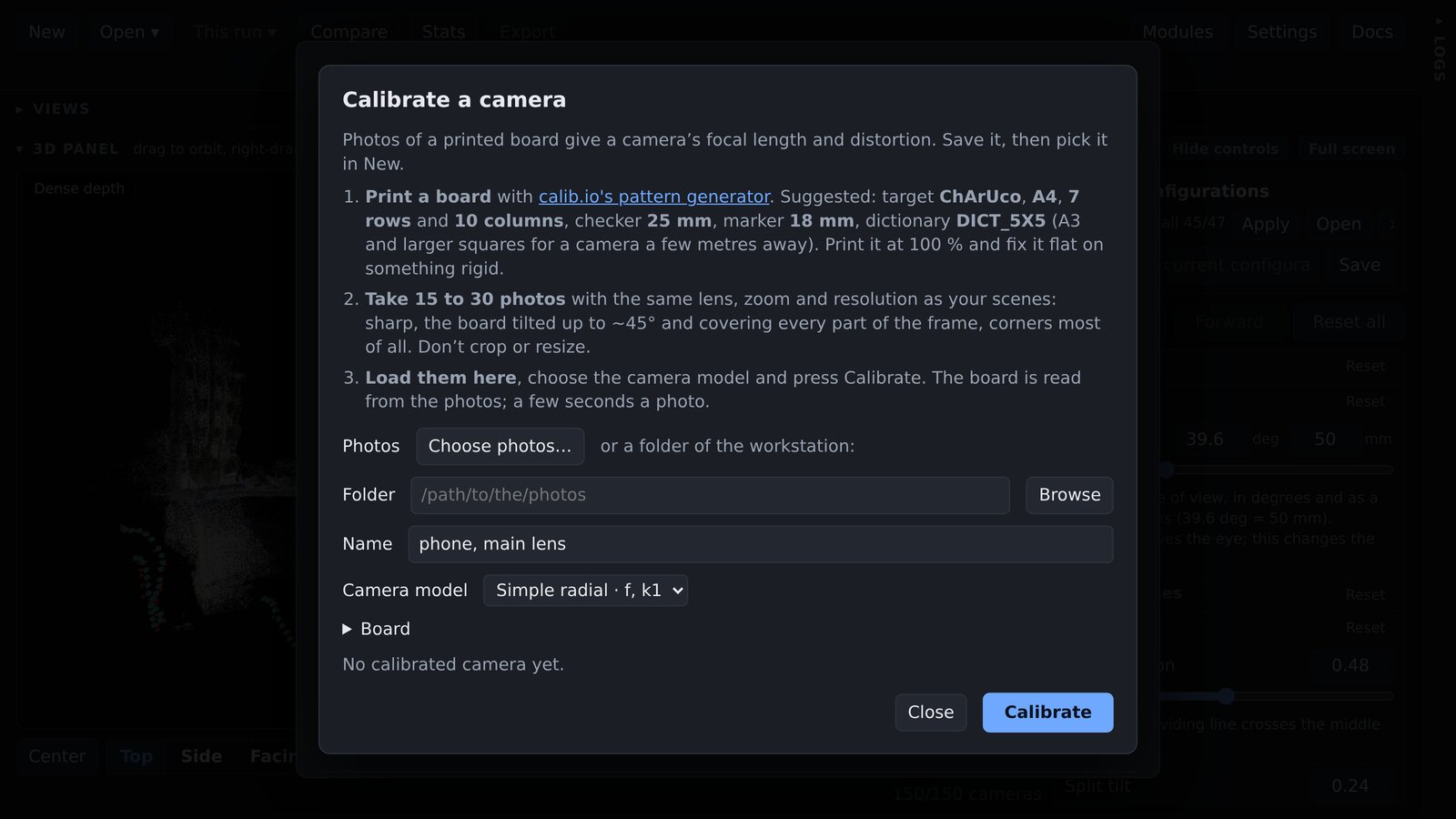}\\{\small (b)}
\end{minipage}\\[0.5em]
\begin{minipage}[t]{0.495\textwidth}\centering
\includegraphics[width=\linewidth]{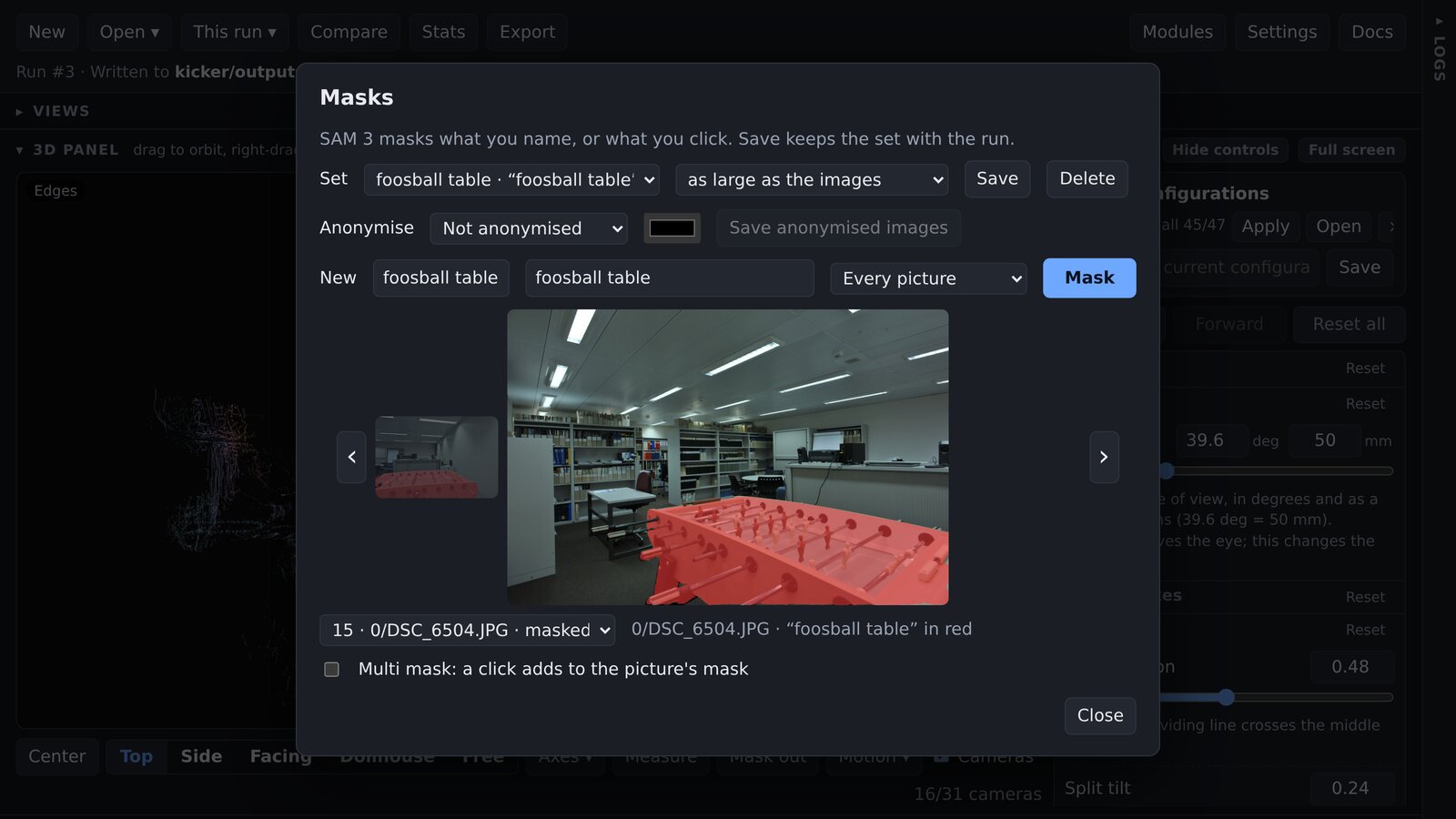}\\{\small (c)}
\end{minipage}\hfill
\begin{minipage}[t]{0.495\textwidth}\centering
\includegraphics[width=\linewidth]{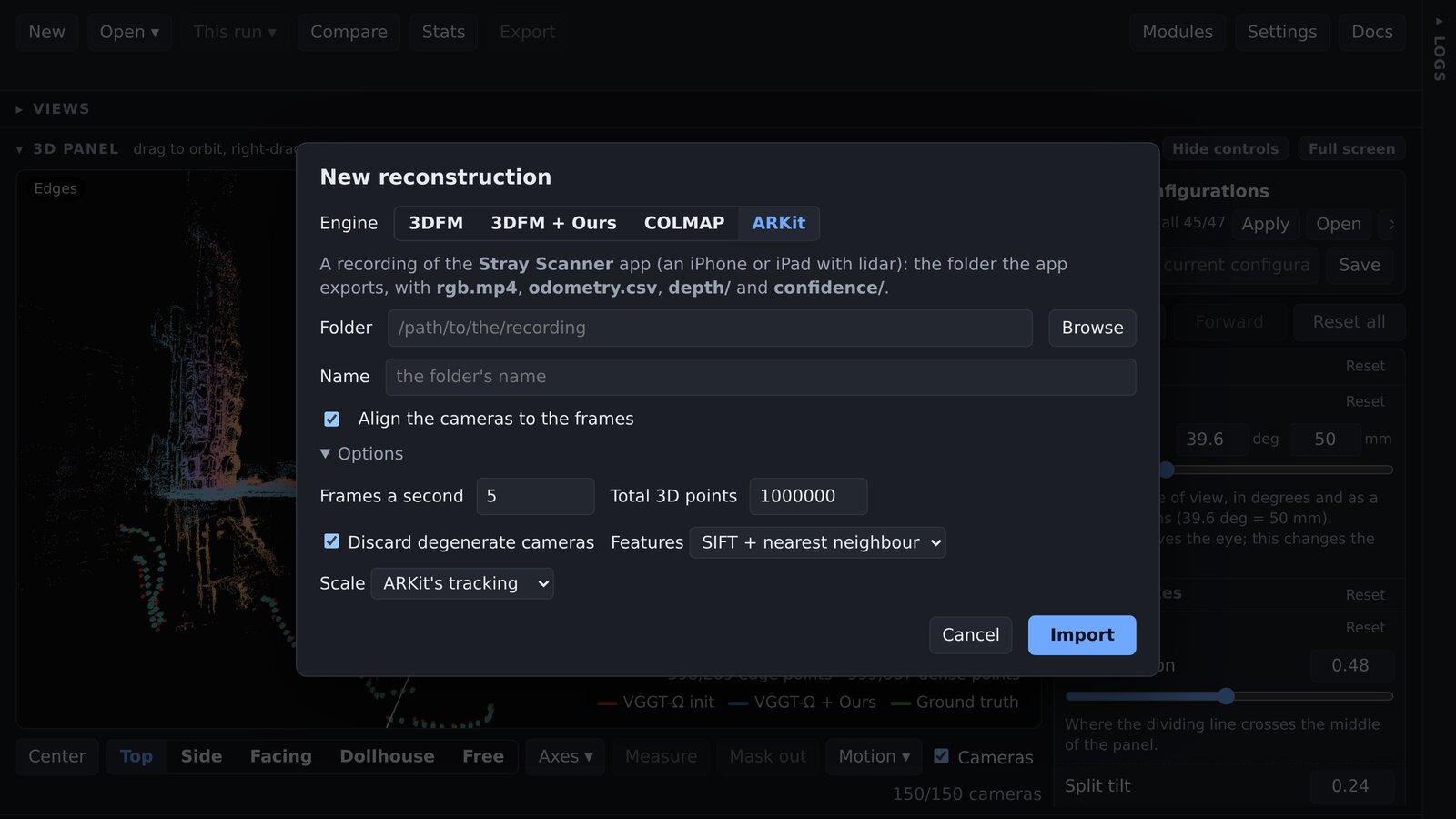}\\{\small (d)}
\end{minipage}\\[0.5em]
\begin{minipage}[t]{0.495\textwidth}\centering
\includegraphics[width=\linewidth]{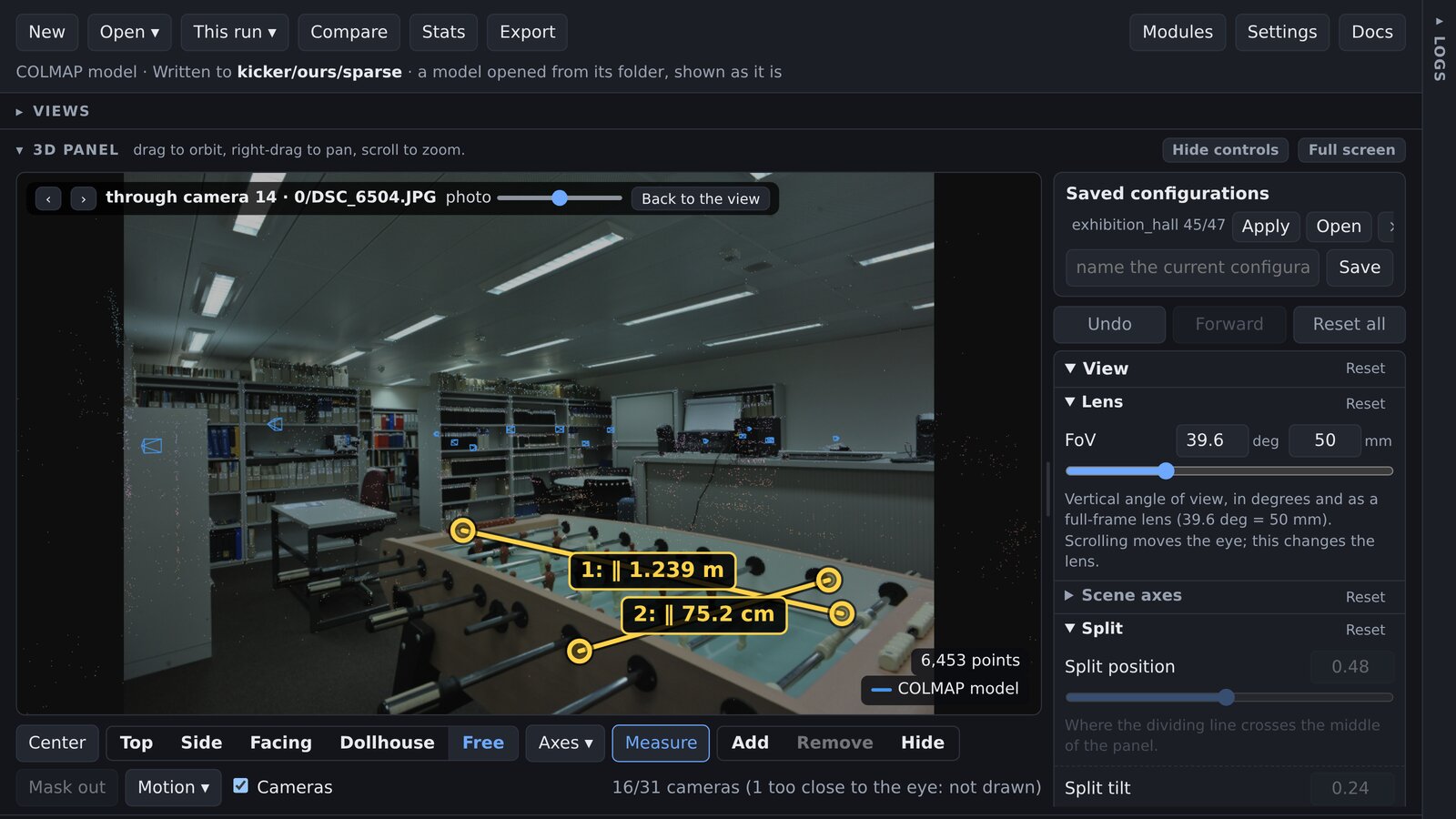}\\{\small (e)}
\end{minipage}\hfill
\begin{minipage}[t]{0.495\textwidth}\centering
\includegraphics[width=\linewidth]{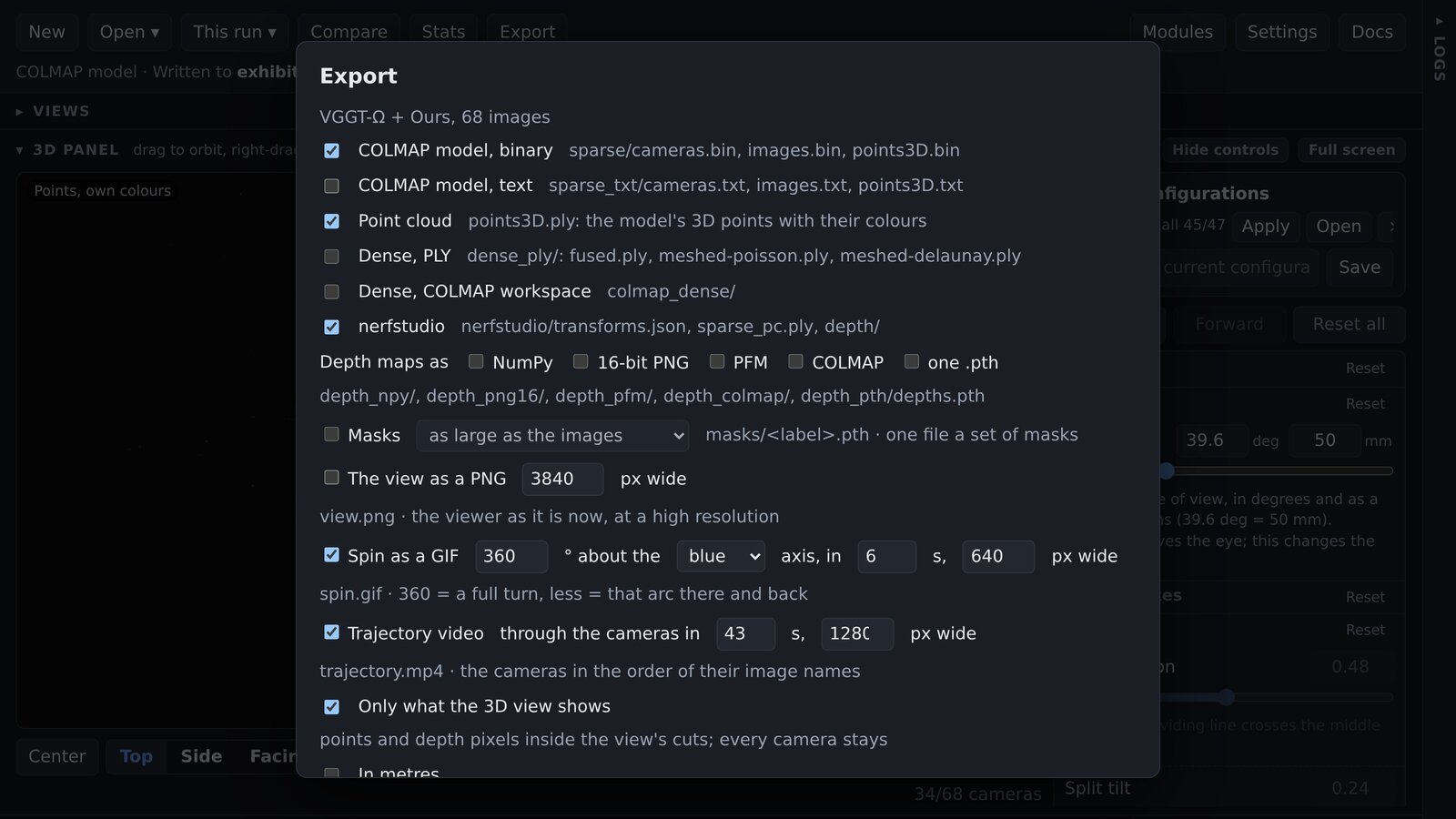}\\{\small (f)}
\end{minipage}\\[0.5em]
\caption{\textbf{Graphical interface, more functions.} (a)~Supported 3DFMs. (b)~Camera calibration. (c)~Masks and anonymization. (d)~ARKit import. (e)~Measuring. (f)~Export.}
\label{fig:supp_gui_more}
\vspace{-1em}
\end{figure*}

We built a graphical interface (\Cref{fig:supp_gui_view,fig:supp_gui_grid,fig:supp_gui_more}) to run our method and compare it with COLMAP on one's own images, without writing code. It runs in a browser, locally or on a remote server, \eg a workstation used from a laptop. We will release it with our code and plan to support 3D Gaussian splatting~\cite{kerbl3Dgaussians} too. We hope it speeds up dataset creation, supporting ARKit, masks, and anonymization.

A scene can be reconstructed from images or a video by a 3DFM, the same 3DFM refined by our method, or COLMAP~\cite{schonberger2016structure} 4.2.1, incremental or GLOMAP~\cite{pan2024global}. \Cref{fig:supp_gui_grid} shows:
\begin{itemize}
\item[(a)] the new reconstruction menu,
\item[(b)] reconstruction with COLMAP and its options,
\item[(c)] a live 3D view of cameras and dense depth,
\item[(d)] edge points seen through any camera, over its photo,
\item[(e)] runs side by side, cameras colored by rotation error,
\item[(f)] their errors on COLMAP's points and matches.
\end{itemize}
\Cref{fig:supp_gui_more} shows more functions:
\begin{itemize}
\item[(a)] the supported 3DFMs,
\item[(b)] camera calibration from photos of a printed board,
\item[(c)] masks from a text prompt with SAM~3~\cite{carion2025sam3}, \eg to anonymize datasets,
\item[(d)] ARKit recordings in meters,
\item[(e)] measuring in meters, once a scale is set,
\item[(f)] export of models, depth maps, and videos.
\end{itemize}

\clearpage\twocolumn

{
    \small
    \bibliographystyle{ieeenat_fullname}
    \bibliography{main}
}

\end{document}